\documentclass{article}

\usepackage[nonatbib, main, final]{neurips_2026}

\usepackage[utf8]{inputenc} 
\usepackage[T1]{fontenc}    
\usepackage{hyperref}       
\usepackage{url}            
\usepackage{booktabs}       
\usepackage{amsfonts}       
\usepackage{nicefrac}       
\usepackage{microtype}      
\usepackage{xcolor}         

\usepackage{kotex}
\usepackage{enumitem}
\usepackage{amsmath}
\usepackage[table]{xcolor}  
\usepackage{adjustbox}
\usepackage{multirow}
\usepackage{algorithm}
\usepackage{algorithmic}
\usepackage{siunitx}
\usepackage{makecell}
\usepackage{cite}
\usepackage{subfigure}
\usepackage{subcaption}
\usepackage{fontawesome}
\usepackage[most]{tcolorbox}

\usepackage{pifont}
\usepackage{comment}
\tcbuselibrary{breakable}
\usepackage{tikz}
\usepackage{bbm}
\usepackage{inconsolata}
\usetikzlibrary{arrows.meta, positioning}

\newcommand{\cmark}{\textcolor{green!60!black}{\ding{51}}}
\newcommand{\xmark}{\textcolor{red}{\ding{55}}}

\title{NeSyKC: Neurosymbolic Knowledge Compilation \\ For Lifelong Learning Embodied Agents}

\newcommand{\ourmodel}{\textsc{NeSyKC}}

\DeclareMathOperator*{\expectation}{\mathbb{E}}
\DeclareMathOperator*{\argmax}{argmax}

\newcommand{\mstd}[2]{$#1{\color{black!55}\scriptstyle\mathord{\pm}#2}$}
\newcommand{\bmstd}[2]{$\mathbf{#1}{\color{black!55}\scriptstyle\mathord{\pm}#2}$}
\newcommand{\algsec}[1]{\hfill{\textcolor[HTML]{777777}{\textit{Ref. Sec.~\ref{#1}}}}}
\newcommand{\algeq}[1]{\hfill{\textcolor[HTML]{777777}{\textit{Ref. Eq.~\eqref{#1}}}}}

\author{
    Wonje Choi, Jooyoung Kim, Sera Choi, Younguk Song, Honguk Woo\thanks{Honguk Woo is the corresponding author.} \\
    Department of Computer Science and Engineering, Sungkyunkwan University \\
    \texttt{\{wjchoi1995, onsaemiro, ouioui2, syw2045, hwoo\}@skku.edu}
}

\usepackage{titlesec}
\usepackage{titletoc}
\usepackage{xcolor}

\definecolor{accent}{HTML}{C87B5A}
\definecolor{pageblue}{HTML}{1F4E8A}

\titlecontents{section}[0pt]
  {\addvspace{15pt}\bfseries}
  {\colorbox{black!90}{\color{white}\small\,\thecontentslabel\,}\hspace{1em}}
  {}
  {\titlerule*[0.5pc]{.}\,\color{pageblue}\contentspage}

\titlecontents{subsection}[3.2em]
  {\vspace{-2pt}}
  {\small\thecontentslabel\hspace{1em}}
  {}
  {\hfill\,\color{pageblue}\contentspage} 
\titlecontents{subsubsection}[5.6em]
  {\vspace{-2pt}\small\color{black!65}}
  {\small\thecontentslabel\hspace{1em}}
  {}
  {\hfill\,\color{pageblue}\contentspage}
\begin{document}

\maketitle

\begin{abstract}
Lifelong learning in embodied agents requires continually building an understanding of the environment and turning that understanding into effective behavior, allowing experience from past tasks to improve future performance.
We introduce Neurosymbolic Knowledge Compilation ($\ourmodel$), a lifelong learning framework for embodied agents in open-ended environments.
$\ourmodel$ maintains reusable knowledge in two forms: declarative knowledge that describes interactions with the environment and procedural knowledge that encodes learned ways of acting.
It continually expands and refines declarative knowledge and incrementally compiles it into procedural knowledge.
Specifically, accumulated experience is generalized into symbolic rules, which are used to derive verified procedures for compilation into neural adapters.
This creates a feedback loop in which symbolic rules support deliberate reasoning, compiled neural adapters progressively enable efficient reasoning within a language model, and subsequent interactions provide new experience for learning.
Across open-ended environments instantiated from four established embodied benchmarks, $\ourmodel$ improves task performance during lifelong learning, while demonstrating generalization to unseen tasks and improved inference efficiency.
Real-world experiments on two robots further show that $\ourmodel$ continues to learn from post-deployment experience by revising its rule base and compiling procedures for reuse across task variants.
\end{abstract}

\section{Introduction}\label{sec:intro}
Lifelong learning for language model (LM)-based embodied agents requires them to continually build an understanding of interactions with the environment and, in turn, learn effective ways to act based on that understanding.
Yet this process remains challenging, as embodied agents in dynamic, open-ended environments often receive sparse feedback from isolated task experiences rather than continuous training signals~\cite{cl:robot, cl:autoai, cl:cworld}.
Moreover, the limited capacity of a fixed-size LM further constrains the continual internalization of new experience.
External memory systems offer a promising direction by accumulating interaction records across tasks, allowing agents to revisit past experiences and associated feedback without directly incorporating them into LM parameters~\cite{lla:reasoningbank, llea:survey, llea:lrll, llea:helper, llea:helper-x}.

Recent work on memory systems for embodied agents has increasingly explored abstracting experience into reusable knowledge representations beyond storing and reusing raw interaction traces~\cite{mem:storage:rap, mem:storage:prag, mem:storage:generative, mem:omnidrive, mem:think}.
Knowledge abstracted from experience can take different forms for downstream reasoning.
Some approaches emphasize declarative knowledge, which explicitly describes \textit{what is true} about the environment, including reusable relations and constraints, enabling the agent to reason about novel situations through deliberation~\cite{mem:declarative:expel, mem:declarative:amem, nesy:nesyc}.
Others emphasize procedural knowledge, which captures \textit{how to act} in readily reusable forms that guide action selection in future tasks without deriving solutions entirely from scratch~\cite{mem:procedural:bot, mem:procedural:reasonflux, nesy:nesypr}.

Approaches focusing on either declarative or procedural knowledge can be effective, but developing these forms of knowledge in isolation presents distinct limitations for lifelong learning in embodied agents.
Declarative knowledge alone often requires repeated deliberation to guide action, incurring inference cost even as knowledge accumulates~\cite{nesy:nesypr}.
Procedural knowledge alone can remain tied to the contexts from which it was learned, making it difficult to verify revisions based on later feedback before applying them to existing procedures, thereby limiting adaptation to novel situations.
Together, these limitations motivate a framework in which declarative and procedural knowledge continually interact, as new experience expands and refines declarative knowledge, which is then incrementally compiled into procedural knowledge.
Adaptive Control of Thought (ACT) theory~\cite{act} describes how declarative knowledge develops and gives rise to procedural knowledge in human learning.
In ACT, \textit{knowledge compilation} progressively transforms deliberate reasoning over declarative knowledge into procedures, reducing repeated deliberation and improving decision-making efficiency~\cite{comp:dreamcoder, comp:decompiler, comp:laps}.

Building on this view, we introduce Neurosymbolic Knowledge Compilation ($\ourmodel$), a memory-based lifelong learning framework for LM-based embodied agents.
In $\ourmodel$, a shared symbolic representation mediates the continual expansion and refinement of declarative knowledge and its incremental compilation into procedural knowledge.
The framework consists of two neurosymbolic processes: (\romannumeral 1) \textit{Neurosymbolic Generalization} and (\romannumeral 2) \textit{Neurosymbolic Proceduralization}.
Process (\romannumeral 1) combines pretrained LM priors with symbolic rule validation to expand and refine a declarative rule base, evaluating candidate updates against accumulated experience before adopting them.
Process (\romannumeral 2) then uses the resulting rule base and symbolic tools to derive verified procedures and incrementally compiles them into neural adapters attached to the frozen LM, making procedural guidance available at inference time.
In early rounds, the agent primarily relies on the current rule base and symbolic tools for deliberate reasoning.
As the adapter set expands, compiled neural adapters complement the LM's pretrained reasoning, increasingly supporting action selection without invoking symbolic tools.
Through the iterative interplay of these processes, the agent progressively shifts from deliberate reasoning with symbolic tools toward efficient reasoning within the LM, while subsequent interactions provide further experience for rule-base updates.

We build a simulation-based lifelong learning testbed using shared metrics across open-ended environments instantiated from four established embodied benchmarks: VirtualHome~\cite{test:eai}, ALFWorld~\cite{test:alfworld}, EB-Habitat~\cite{test:embodiedbench}, and PDDLGym~\cite{test:pddlgym}.
After lifelong learning on seen task streams, $\ourmodel$ achieves an 81.5\% task success rate ($\mathrm{SR}$) on seen tasks in VirtualHome, compared with 67.6\% for BoT~\cite{mem:procedural:bot}, the strongest procedural memory baseline in the setting.
On unseen tasks in ALFWorld, $\ourmodel$ achieves 65.8\% $\mathrm{SR}$, compared with 43.7\% for NeSyC~\cite{nesy:nesyc}, the strongest declarative memory baseline in the setting (Table~\ref{tab:main:1}).
Across knowledge compilation rounds, $\ourmodel$ improves average $\mathrm{SR}$ across seen and unseen evaluations from 23.5\% to 80.5\%, while reducing average inference time from 7.6s to 0.6s (Figure~\ref{fig:ana}).
Real-world experiments on Franka Research 3 and UR7e show that $\ourmodel$ continues to revise its rule base from post-deployment experience and compile the resulting procedures for reuse across task variants (Figure~\ref{fig:vis}).

We make the following contributions.
\begin{itemize}[leftmargin=*, itemsep=0pt, topsep=0pt] 
    \item We introduce $\ourmodel$, a lifelong learning framework for embodied agents that links declarative knowledge formation to procedural knowledge compilation via a shared symbolic representation.
    \item We propose Neurosymbolic Generalization, which expands and refines a declarative rule base from accumulated experience by combining LM-based rule induction with symbolic rule validation.
    \item We propose Neurosymbolic Proceduralization, which incrementally compiles verified procedures into neural adapters attached to a frozen LM, enabling efficient reasoning.
    \item We evaluate $\ourmodel$ in simulation-based open-ended environments and on two real-world robots, demonstrating generalization, inference efficiency, and continued learning after deployment.
\end{itemize}

\section{Related Work}\label{sec:related}

\paragraph{Lifelong learning for embodied agents.}
Early work on lifelong learning for embodied agents primarily focused on preserving acquired capabilities by mitigating catastrophic forgetting~\cite{cl:survey, test:libero, llea:cpt}, using continual learning methods such as experience replay~\cite{cl:ser, cl:clear, cl:der, test:clalfred}, regularization~\cite{cl:ewc, cl:pandc, cl:policyconsolidation}, and parameter isolation~\cite{cl:progressivenets, cl:hdrln, cl:tail}.
More recent work on LM-based agents has leveraged prior experience to support transfer to novel tasks~\cite{llea:survey, llea:steve, llea:boss, llea:voyager, llea:lrll, llea:helper}.
While effective, these approaches primarily frame lifelong learning in terms of task-solving capabilities, with less emphasis on distinguishing the development of environmental understanding from the learning of effective ways to act~\cite{cl:rlsurvey}.
Our work instead frames lifelong learning as two distinct but connected processes: continually developing an explicit understanding of the environment from accumulated experience and learning effective ways to act based on that understanding for future tasks.

\paragraph{Memory systems for LM-based agents.}
Early memory systems for LM-based agents stored past interaction traces and retrieved relevant traces for reuse at inference time~\cite{mem:storage:rap, mem:storage:prag, mem:storage:generative, mem:storage:memorybank}.
More recent work has explored declarative memory approaches, which center on declarative knowledge that captures \textit{what is true} about the environment, including reusable relations and constraints consolidated from accumulated experience to support generalization across tasks~\cite{mem:declarative:amem, nesy:nesyc, mem:declarative:arigraph}.
A complementary line of work has explored procedural memory approaches, which center on procedural knowledge that captures \textit{how to act} by encoding reusable procedures or skills to support efficient reasoning on future tasks~\cite{mem:procedural:bot, mem:procedural:reasonflux, nesy:nesypr, mem:workflowmem, mem:procedural:metacognitive}.
In contrast, our work studies a unified memory system that mediates the interplay between declarative and procedural knowledge during lifelong learning, forming declarative knowledge from accumulated experience and compiling it into procedural knowledge over time.

\paragraph{Neurosymbolic approaches.}
Neurosymbolic approaches for LM-based agents combine LM priors with symbolic tools, enabling flexible yet reliable reasoning in dynamic environments~\cite{nesy:survey, nesy:llmmodulo, NeuSym:ai2thor, NeuSym:hybrid, NeuSym:clmasp, NeuSym:pddl, NeuSym:pddl+, nesy:poe, nesy:nesyro}.
One direction leverages symbolic representations~\cite{sy:asp, sy:strips, sy:pddl, sy:pddl2}, combining LM commonsense priors with verifiable reasoning through symbolic tools to support systematic generalization~\cite{nesy:nesyc, nesy:nesycr, nesy:casp, nesy:ivntr, nesy:llmdm, nesy:interpret}.
Another direction seeks to internalize symbolic reasoning into the LM by using symbolic tools to produce verified supervision, thereby reducing reliance on symbolic tools at inference time~\cite{nesy:nesypr, nesy:pddlinstruct, nesy:code, nesy:plansformer, nesy:teriyaki, nesy:gideon}.
Our framework connects these directions through a shared symbolic representation that supports rule formation and validation as well as incremental procedure compilation.
It enables symbolic rules to be formed and validated using accumulated experience and subsequently used to derive verified procedures for compilation into neural adapters, supporting efficient action selection within the LM.

\section{Problem Formulation}\label{sec:problem}
We consider an ordered stream of embodied tasks $\mathcal{S} = (\mathcal{T}_1,\ldots,\mathcal{T}_N)$.
An LM-based embodied agent selects actions conditioned on a knowledge state $\theta$.
We denote the corresponding policy by $\pi_{\theta}$ and let $\theta_0$ be the initial knowledge state.
After executing $\mathcal{T}_n$ under $\pi_{\theta_{n-1}}$, the agent collects experience $\mathcal{D}_n$ and updates the knowledge state according to $\theta_n = \psi(\theta_{n-1}, \mathcal{D}_n)$.
Here, $\theta_n$ denotes the knowledge state after incorporating $\mathcal{D}_n$, and this task-level notation abstracts away the actual update schedule over the task stream.
We seek an update operator $\psi \in \Psi$ that produces knowledge states supporting retention of performance on past tasks and generalization to future tasks.
Given a distribution over task sequences $p(\mathcal{S})$, we define the following idealized objective:
\begin{equation}\label{eq:obj}
    \psi^\ast = \argmax_{\psi \in \Psi}
    \expectation_{\mathcal{S} \sim p(\mathcal{S})}
    \left[
        \sum_{n=1}^{N}\sum_{m=1}^{N} \mathrm{Perf}(\pi_{\theta_n}, \mathcal{T}_m)
    \right],
    \quad
    \text{s.t. } \theta_n = \psi(\theta_{n-1}, \mathcal{D}_n),\; n=1, \ldots, N.
\end{equation}
Here, $\mathrm{Perf}(\pi_{\theta_n},\!\mathcal{T}_m)$ denotes the performance of $\pi_{\theta_n}$ on $\mathcal{T}_m$, measured by application-specific criteria.

\begin{figure*}[t]
\begin{center}
\includegraphics[width=0.99\linewidth]{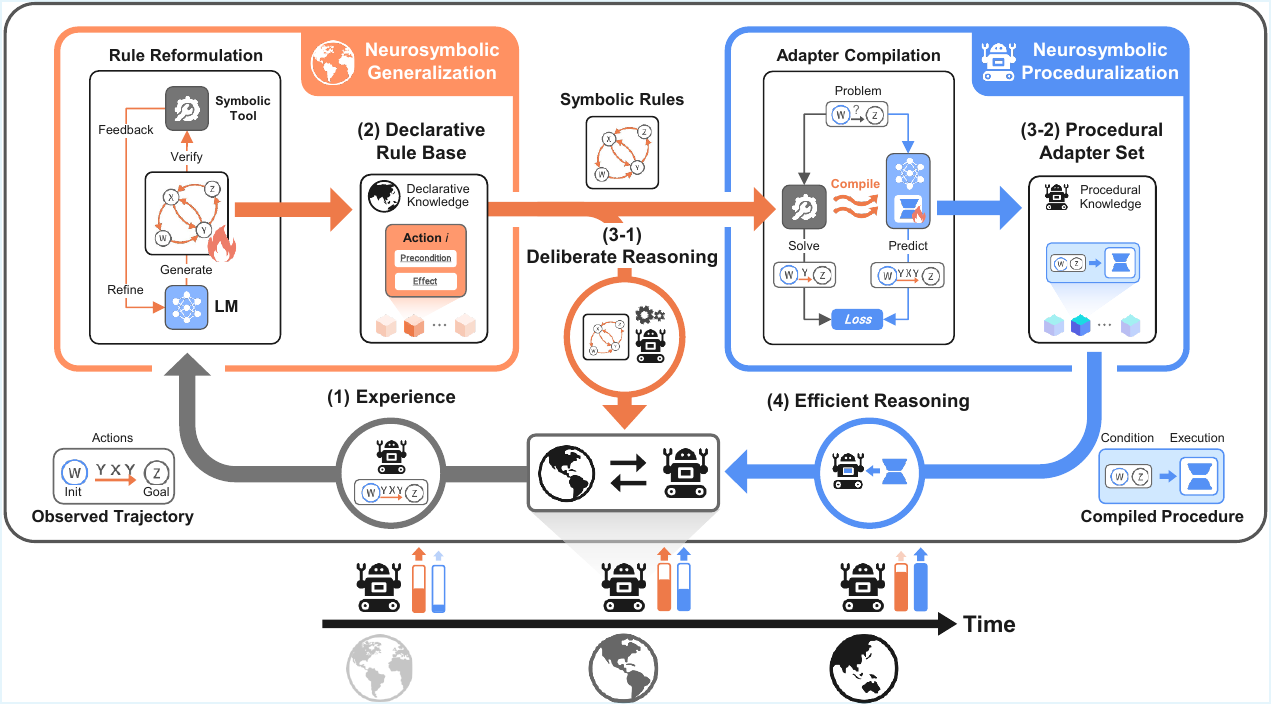}
\end{center}
\caption{
Overview of $\ourmodel$.
\textbf{(1)} The agent accumulates experience through interaction.
\textbf{(2)} \textit{Neurosymbolic Generalization} (\raisebox{-0.15ex}{\textcolor[HTML]{ff9062}{\faSquare}}) abstracts this experience into symbolic rules and updates the declarative rule base.
\textbf{(3-1)} In earlier rounds, the current rule base supports deliberate reasoning through symbolic tools.
\textbf{(3-2)} In later rounds, \textit{Neurosymbolic Proceduralization} (\raisebox{-0.15ex}{\textcolor[HTML]{5490f5}{\faSquare}}) compiles verified procedures into the procedural adapter set.
\textbf{(4)} The adapters enable efficient reasoning within the LM.
}
\label{fig:overview}
\end{figure*}

\section{Neurosymbolic Knowledge Compilation}\label{sec:method}
We introduce Neurosymbolic Knowledge Compilation ($\ourmodel$), a lifelong learning framework for embodied agents in which a shared symbolic representation mediates the continual expansion and refinement of declarative knowledge and its incremental compilation into procedural knowledge.
Concretely, we instantiate the knowledge state $\theta_n$ in Eq.~\eqref{eq:obj} as $\theta_n = (\mathcal{R}_n, \mathcal{A}_n)$, where $\mathcal{R}_n$ is the evolving declarative rule base and $\mathcal{A}_n$ is the incrementally updated procedural adapter set.
The shared symbolic representation gives the rule base a compositional structure, allowing experience from the current task to be incorporated by inducing new symbolic rules or revising existing ones to support generalization across tasks.
As symbolic rules accumulate and become applicable across tasks, $\ourmodel$ uses the operational structure of the current rule base to derive verified procedures and incrementally compiles them into neural adapters, making these procedures available within the LM.
In this way, $\ourmodel$ updates the rule base and expands the adapter set, while subsequent interactions provide experience for further rule-base updates, closing the loop between declarative knowledge formation and procedural knowledge compilation.

As illustrated in Figure~\ref{fig:overview}, $\ourmodel$ operates through two coupled neurosymbolic processes over an evolving declarative rule base $\mathcal{R}_n$ and an incrementally updated procedural adapter set $\mathcal{A}_n$, where the former encodes declarative knowledge and the latter encodes procedural knowledge.
(\romannumeral 1) \textit{Neurosymbolic Generalization} updates the declarative rule base based on new experience.
The LM abstracts the experience into candidate symbolic rules.
Symbolic tools validate the resulting candidate rule base against accumulated experience, and the update is adopted only when its validation score improves.
The current rule base supports deliberate reasoning through symbolic tools, enabling rule-based planning while incurring inference cost from repeated symbolic tool invocations.
(\romannumeral 2) \textit{Neurosymbolic Proceduralization} updates the procedural adapter set using verified procedures derived from the current rule base, expanding it when needed.
Symbolic tools use the current rule base to produce grounded procedures.
The resulting procedures are compiled into the adapter set without replaying previous procedures or retraining the full LM.
The compiled adapters enable efficient reuse of learned procedures within the LM without requiring symbolic tool invocation at every step.
Through iterative updates to the rule base and adapter set, the agent progressively shifts from deliberate reasoning with symbolic tools toward efficient reasoning within the LM.

\subsection{Neurosymbolic Generalization}\label{sec:method:sub1}
\begin{figure*}[t]
\begin{center}
\includegraphics[width=0.99\linewidth]{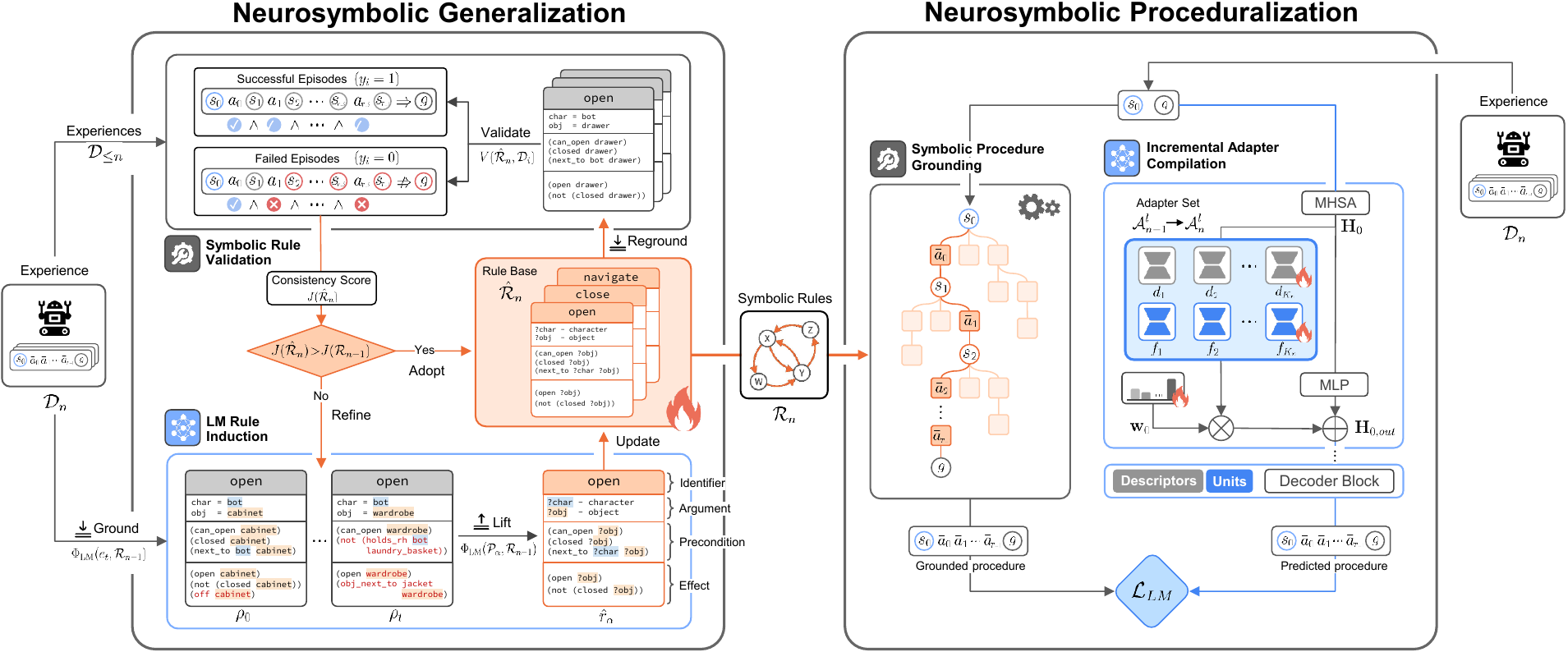}
\end{center}
\caption{
Neurosymbolic Generalization and Neurosymbolic Proceduralization
}
\label{fig:method}
\end{figure*}

This process updates the declarative rule base from $\mathcal{R}_{n-1}$ to $\mathcal{R}_n$ using experience $\mathcal{D}_n$ collected during the execution of $\mathcal{T}_n$.
We represent the declarative rule base as a PDDL-style domain model consisting of predicates and lifted action schemas, with each action schema specifying preconditions and effects.
Given $\mathcal{D}_n$, the LM derives grounded rule instances from observed transitions and generalizes them into candidate lifted action schemas.
These schemas are used to tentatively update $\mathcal{R}_{n-1}$, forming a candidate rule base $\hat{\mathcal{R}}_n$.
Symbolic tools validate $\hat{\mathcal{R}}_n$ against accumulated episodes $\mathcal{D}_{\leq n}=\{\mathcal{D}_i\}_{i=1}^{n}$.
If $\hat{\mathcal{R}}_n$ achieves a higher validation score than $\mathcal{R}_{n-1}$, it is adopted as $\mathcal{R}_n$.
Figure~\ref{fig:method} (left) illustrates this update process via LM rule induction and symbolic rule validation.

\paragraph{LM rule induction.}
Let $\mathcal{D}_n=(g_n, \{e_t\}_{t=0}^{T-1})$ denote the experience collected during task $\mathcal{T}_n$, where $g_n$ is the task goal and $T$ is the number of transitions.
Each transition is $e_t=(s_t,a_t,s_{t+1})$.
Each action is represented as $a_t=(\alpha_t,\sigma_t)$, where $\alpha_t$ is the action identifier and $\sigma_t$ is the ordered list of concrete object arguments.
We represent a symbolic rule as $r=(\alpha, x, \textit{Pre}, \textit{Eff})$, where $\alpha$ denotes the action identifier, $x$ the ordered argument list, and $\textit{Pre}$ and $\textit{Eff}$ the preconditions and effects.
Grounded rule instances and lifted action schemas share this form, differing only in whether the terms in $x$, $\textit{Pre}$, and $\textit{Eff}$ are concrete objects or variables.
Rule induction proceeds in two LM-based stages.
For each $t$, the LM $\Phi_{\mathrm{LM}}$ derives a grounded rule instance $\rho_t$ from $e_t$ and $\mathcal{R}_{n-1}$.
For each observed $\alpha$, let $\mathcal{P}_{\alpha}=\{\rho_t\mid\alpha_t=\alpha\}$ be the set of grounded rule instances with that identifier.
Then, $\Phi_{\mathrm{LM}}$ generalizes $\mathcal{P}_{\alpha}$ into a candidate lifted action schema $\hat{r}_{\alpha}$, conditioned on $\mathcal{R}_{n-1}$:
\begin{equation}\label{eq:lm}
    \rho_t = \Phi_{\mathrm{LM}}(e_t, \mathcal{R}_{n-1}), 
    \quad
    \hat{r}_{\alpha} = \Phi_{\mathrm{LM}}(\mathcal{P}_{\alpha}, \mathcal{R}_{n-1}).
\end{equation}

\paragraph{Symbolic rule validation.}
The candidate lifted action schemas are treated as tentative revisions of the corresponding schemas in $\mathcal{R}_{n-1}$, yielding a candidate rule base $\hat{\mathcal{R}}_n$.
For each observed action instance in $\mathcal{D}_{\leq n}$, we instantiate the corresponding schema in $\hat{\mathcal{R}}_n$ with its concrete arguments and symbolically execute the resulting grounded rule.
For each episode $\mathcal{D}_i=(g_i,\{e_t^i\}_{t=0}^{T_i-1})\in\mathcal{D}_{\leq n}$, we define a transition-level consistency score $v(\cdot)$ and an episode-level consistency score $V(\cdot)$:
\begin{equation}\label{eq:val}
    v(\hat{\mathcal{R}}_n,e_t^i) = \mathbbm{1}\left[s_{t+1}^i \models \Phi_{\mathrm{VAL}}(\hat{\mathcal{R}}_n, s_t^i, a_t^i)\right],
    \quad
    V(\hat{\mathcal{R}}_n,\mathcal{D}_i) = \mathbbm{1}\Big[\bigwedge_{t=0}^{T_i-1} \big(v(\hat{\mathcal{R}}_n,e_t^i) = 1\big)\Big].
\end{equation}
Here, for $a_t^i=(\alpha_t^i,\sigma_t^i)$, the symbolic validator $\Phi_{\mathrm{VAL}}$~\cite{sy:val} grounds the schema for $\alpha_t^i$ in $\hat{\mathcal{R}}_n$ with $\sigma_t^i$ and symbolically executes the grounded rule from $s_t^i$ to predict the next-state predicates.
Let $y_i=\mathbbm{1}[s_{T_i}^i \models g_i]$ indicate whether the final state $s_{T_i}^i$ satisfies $g_i$.
The contrastive validation score is:
\begin{equation}\label{eq:score}
    J(\hat{\mathcal{R}}_n) = \frac{1}{n}\sum_{i=1}^n
    \Big[
        \underbrace{y_i \cdot V(\hat{\mathcal{R}}_n, \mathcal{D}_i)
        - (1-y_i) \cdot V(\hat{\mathcal{R}}_n, \mathcal{D}_i)
        \vphantom{\frac{1}{T_i}\sum_{t=0}^{T_i-1} v(\hat{\mathcal{R}}_n, e_t^i)}}_{\text{Episode-level}}
        + \underbrace{\frac{1}{T_i}\sum_{t=0}^{T_i-1} v(\hat{\mathcal{R}}_n, e_t^i)}_{\text{Transition-level}}
    \Big].
\end{equation}
This score rewards episode-level consistency for successful episodes and penalizes it for failed episodes, while using the transition-level term as a local consistency signal.
We adopt $\hat{\mathcal{R}}_n$ as $\mathcal{R}_n$ only when $J(\hat{\mathcal{R}}_n)>J(\mathcal{R}_{n-1})$.
Otherwise, we retain $\mathcal{R}_{n-1}$.

\subsection{Neurosymbolic Proceduralization}\label{sec:method:sub2}
This process updates the procedural adapter set from $\mathcal{A}_{n-1}$ to $\mathcal{A}_n$ using procedures derived from the current declarative rule base $\mathcal{R}_n$.
Over the task stream, it incrementally compiles newly derived procedures into neural adapters while keeping the base LM frozen.
A new adapter is added only when grounded procedural guidance is available and the existing adapter set does not adequately cover it.
Procedures compiled earlier in the task stream are not replayed during subsequent adapter updates, avoiding the associated training overhead.
Figure~\ref{fig:method} (right) illustrates this update process via symbolic procedure grounding and incremental adapter compilation.

\paragraph{Symbolic procedure grounding.}
Given $\mathcal{D}_n=(g_n,\{e_t\}_{t=0}^{T-1})$, we derive procedural guidance from an observed state $s_t$ to the goal $g_n$ through symbolic validation and, when needed, replanning under $\mathcal{R}_n$.
Let $q_t=(a_t,\ldots,a_{T-1})$ denote the observed action sequence from $s_t$.
We use a symbolic grounder $\Phi_{\mathrm{GRO}}$~\cite{sy:val, sy:fd, sy:ff} as follows:
\begin{equation}\label{eq:grounding}
    p_t = (\bar{a}_0,\bar{a}_1,\ldots) = \Phi_{\mathrm{GRO}}(s_t,g_n,q_t,\mathcal{R}_n),
    \quad
    \mathcal{D}_n^{\mathrm{proc}} = \{(s_t,g_n,p_t)\}_{t=0}^{T-1}.
\end{equation}
Here, $p_t$ denotes the resulting grounded action sequence for achieving $g_n$ from $s_t$, and $\bar{a}_j$ denotes the grounded action at position $j$ in the sequence.
The resulting $\mathcal{D}_n^{\mathrm{proc}}$ provides supervision for incremental adapter compilation.

\paragraph{Incremental adapter compilation.}
Given $\mathcal{D}_n^{\mathrm{proc}}$, we compile its grounded procedures into neural adapters for LM inference while keeping the base LM frozen.
Let $\mathcal{A}_{n-1}=\{\mathcal{A}_{n-1}^l\}_{l=1}^L$ be the adapter set before the update, where $L$ is the number of adapter-equipped layers and $\mathcal{A}_{n-1}^l$ is the adapter set at the $l$-th such layer.
Since the update is applied independently to each layer, we describe a single layer and omit the superscript $l$.
Each adapter consists of a procedure descriptor $d_k$ and a procedure unit $f_k$, so the adapter set is written as $\{(d_k,f_k)\}_{k=1}^{K_{n-1}}$, where $K_{n-1}$ is the number of adapters before the update.
The descriptors evaluate whether $\mathcal{D}_n^{\mathrm{proc}}$ is sufficiently covered by the existing adapter set.
For each $(s_t,g_n,p_t)\in\mathcal{D}_n^{\mathrm{proc}}$, let $\mathbf{H}_t$ denote the LM hidden state sequence corresponding to the full input $(s_t,g_n,p_t)$ at the current layer.
Each $d_k$ is an autoencoder over $\mathbf{H}_t$:
\begin{equation}\label{eq:desc}
    \mathcal{L}_{\mathrm{desc}}^{k}
    =
    \frac{1}{|\mathcal{D}_n^{\mathrm{proc}}|}
    \sum_{(s_t,g_n,p_t)\in \mathcal{D}_n^{\mathrm{proc}}}
    \left\| \mathbf{H}_t - d_k(\mathbf{H}_t) \right\|_2^2,
    \quad
    z_k =
    \frac{\mathcal{L}_{\mathrm{desc}}^{k}-\mu_k}{\sigma_k}.
\end{equation}
Here, $\mathcal{L}_{\mathrm{desc}}^{k}$ is the mean reconstruction error of $d_k$ on $\mathcal{D}_n^{\mathrm{proc}}$, with $\mu_k$ and $\sigma_k$ denoting the running mean and standard deviation of its past reconstruction errors.
If $z_k$ exceeds the coverage threshold for every existing descriptor, we add a new adapter.
Otherwise, the existing adapter set is retained.
To compose existing procedure units with any newly added unit, we use an expandable router $u(\cdot)$ whose output dimension matches the current number of procedure units.
When a new adapter is added, we expand $u(\cdot)$ with a corresponding routing component while keeping existing procedure units and routing parameters fixed.
For routing and procedure unit composition during adapter training, let $\mathbf{H}_{t,\mathrm{ctx}}$ denote the LM hidden state sequence corresponding to $(s_t,g_n)$.
The resulting composition is:
\begin{equation}\label{eq:unit}
    \mathbf{w}_t
    =
    [w_{t,1}, \ldots, w_{t,K_n}]^\top
    =
    \operatorname{TopK}\!\left(\operatorname{softmax}(u(\mathbf{H}_{t,\mathrm{ctx}}))\right),
    \ \ \ \ \
    \mathbf{H}_{t,\mathrm{out}}
    =
    \mathbf{H}_{t,\mathrm{ctx}} + \sum_{k=1}^{K_n} w_{t,k} f_k(\mathbf{H}_{t,\mathrm{ctx}}).
\end{equation}
Here, $K_n$ denotes the number of procedure units after coverage assessment and any required expansion.
For each newly added adapter, its descriptor is optimized with the reconstruction objective in Eq.~\eqref{eq:desc}.
The corresponding procedure unit and routing component are then trained on $\mathcal{D}_n^{\mathrm{proc}}$ using a causal language modeling loss for procedure prediction, together with auxiliary objectives to guide adapter routing, while existing adapters and routing parameters remain fixed.
Applying this update across layers yields the procedural adapter set $\mathcal{A}_n$.

\section{Evaluation}\label{sec:eval}

We evaluate $\ourmodel$ through experiments addressing five questions.
\begin{itemize}[leftmargin=*, itemsep=0pt, topsep=0pt] 
    \item \textcolor{blue}{\textbf{(Q1)}} How effectively does $\ourmodel$ retain performance on seen tasks while generalizing to unseen tasks after lifelong learning in open-ended environments?
    \item \textcolor{blue}{\textbf{(Q2)}} How robust is the lifelong learning performance of $\ourmodel$ across open-ended environments instantiated from diverse embodied benchmarks?
    \item \textcolor{blue}{\textbf{(Q3)}} How does knowledge compilation affect task performance, inference efficiency, and the shift from deliberate to efficient reasoning over time?
    \item \textcolor{blue}{\textbf{(Q4)}} How does $\ourmodel$ revise its rule base from post-deployment experience and compile the resulting procedures for reuse across task variants in real-world deployments?
    \item \textcolor{blue}{\textbf{(Q5)}} How do the core processes of $\ourmodel$ affect overall performance, and how robust is it to stream variation and base LM choice?
\end{itemize}

\subsection{Experimental Setting}\label{sec:eval:sub1}
We build a lifelong learning testbed with shared metrics across simulated open-ended environments instantiated from four embodied benchmarks.

\paragraph{Open-ended environments.}
Our testbed includes open-ended environments instantiated from four established embodied benchmarks: VirtualHome from Embodied-Agent-Interface~\cite{test:eai}, ALFWorld~\cite{test:alfworld}, EB-Habitat from EmbodiedBench~\cite{test:embodiedbench}, and PDDLGym~\cite{test:pddlgym}.
For PDDLGym, we average results across the Minecraft and Rearrangement domains.
The task streams contain 306 tasks in VirtualHome, 300 in ALFWorld, 48 in EB-Habitat, and 387 and 400 in the Minecraft and Rearrangement domains of PDDLGym, respectively.
For fair comparison across environments with different native interfaces, we standardize their task interfaces into a PDDL-style format.
For each environment, we prepare warm-up tasks totaling up to 20\% of the task-stream size, along with corresponding expert plans.
During warm-up, all methods process the same expert trajectories using their respective mechanisms, with $\ourmodel$ applying Neurosymbolic Generalization.
For VirtualHome and ALFWorld, we additionally evaluate generalization on unseen tasks with novel scene configurations and task goals.
In both environments, \textsc{Seen} denotes evaluation tasks from the main task stream, and \textsc{Unseen} denotes the corresponding separate evaluation set, containing 228 and 300 tasks, respectively.

\paragraph{Metrics.}
We report task-level metrics and their lifetime aggregates.
At the task level, we report Success Rate ($\mathrm{SR}$), Goal Condition ($\mathrm{GC}$)~\cite{test:alfred}, and Success weighted by Path Length ($\mathrm{SPL}$)~\cite{metric:spl}.
These are then aggregated over the full task stream via Average Performance ($\mathrm{AP}^{(K)}$) and Average Incremental Performance ($\mathrm{AIP}^{(K)}$)~\cite{metric:darpa, llea:survey}, computed at periodic evaluation blocks where $K$ denotes the final block.
When $\mathrm{SR}$ serves as the task metric, $\mathrm{AP}^{(K)}$ corresponds to final $\mathrm{SR}$, while $\mathrm{AIP}^{(K)}$ averages $\mathrm{AP}$ over all $K$ blocks, reflecting early and consistent success throughout the task stream.

\paragraph{Baselines.}
We compare with memory-based baselines in three categories:
(1) \textit{experience retrieval}, represented by RAP~\cite{mem:storage:rap};
(2) \textit{declarative memory}, including ExpeL~\cite{mem:declarative:expel}, A-Mem~\cite{mem:declarative:amem}, and NeSyC~\cite{nesy:nesyc}; and
(3) \textit{procedural memory}, including BoT~\cite{mem:procedural:bot}, ReasonFlux~\cite{mem:procedural:reasonflux}, and NeSyPr~\cite{nesy:nesypr}.
We also include an oracle setting, Gideon~\cite{nesy:gideon}, in which the agent is given complete environment knowledge and trained on planner-generated plans.
All methods use Qwen3-0.6B~\cite{lm:qwen3}, except ExpeL and A-Mem, which use Qwen3-1.7B for declarative memory construction and grounding.

Appendix~\ref{app:sec:evaluation} and Appendix~\ref{app:sec:baseline} provide details on the open-ended environments, metrics, and baselines.

\begin{table*}[b]
\caption{
Performance of embodied agents on lifelong learning and generalization in VirtualHome and ALFWorld. For unseen tasks, we report final AP after learning from the seen task stream.
}
\label{tab:main:1}
\begin{center}
\begin{sc}
{
\begin{adjustbox}{width=0.99\linewidth}
\begin{tabular}{l ccc ccc ccc}
    \toprule
    VirtualHome & \multicolumn{3}{c}{Seen AP$^{(5)}$} & \multicolumn{3}{c}{Seen AIP$^{(5)}$} & \multicolumn{3}{c}{Unseen AP} \\
    \cmidrule(rl){1-1} \cmidrule(rl){2-4} \cmidrule(rl){5-7} \cmidrule(rl){8-10}
    Method & SR (\%) & GC (\%) & SPL & SR (\%) & GC (\%) & SPL & SR (\%) & GC (\%) & SPL  \\
    \midrule
    RAP
    & \mstd{52.6}{2.8} & \mstd{55.1}{2.7} & \mstd{0.52}{0.03}
    & \mstd{44.2}{1.2} & \mstd{48.3}{1.6} & \mstd{0.44}{0.01}
    & \mstd{52.6}{6.0} & \mstd{56.9}{6.1} & \mstd{0.52}{0.06}  \\
    \rowcolor{lightgray!20}
    ExpeL$^\star$
    & \mstd{66.3}{5.1} & \mstd{70.5}{5.3} & \mstd{0.64}{0.05}
    & \mstd{62.7}{2.3} & \mstd{67.3}{2.7} & \mstd{0.60}{0.04}
    & \mstd{65.2}{6.0} & \mstd{70.1}{5.1} & \mstd{0.63}{0.05}  \\
    \rowcolor{lightgray!20}
    A-Mem$^\star$
    & \mstd{25.4}{8.0} & \mstd{29.5}{7.5} & \mstd{0.24}{0.08}
    & \mstd{30.0}{6.3} & \mstd{35.0}{6.3} & \mstd{0.28}{0.06}
    & \mstd{20.8}{0.2} & \mstd{25.5}{0.2} & \mstd{0.19}{0.01}  \\ 
    \rowcolor{lightgray!20}
    NeSyC
    & \mstd{60.4}{13.2} & \mstd{61.4}{11.9} & \mstd{0.60}{0.13}
    & \mstd{51.9}{14.6} & \mstd{53.4}{13.3} & \mstd{0.51}{0.15}
    & \mstd{61.0}{18.6} & \mstd{62.9}{16.9} & \mstd{0.61}{0.19}  \\
    BoT
    & \mstd{67.6}{6.3} & \mstd{71.3}{7.3} & \mstd{0.65}{0.08}
    & \mstd{61.8}{7.5} & \mstd{66.5}{7.8} & \mstd{0.60}{0.08}
    & \mstd{62.7}{7.9} & \mstd{67.0}{9.9} & \mstd{0.61}{0.10}  \\ 
    ReasonFlux
    & \mstd{64.9}{1.5} & \mstd{70.0}{1.4} & \mstd{0.64}{0.02}
    & \mstd{64.9}{1.5} & \mstd{70.0}{1.4} & \mstd{0.64}{0.02}
    & \mstd{58.9}{2.0} & \mstd{64.8}{0.9} & \mstd{0.58}{0.02}  \\ 
    NeSyPr
    & \mstd{64.2}{1.7} & \mstd{68.7}{1.3} & \mstd{0.64}{0.02}
    & \mstd{63.8}{1.6} & \mstd{68.5}{1.5} & \mstd{0.63}{0.02}
    & \mstd{42.3}{3.0} & \mstd{47.6}{3.1} & \mstd{0.42}{0.03}  \\
    \rowcolor{lightgray!20}
    $\ourmodel$ (Ours)
    & \bmstd{81.5}{1.0} & \bmstd{85.2}{1.5} & \bmstd{0.81}{0.01}
    & \bmstd{71.8}{2.2} & \bmstd{75.8}{2.5} & \bmstd{0.72}{0.02}
    & \bmstd{75.1}{1.2} & \bmstd{80.4}{1.1} & \bmstd{0.75}{0.01} \\

    \midrule
    Gideon (Oracle)
    & \mstd{99.7}{0.0} & \mstd{100.0}{0.0} & \mstd{1.00}{0.00}
    & \mstd{81.1}{1.9} & \mstd{83.3}{1.8} & \mstd{0.81}{0.02}
    & \mstd{88.8}{1.4} & \mstd{93.2}{1.0} & \mstd{0.89}{0.01} \\
    \bottomrule
    \toprule
    ALFWorld & \multicolumn{3}{c}{Seen AP$^{(5)}$} & \multicolumn{3}{c}{Seen AIP$^{(5)}$} & \multicolumn{3}{c}{Unseen AP} \\
    \cmidrule(rl){1-1} \cmidrule(rl){2-4} \cmidrule(rl){5-7} \cmidrule(rl){8-10}
    Method & SR (\%) & GC (\%) & SPL & SR (\%) & GC (\%) & SPL & SR (\%) & GC (\%) & SPL  \\
    \midrule
    RAP
    & \mstd{12.3}{0.5} & \mstd{26.2}{0.4} & \mstd{0.12}{0.00}
    & \mstd{11.9}{0.3} & \mstd{26.9}{0.5} & \mstd{0.12}{0.00}
    & \mstd{0.6}{0.6} & \mstd{13.5}{0.8} & \mstd{0.01}{0.01} \\
    \rowcolor{lightgray!20}
    ExpeL$^\star$
    & \mstd{9.2}{0.6} & \mstd{25.3}{1.1} & \mstd{0.09}{0.01}
    & \mstd{8.3}{0.5} & \mstd{24.3}{1.2} & \mstd{0.08}{0.00}
    & \mstd{3.7}{0.9} & \mstd{17.4}{1.7} & \mstd{0.04}{0.01}  \\ 
    \rowcolor{lightgray!20}
    A-Mem$^\star$
    & \mstd{1.3}{0.7} & \mstd{13.0}{3.1} & \mstd{0.01}{0.01}
    & \mstd{1.2}{0.3} & \mstd{12.9}{0.7} & \mstd{0.01}{0.00}
    & \mstd{0.7}{0.5} & \mstd{10.0}{2.6} & \mstd{0.01}{0.01} \\
    \rowcolor{lightgray!20}
    NeSyC
    & \mstd{40.9}{17.9} & \mstd{68.5}{19.9} & \mstd{0.41}{0.18}
    & \mstd{34.5}{19.6} & \mstd{59.7}{24.7} & \mstd{0.35}{0.20}
    & \mstd{43.7}{19.0} & \mstd{70.5}{21.1} & \mstd{0.44}{0.19} \\
    BoT
    & \mstd{4.1}{0.8} & \mstd{14.4}{3.5} & \mstd{0.04}{0.01}
    & \mstd{3.5}{1.2} & \mstd{13.5}{4.2} & \mstd{0.03}{0.01}
    & \mstd{2.0}{0.7} & \mstd{9.6}{2.9} & \mstd{0.02}{0.01}  \\ 
    ReasonFlux
    & \mstd{3.8}{0.9} & \mstd{16.6}{2.3} & \mstd{0.04}{0.01}
    & \mstd{3.8}{0.9} & \mstd{16.6}{2.3} & \mstd{0.04}{0.01}
    & \mstd{1.6}{0.8} & \mstd{12.5}{1.9} & \mstd{0.02}{0.01} \\
    NeSyPr
    & \mstd{26.0}{1.5} & \mstd{41.0}{3.2} & \mstd{0.26}{0.01}
    & \mstd{25.7}{1.8} & \mstd{40.8}{3.3} & \mstd{0.26}{0.02}
    & \mstd{7.0}{2.8} & \mstd{23.7}{4.6} & \mstd{0.07}{0.03} \\
    \rowcolor{lightgray!20}
    $\ourmodel$ (Ours)
    & \bmstd{76.8}{0.3} & \bmstd{81.4}{7.1} & \bmstd{0.77}{0.00}
    & \bmstd{56.6}{2.3} & \bmstd{69.8}{3.6} & \bmstd{0.56}{0.02}
    & \bmstd{65.8}{2.5} & \bmstd{76.6}{3.4} & \bmstd{0.66}{0.03} \\
    \midrule
    Gideon (Oracle)
    & \mstd{100.0}{0.0} & \mstd{100.0}{0.0} & \mstd{1.00}{0.00}
    & \mstd{71.1}{0.5} & \mstd{86.5}{0.6} & \mstd{0.71}{0.00}
    & \mstd{72.7}{0.3} & \mstd{86.5}{1.8} & \mstd{0.72}{0.00} \\
    \bottomrule
\end{tabular}
\end{adjustbox}
}
\end{sc}
\end{center}
\footnotesize $^\star$ Uses a larger 1.7B base LM
\end{table*}

\subsection{Main Result}\label{sec:eval:main}
To address \textcolor{blue}{\textbf{(Q1)}}, we evaluate $\ourmodel$ in VirtualHome and ALFWorld by measuring retention on \textsc{Seen} tasks after lifelong learning and generalization on \textsc{Unseen} sets.
Table~\ref{tab:main:1} compares $\ourmodel$ with 7 memory-based baselines and an oracle.
Across both environments, $\ourmodel$ achieves the highest non-oracle performance in all reported metrics for both \textsc{Seen} and \textsc{Unseen} evaluations.

In \textbf{VirtualHome}, under $\mathrm{SR}$, $\ourmodel$ achieves 81.5\% seen $\mathrm{AP}^{(5)}$, showing strong final performance after lifelong learning, and 71.8\% seen $\mathrm{AIP}^{(5)}$, indicating effective learning throughout the task stream.
On unseen tasks, $\ourmodel$ achieves 75.1\% $\mathrm{AP}$, indicating that acquired knowledge generalizes beyond the seen task stream.
Similar trends hold for $\mathrm{GC}$ and $\mathrm{SPL}$.
Compared with ExpeL and A-Mem, which use a $3\times$ larger base LM, $\ourmodel$ achieves stronger performance.
This suggests that declarative knowledge alone is insufficient, even when a stronger LM is used to ground that knowledge at inference time.
For procedural memory baselines, the relatively small gaps between seen $\mathrm{AP}^{(5)}$ and $\mathrm{AIP}^{(5)}$ suggest more limited learning gains over the task stream.
Their weaker unseen performance indicates that procedural knowledge reuse alone can remain tied to the seen task stream.

Unlike VirtualHome, \textbf{ALFWorld} requires the agent to bind action arguments that are not directly specified in the goal and must be inferred from multi-hop relations in the observation.
LM-centered baselines (RAP, ExpeL, A-Mem, BoT, ReasonFlux) remain below 13\% seen $\mathrm{AP}^{(5)}$ under $\mathrm{SR}$, showing that memory-augmented LM reasoning does not reliably resolve multi-hop argument binding.
Neurosymbolic methods benefit from symbolic structure, but NeSyC and NeSyPr still rely on a single form of knowledge, reaching 40.9\% and 26.0\% seen $\mathrm{AP}^{(5)}$ under $\mathrm{SR}$, respectively.
$\ourmodel$ achieves 76.8\% by coupling continual declarative rule revision with incremental adapter compilation, suggesting the benefits of knowledge compilation for lifelong learning in complex environments.

\begin{figure*}[t]
\begin{center}
\includegraphics[width=0.99\linewidth]{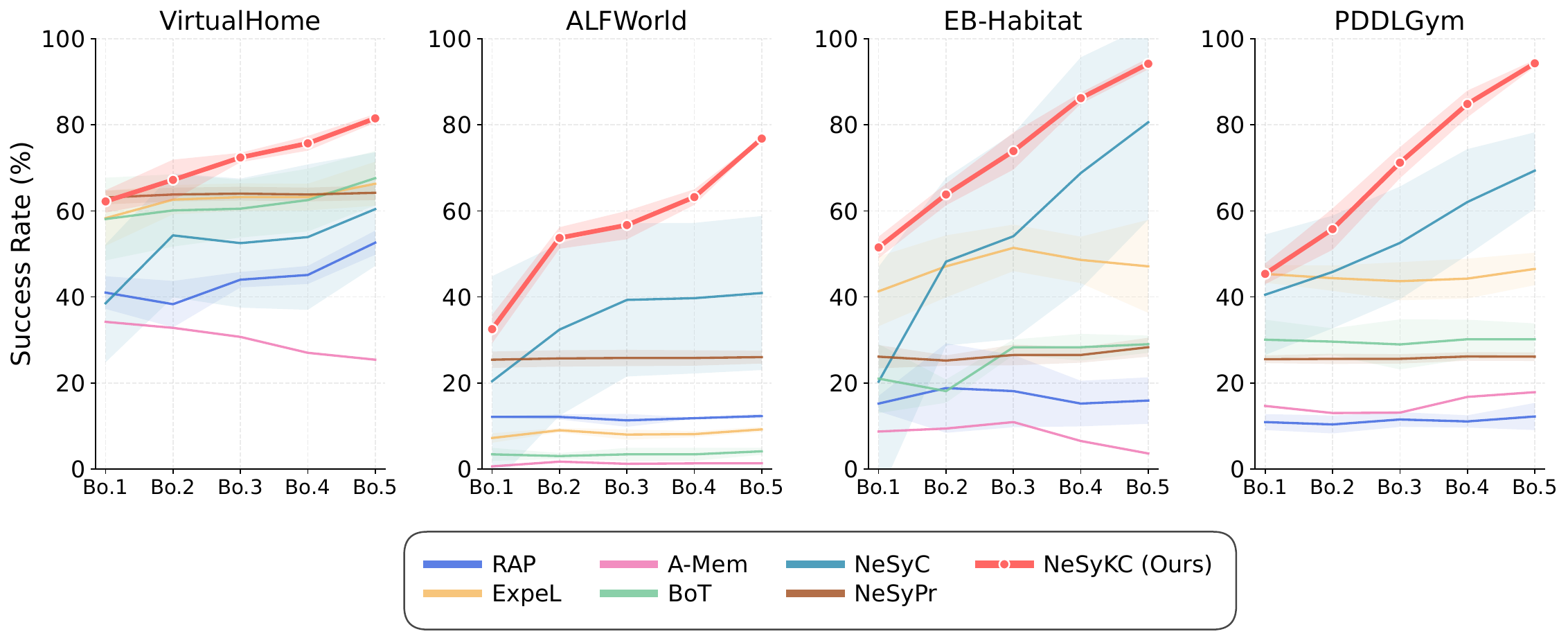}
\end{center}
\caption{
Performance of embodied agents in robustness evaluations across open-ended environments instantiated from four embodied benchmarks during lifelong learning, measured by $\mathrm{SR}$ over five evaluation blocks. \texttt{Bo.} denotes an evaluation block.
}
\label{fig:main:1}
\end{figure*}

To address \textcolor{blue}{\textbf{(Q2)}}, we examine robustness across open-ended environments during lifelong learning.
Figure~\ref{fig:main:1} tracks $\mathrm{SR}$ over 5 evaluation blocks in VirtualHome, ALFWorld, EB-Habitat, and PDDLGym.
Across all four environments, $\ourmodel$ consistently improves $\mathrm{SR}$, indicating effective learning throughout the task stream.
This suggests that $\ourmodel$ supports robust lifelong learning beyond benchmark-specific gains.
In contrast, baselines show less consistent trends across environments, with some methods plateauing after early gains and others improving only intermittently.

\subsection{Analysis of Knowledge Compilation}\label{sec:eval:ana:kc}

\begin{figure*}[ht]
\centering
\subfigure[Success rate across compilation rounds]{
    \centering
    \includegraphics[width=0.484\linewidth]{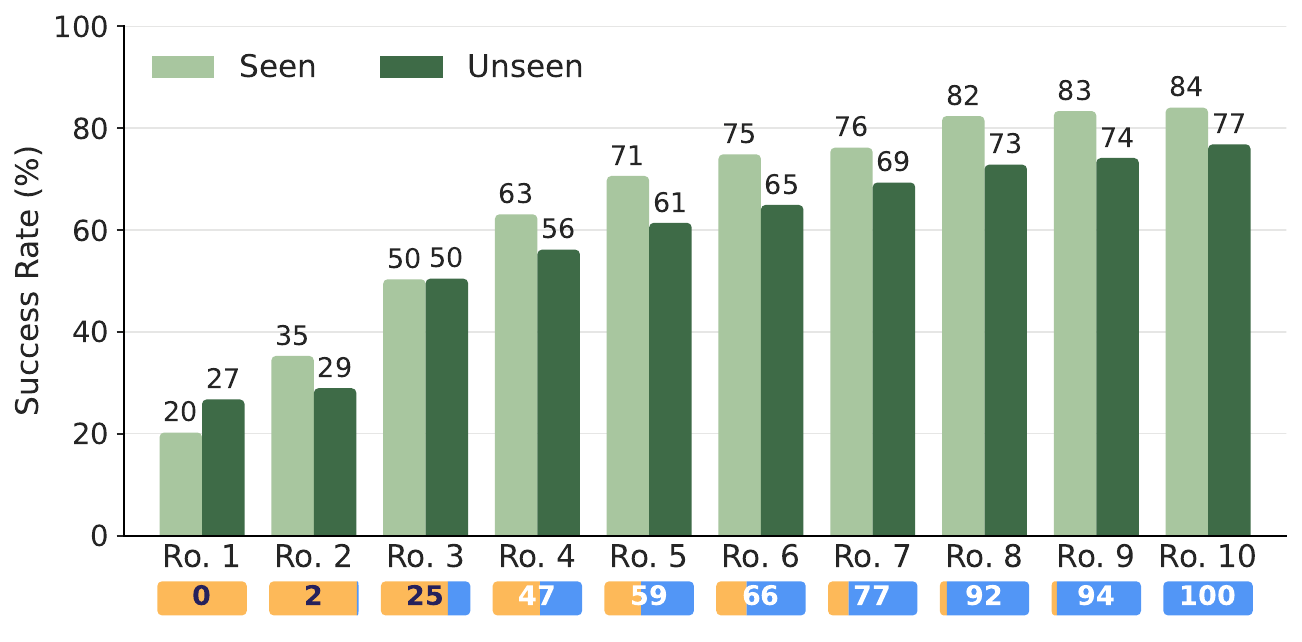}
    \label{fig:ana:1}
}
\hfill
\subfigure[Inference time across compilation rounds]{
    \centering
    \includegraphics[width=0.484\linewidth]{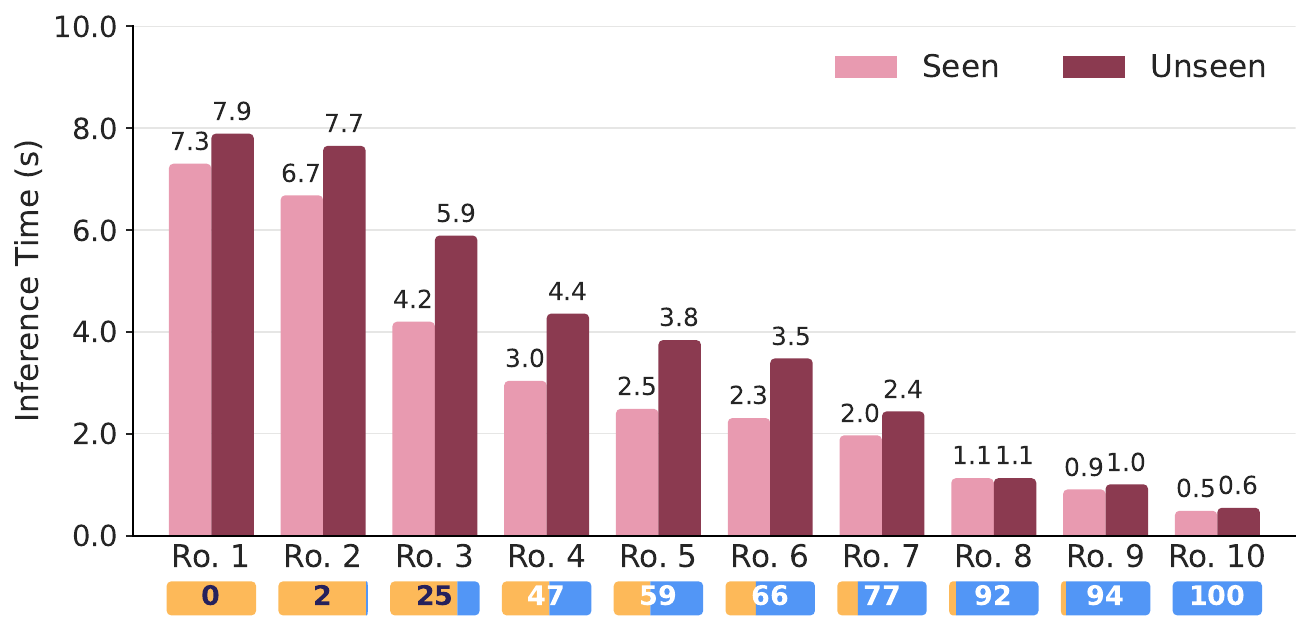}
    \label{fig:ana:2}
}
\caption{
Analysis of knowledge compilation over time as the declarative rule base evolves and the procedural adapter set expands.
The bars below the x-axis indicate the relative use of deliberate reasoning (\raisebox{-0.2ex}{\textcolor[HTML]{fdba59}{\faSquare}}) and efficient reasoning (\raisebox{-0.2ex}{\textcolor[HTML]{5397f6}{\faSquare}}) after each compilation round.
\texttt{Ro.} denotes the round.
}
\label{fig:ana}
\end{figure*}

To address \textcolor{blue}{\textbf{(Q3)}}, we analyze how knowledge compilation affects task performance and inference efficiency over the task stream in VirtualHome.
Figure~\ref{fig:ana} shows that repeated knowledge compilation simultaneously increases $\mathrm{SR}$ on both seen and unseen tasks and reduces inference time.
The bars below the x-axis further show a shift from deliberate to efficient reasoning, indicating that later rounds increasingly rely on compiled procedures rather than symbolic deliberation.
From \texttt{Ro.1} to \texttt{Ro.10}, $\mathrm{SR}$ rises from 20\% to 84\% on seen tasks and from 27\% to 77\% on unseen tasks.
Over the same rounds, inference time decreases from 7.3s to 0.5s on seen tasks and from 7.9s to 0.6s on unseen tasks.

\subsection{Analysis of Real-world Deployment}\label{sec:eval:ana:real}

\begin{figure*}[h]
\centering
\subfigure[FR3 deployment in an office desk setting for a desk-cleaning task]
{
    \centering
    \includegraphics[width=0.988\linewidth]{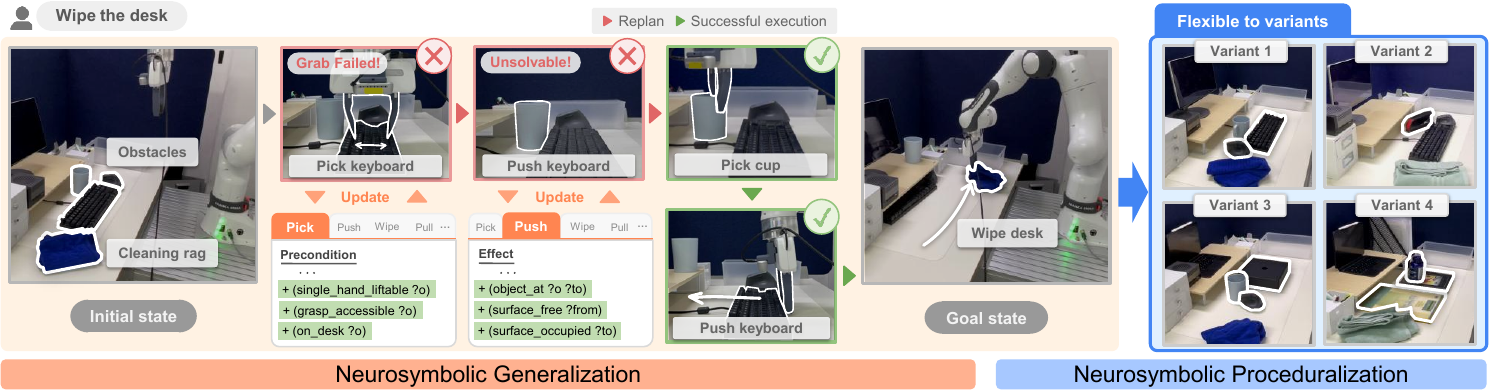}
    \label{fig:vis:1}
}
\subfigure[UR7e deployment in a kitchen setting for a light-meal preparation task]
{
    \centering
    \includegraphics[width=0.988\linewidth]{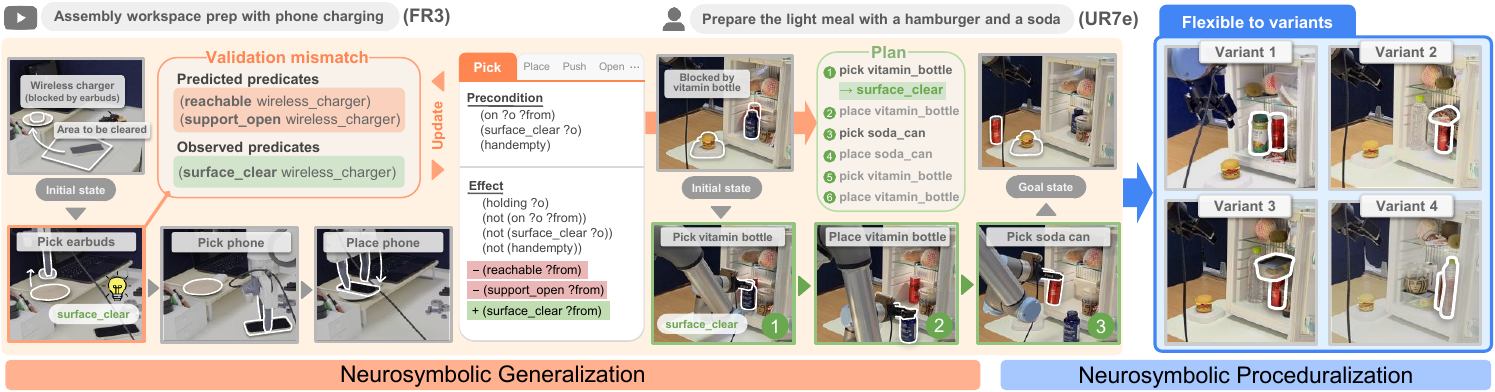}
    \label{fig:vis:2}
}
\caption{
Analysis of real-world robotic deployments on Franka Research 3 (FR3) and UR7e
}
\label{fig:vis}
\end{figure*}

To address \textcolor{blue}{\textbf{(Q4)}}, we conduct real-world deployment experiments on two robots, testing whether $\ourmodel$ can continue learning during deployment and reuse the acquired knowledge in later tasks.

In \textbf{Figure~\ref{fig:vis:1}}, the FR3 deployment demonstrates how experience from a failure is fed back into declarative rule revision and how the revised knowledge is used to derive procedures for later reuse.
In the desk cleaning scenario, the current rule base leads the agent to attempt picking the keyboard, failing to account for object graspability under the gripper size constraint.
After rule revision, the agent replans and pushes the keyboard and mouse under the monitor stand before wiping the desk.
With Generalization alone, the revised rule base achieves 80.0\% success across the base task and 4 variants, but residual conditions such as \texttt{(on\_desk ?o)} still make execution sensitive to object configurations.
Adding Proceduralization raises success to 97.8\% by compiling the resulting procedures into adapters.
This indicates that compiled procedures complement the LM's pretrained reasoning.

In \textbf{Figure~\ref{fig:vis:2}}, the UR7e deployment demonstrates how $\ourmodel$ extends knowledge through a demonstration transferred from a different robot.
The transferred FR3 demonstration provides new experience through which the UR7e agent can update its current rule base.
In the demonstration, the FR3 robot picks earbuds from the wireless charger, clearing the charger for later phone placement.
Because the current rule base cannot account for this experience, symbolic rule validation identifies the mismatch, and LM-based rule induction proposes a revision to capture the clearing effect of removing an obstruction.
In the UR7e kitchen setting, the revised rule base guides the agent to clear obstacles before retrieving a soda can from the refrigerator and placing it next to a hamburger.
With full knowledge compilation, $\ourmodel$ achieves 100.0\% success across the base task and 4 variants.

Detailed real-world experimental settings and additional results are provided in Appendix~\ref{app:subsec:realworld}.

\subsection{Ablation Study}\label{sec:eval:abl}

\begin{figure*}[ht]
    \begin{minipage}[t]{.535\linewidth}
    \captionof{table}{Ablation on components of $\ourmodel$}
    \begin{center}
    \begin{sc}
    {
    \begin{adjustbox}{width=0.99\linewidth}
    \begin{tabular}{l cc cc}
    \toprule
    VirtualHome & \multicolumn{2}{c}{Seen AP$^{(5)}$} & \multicolumn{2}{c}{Unseen AP}  \\
     \cmidrule(rl){1-1} \cmidrule(rl){2-3} \cmidrule(rl){4-5}
    Method & SR (\%) & GC (\%) & SR (\%) & GC (\%) \\
    \midrule
    $\ourmodel$ (Full)
    & \mstd{81.5}{1.0} & \mstd{85.2}{1.5} & \mstd{75.1}{1.2} & \mstd{80.4}{1.1}  \\
     \ w/o. \textnormal{process (\romannumeral 1)}
    & \mstd{67.6}{2.3} & \mstd{71.5}{2.6} & \mstd{46.7}{7.1} & \mstd{53.0}{5.0}  \\
     \ w/o. \textnormal{process (\romannumeral 2)}
    & \mstd{54.8}{11.3} & \mstd{55.4}{11.3} & \mstd{54.3}{12.5} & \mstd{55.4}{13.5}  \\
    \ w. stream variation
    & \mstd{80.2}{2.4} & \mstd{84.4}{2.2} & \mstd{73.1}{2.3} & \mstd{78.9}{1.6}  \\
    \bottomrule
    \end{tabular}
    \end{adjustbox}
    }
    \end{sc}
    \end{center}
    \label{tab:abl}
    \end{minipage}
    \hfill
    \begin{minipage}[t]{.45\linewidth}
    \captionof{table}{Variation in base LM for $\ourmodel$}
    \begin{center}
    \begin{sc}
    {
    \begin{adjustbox}{width=0.99\linewidth}
    \begin{tabular}{l cc cc}
    \toprule
    VirtualHome & \multicolumn{2}{c}{Seen AP$^{(5)}$} & \multicolumn{2}{c}{Unseen AP}  \\
     \cmidrule(rl){1-1} \cmidrule(rl){2-3} \cmidrule(rl){4-5}
    Base LM & SR (\%) & GC (\%) & SR (\%) & GC (\%) \\
    \midrule
    Qwen3-0.6B
    & \mstd{81.5}{1.0} & \mstd{85.2}{1.5} & \mstd{75.1}{1.2} & \mstd{80.4}{1.1}  \\
    Qwen3.5-0.8B
    & \mstd{84.9}{1.9} & \mstd{88.9}{1.6} & \mstd{83.0}{1.8} & \mstd{88.1}{2.8}  \\
    Llama3.2-1B
    & \mstd{82.5}{0.4} & \mstd{86.6}{0.8} & \mstd{81.3}{1.1} & \mstd{86.4}{0.8}  \\
    Llama3.2-3B
    & \mstd{85.4}{1.3} & \mstd{88.9}{1.2} & \mstd{83.2}{1.5} & \mstd{87.8}{1.6}  \\
    \bottomrule
    \end{tabular}
    \end{adjustbox}
    }
    \end{sc}
    \end{center}
    \label{tab:lm}
    \end{minipage}
\end{figure*}

To address \textcolor{blue}{\textbf{(Q5)}}, we examine the contribution of each core process of $\ourmodel$ through ablation studies and assess its robustness to changes in task order and base LM choice.

Table~\ref{tab:abl} shows that removing either process degrades performance.
Removing process (\romannumeral 1) lowers \textsc{Seen} and \textsc{Unseen} $\mathrm{AP}$ under $\mathrm{SR}$ by 13.9\% and 28.4\%, respectively, showing the importance of Neurosymbolic Generalization for unseen task generalization.
Removing process (\romannumeral 2) lowers \textsc{Seen} and \textsc{Unseen} $\mathrm{AP}$ under $\mathrm{SR}$ by 26.7\% and 20.8\%, respectively, with higher variance, showing that Neurosymbolic Proceduralization supports performance and stability.
In contrast, performance under stream variation remains close to $\ourmodel$ (Full), suggesting robustness to changes in task order.

Table~\ref{tab:lm} shows that $\ourmodel$ remains effective across base LMs from different families, sizes, and versions.
For example, using Llama3.2-3B instead of Qwen3-0.6B increases \textsc{Seen} $\mathrm{SR}$ from 81.5\% to 85.4\% and \textsc{Unseen} $\mathrm{SR}$ from 75.1\% to 83.2\%.
These results suggest that base LM choice can further improve generalization, while $\ourmodel$ maintains strong performance across all evaluated settings.

\section{Conclusion}\label{sec:con}
We introduce $\ourmodel$, a memory-based lifelong learning framework for embodied agents in which a shared symbolic representation mediates continual declarative knowledge formation and incremental compilation into procedural knowledge.
By coupling an evolving declarative rule base with a procedural adapter set, $\ourmodel$ reorganizes accumulated experience into explicit knowledge and makes rule-derived procedures available within the LM.
Experiments across four embodied benchmarks and two real-world robots show that $\ourmodel$ generalizes to unseen tasks, improves inference efficiency over time, and continues learning after deployment.

\paragraph{Limitation and future work.}
A limitation of our study is that lifelong learning is evaluated primarily in single-agent settings, where each agent accumulates experience and updates its knowledge over time.
In multi-agent settings, differences in agent capabilities and environmental contexts introduce additional challenges in validating and reusing knowledge across agents.
Future work will extend this setting to systematic cross-agent experience sharing, where knowledge acquired by one agent can be transferred to and reused by another, as motivated by Figure~\ref{fig:vis:2}.

\newpage
\section*{Acknowledgment}
This work was supported
by the Institute of Information \& Communications Technology Planning \& Evaluation (IITP) grants funded by the Korea government (MSIT)
(RS-2025-02218768, Accelerated Insight Reasoning via Continual Learning (70\%);
RS-2025-25442569, AI Star Fellowship Support Program (Sungkyunkwan Univ.) (10\%)),
by the National Research Foundation of Korea (NRF) grant funded by the Korea government (MSIT) (RS-2026-25474409, 10\%),
and by Samsung Electronics Co., Ltd. (10\%).

\bibliographystyle{unsrt}
\bibliography{paper_ref}

\clearpage
\newpage

\clearpage

\newcommand{\makeapptitle}[2]{%
  \begin{center}
    \vskip 0.1in
    {\textls[200]{\MakeUppercase{APPENDIX}}}\\[12pt]
    \hrule height 3pt
    \vskip 0.25in
    \vskip -\parskip
    {\LARGE\bfseries #1\par}
    \vskip 4pt
    {\small\itshape #2\par}
    \vskip 0.29in
    \vskip -\parskip
    \hrule height 1pt
    \vskip 0.09in
  \end{center}
}

{
\hypersetup{hidelinks}
\appendix

\makeapptitle
  {NeSyKC: Neurosymbolic Knowledge Compilation\\[1pt] For Lifelong Learning Embodied Agents}

\vspace{15pt} 
\hspace*{0em}{\large\bfseries Appendix Contents}
\par\vspace{-5pt} 
\startcontents[appendix]
\printcontents[appendix]{l}{1}{\setcounter{tocdepth}{3}}
}

\clearpage

\section{Details of Neurosymbolic Knowledge Compilation}
We provide additional details of $\ourmodel$ beyond the main text.
We describe
how the agent interacts with the environment,
how deliberate reasoning with symbolic tools and adapter-supported LM inference are used during task execution,
how collected experience is used to update the declarative rule base $\mathcal{R}_n$,
and how rule-derived procedures are compiled into the procedural adapter set $\mathcal{A}_n$.

For each task $\mathcal{T}_n$, the agent receives a goal $g_n$ and observes the current environment state $s_t$ at each step $t$.
Conditioned on $(s_t, g_n)$ and the current knowledge state $(\mathcal{R}_{n-1}, \mathcal{A}_{n-1})$, $\ourmodel$ selects an action $a_t$ through either deliberate reasoning with symbolic tools or adapter-supported LM inference.
After executing $a_t$, the agent observes the next state $s_{t+1}$ and records the transition $e_t = (s_t, a_t, s_{t+1})$.
The transitions collected during $\mathcal{T}_n$ form the task experience $\mathcal{D}_n = (g_n, \{e_t\}_{t=0}^{T-1})$.

In early rounds, when $\mathcal{A}_{n-1}$ provides limited coverage of the procedural guidance needed for task execution due to the small number of compiled adapters, the agent primarily relies on deliberate reasoning with symbolic tools.
When using deliberate reasoning with symbolic tools, the agent performs verifiable planning from $s_t$ toward $g_n$ under $\mathcal{R}_{n-1}$ by checking action preconditions and effects.
If symbolic planning does not yield a valid grounded action sequence, the agent can fall back to LM-based symbolic reasoning~\cite{symbcot}.
In this fallback mode, the LM proposes a grounded action sequence conditioned on $s_t$, $g_n$, the available predicates, the action signatures, and $\mathcal{R}_{n-1}$.
In either case, the agent selects the next action from the resulting sequence for execution.
As Neurosymbolic Generalization expands and refines the rule base and Neurosymbolic Proceduralization incrementally compiles verified procedures into adapters, the agent increasingly relies on adapter-supported LM inference.
Algorithm~\ref{alg:framework} summarizes the task-level process of $\ourmodel$, covering action selection, experience collection, declarative rule base updates, and procedural adapter set expansion.

\begin{algorithm}[H]
\caption{Neurosymbolic Knowledge Compilation}
\label{alg:framework}
\begin{algorithmic}[1]
\REQUIRE Task stream $\mathcal{S}=(\mathcal{T}_1,\ldots,\mathcal{T}_N)$, maximum horizon $H$, environment $env$, initial declarative rule base $\mathcal{R}_0$, initial procedural adapter set $\mathcal{A}_0$
\ENSURE Final knowledge state $\theta_N=(\mathcal{R}_N,\mathcal{A}_N)$

\STATE $\mathcal{D}_{\leq 0}\gets \emptyset$
\FOR{$n=1,\ldots,N$}
    \STATE $(s_0, g_n) \gets env.\mathrm{reset}(\mathcal{T}_n)$
    \STATE $\mathcal{E}_n\gets ()$
    \FOR{$t=0,\ldots,H-1$}
        \STATE $a_t\gets \ourmodel(s_t,g_n;\mathcal{R}_{n-1},\mathcal{A}_{n-1})$
        \STATE $s_{t+1} \gets env.\mathrm{step}(a_t)$
        \STATE $e_t\gets(s_t,a_t,s_{t+1})$
        \STATE $\mathcal{E}_n\gets \mathcal{E}_n \mathbin{\|} e_t$
        \IF{$s_{t+1}\models g_n$}
            \STATE \textbf{break}
        \ENDIF
    \ENDFOR
    \STATE $\mathcal{D}_n\gets (g_n,\mathcal{E}_n)$
    \STATE $\mathcal{D}_{\leq n}\gets \mathcal{D}_{\leq n-1}\cup\{\mathcal{D}_n\}$
    \STATE $\mathcal{R}_n\gets \mathrm{Neurosymbolic\ Generalization}(\mathcal{R}_{n-1},\mathcal{D}_n,\mathcal{D}_{\leq n})$ \algsec{sec:method:sub1}
    \STATE $\mathcal{A}_n\gets \mathrm{Neurosymbolic\ Proceduralization}(\mathcal{R}_n,\mathcal{D}_n,\mathcal{A}_{n-1})$ \algsec{sec:method:sub2}
\ENDFOR
\end{algorithmic}
\end{algorithm}

\subsection{Neurosymbolic Generalization}
Neurosymbolic Generalization updates the declarative rule base by inducing candidate symbolic rules from task experience with the LM and validating them through symbolic execution over accumulated episodes.
The rule induction step derives candidate rules from the current task experience $\mathcal{D}_n$, using the existing rule base $\mathcal{R}_{n-1}$ as context.
Rule validation then evaluates the resulting candidate rule base against the accumulated episodes $\mathcal{D}_{\leq n} = \{\mathcal{D}_i\}_{i=1}^n$, favoring rule bases that are compatible with successful episodes while penalizing those that also explain failed episodes.

LM rule induction and symbolic rule validation form an iterative refinement loop.
At each refinement iteration, the LM derives grounded rule instances from the transitions in $\mathcal{D}_n$ and lifts them into candidate action schemas, using the existing rule base $\mathcal{R}_{n-1}$ as context.
These schemas are assembled into a candidate rule base $\hat{\mathcal{R}}_n$ by tentatively updating $\mathcal{R}_{n-1}$.
The symbolic validator regrounds the corresponding schemas and executes them over the accumulated episodes in $\mathcal{D}_{\leq n}$, comparing the predicted next states with the observed next states.
When inconsistencies are detected, the validation result is returned as feedback for refinement, specifying the inconsistent action instance, the mismatch between predicted and observed states, and whether the episode is successful or failed.

The validation feedback is provided to the LM for the next refinement iteration.
For example, observed state changes that are not predicted by the candidate schema indicate possible missing effects, predicted state changes that are absent from the observed next state indicate unsupported or overgeneralized effects, and observed actions that are inapplicable under the candidate schema indicate overly restrictive or inconsistent preconditions.
If a failed episode is fully validated by the candidate rule base, the feedback prompts the LM to revise the relevant preconditions or effects so that the failed behavior is no longer accepted as valid.

After the refinement loop, the candidate rule base is adopted only if its validation score exceeds that of the current rule base $\mathcal{R}_{n-1}$.
Otherwise, $\mathcal{R}_{n-1}$ is retained.
Algorithm~\ref{alg:generalization} summarizes Neurosymbolic Generalization, and Figure~\ref{app:fig:symbolic_rule_examples} shows examples of symbolic rules in the declarative rule base.

\begin{algorithm}[H]
\caption{Neurosymbolic Generalization}
\label{alg:generalization}
\begin{algorithmic}[1]
\REQUIRE Current rule base $\mathcal{R}_{n-1}$, current experience $\mathcal{D}_n\!=\!(g_n,\mathcal{E}_n)$, accumulated experiences $\mathcal{D}_{\leq n}$, maximum refinement iterations $M$
\ENSURE Updated rule base $\mathcal{R}_n$
\STATE $\mathcal{F}\gets \emptyset$
\STATE $m\gets 0$

\REPEAT
    \STATE $m\gets m+1$
    \STATE \textcolor{blue}{\textit{/* LM rule induction */}}
    \FOR{each transition $e_t=(s_t,a_t,s_{t+1})$ in $\mathcal{E}_n$}
        \STATE $\rho_t \gets \Phi_{\mathrm{LM}}(e_t,\mathcal{R}_{n-1}; \mathcal{F})$ \algeq{eq:lm}
    \ENDFOR
    \FOR{each action identifier $\alpha$ appearing in $\mathcal{E}_n$}
        \STATE $\mathcal{P}_\alpha\gets\{\rho_t\mid a_t=(\alpha,\sigma_t)\}$
        \STATE $\hat{r}_\alpha\gets \Phi_{\mathrm{LM}}(\mathcal{P}_\alpha,\mathcal{R}_{n-1}; \mathcal{F})$ \algeq{eq:lm}
    \ENDFOR

    \STATE $\hat{\mathcal{R}}_n \gets \mathcal{R}_{n-1}$
    \FOR{each candidate schema $\hat{r}_\alpha$}
        \STATE Update $\hat{\mathcal{R}}_n$ by replacing the schema for $\alpha$ with $\hat{r}_\alpha$
    \ENDFOR

    \STATE $\mathcal{F}\gets \emptyset$
    \STATE Initialize the score accumulator for $J(\hat{\mathcal{R}}_n)$
    \STATE \textcolor{blue}{\textit{/* Symbolic rule validation */}}
    \FOR{each episode $\mathcal{D}_i=(g_i,\{e_t^i\})$ in $\mathcal{D}_{\leq n}$}
        \STATE Reground and execute each observed action symbolically under $\hat{\mathcal{R}}_n$ \algeq{eq:val}
        \STATE Compare predicted next states with observed next states \algeq{eq:val}
        \STATE Update $J(\hat{\mathcal{R}}_n)$ using transition-level and episode-level consistency \algeq{eq:score}
    \ENDFOR
    \STATE Set $\mathcal{F}$ to the resulting validation feedback
\UNTIL{$\mathcal{F}=\emptyset$ or $m=M$}
\STATE Compute $J(\mathcal{R}_{n-1})$ on $\mathcal{D}_{\leq n}$ using the same validation procedure
\IF{$J(\hat{\mathcal{R}}_n) > J(\mathcal{R}_{n-1})$}
    \STATE $\mathcal{R}_n \gets \hat{\mathcal{R}}_n$
\ELSE
    \STATE $\mathcal{R}_n \gets \mathcal{R}_{n-1}$
\ENDIF
\RETURN $\mathcal{R}_n$
\end{algorithmic}
\end{algorithm}

\newpage
\definecolor{darkgray}{rgb}{0.2,0.2,0.2}
\definecolor{lightgray}{rgb}{0.95,0.95,0.95}
\begin{figure*}[t]
\centering
\begin{tcolorbox}[
    colback=lightgray,
    colframe=darkgray,
    coltitle=white,
    title=Examples of symbolic rules,
    fonttitle=\bfseries,
    arc=1mm,
    width=0.95\linewidth,
    boxsep=2pt,
    left=3pt,
    right=3pt,
    top=3pt,
    bottom=3pt,
    valign=top,
]
\footnotesize
\texttt{(:action grab} \\
\texttt{\hspace*{1em}:parameters (?char - character ?obj - object)} \\
\texttt{\hspace*{1em}:precondition (and} \\
\texttt{\hspace*{2em}(grabbable ?obj)} \\
\texttt{\hspace*{2em}(movable ?obj)} \\
\texttt{\hspace*{2em}(next\_to ?char ?obj))} \\
\texttt{\hspace*{1em}:effect (and} \\
\texttt{\hspace*{2em}(holds\_rh ?char ?obj)))} \\

\texttt{(:action put\_on} \\
\texttt{\hspace*{1em}:parameters (?char - character ?obj1 - object ?obj2 - object)} \\
\texttt{\hspace*{1em}:precondition (and} \\
\texttt{\hspace*{2em}(grabbable ?obj1)} \\
\texttt{\hspace*{2em}(movable ?obj1)} \\
\texttt{\hspace*{2em}(surfaces ?obj2))} \\
\texttt{\hspace*{1em}:effect (and} \\
\texttt{\hspace*{2em}(obj\_next\_to ?obj1 ?obj2)} \\
\texttt{\hspace*{2em}(obj\_next\_to ?obj2 ?obj1)} \\
\texttt{\hspace*{2em}(obj\_ontop ?obj1 ?obj2)} \\
\texttt{\hspace*{2em}(not (holds\_rh ?char ?obj1))))} \\

\texttt{(:action plug\_in} \\
\texttt{\hspace*{1em}:parameters (?char - character ?obj - object)} \\
\texttt{\hspace*{1em}:precondition (and} \\
\texttt{\hspace*{2em}(has\_plug ?obj)} \\
\texttt{\hspace*{2em}(has\_switch ?obj)} \\
\texttt{\hspace*{2em}(next\_to ?char ?obj)} \\
\texttt{\hspace*{2em}(off ?obj)} \\
\texttt{\hspace*{2em}(plugged\_out ?obj))} \\
\texttt{\hspace*{1em}:effect (and} \\
\texttt{\hspace*{2em}(plugged\_in ?obj)} \\
\texttt{\hspace*{2em}(not (plugged\_out ?obj))))} \\

\texttt{(:action switch\_on} \\
\texttt{\hspace*{1em}:parameters (?char - character ?obj - object)} \\
\texttt{\hspace*{1em}:precondition (and} \\
\texttt{\hspace*{2em}(clean ?obj)} \\
\texttt{\hspace*{2em}(has\_plug ?obj)} \\
\texttt{\hspace*{2em}(has\_switch ?obj)} \\
\texttt{\hspace*{2em}(next\_to ?char ?obj)} \\
\texttt{\hspace*{2em}(off ?obj)} \\
\texttt{\hspace*{2em}(plugged\_in ?obj))} \\
\texttt{\hspace*{1em}:effect (and} \\
\texttt{\hspace*{2em}(on ?obj)} \\
\texttt{\hspace*{2em}(not (off ?obj))))} \\

\texttt{(:action switch\_off} \\
\texttt{\hspace*{1em}:parameters (?char - character ?obj - object)} \\
\texttt{\hspace*{1em}:precondition (and} \\
\texttt{\hspace*{2em}(has\_plug ?obj)} \\
\texttt{\hspace*{2em}(has\_switch ?obj))} \\
\texttt{\hspace*{1em}:effect (and} \\
\texttt{\hspace*{2em}(off ?obj)} \\
\texttt{\hspace*{2em}(not (on ?obj))))} \\

\texttt{(:action open} \\
\texttt{\hspace*{1em}:parameters (?char - character ?obj - object)} \\
\texttt{\hspace*{1em}:precondition (and} \\
\texttt{\hspace*{2em}(can\_open ?obj)} \\
\texttt{\hspace*{2em}(containers ?obj))} \\
\texttt{\hspace*{1em}:effect (and} \\
\texttt{\hspace*{2em}(open ?obj)} \\
\texttt{\hspace*{2em}(not (closed ?obj))))} \\
\texttt{...}
\end{tcolorbox}
\vspace{-5pt}
\caption{
Examples of symbolic rules in the declarative rule base
}
\label{app:fig:symbolic_rule_examples}
\end{figure*}

\clearpage
\subsection{Neurosymbolic Proceduralization}
Given the grounded procedural guidance $\mathcal{D}_n^{\mathrm{proc}}$, we provide additional details on incremental adapter compilation in Neurosymbolic Proceduralization.
This step compiles the derived procedures into an expandable set of neural adapters attached to the frozen LM, without replaying previously compiled procedures or applying gradient updates to the base LM.
Following the self-expansion strategy in~\cite{cl:sema}, the update is applied independently to each LM layer equipped with adapters.
Here, we keep the layer index explicit.
Let $\mathcal{L}_A$ denote the set of LM layers equipped with adapters.
Before the current update, each layer $l \in \mathcal{L}_A$ maintains an adapter set:
\begin{equation}
    \mathcal{A}_{n-1}^l = \{(d_i^l, f_i^l)\}_{i=1}^{K_{n-1}^l}.
\end{equation}
$K_{n-1}^l$ denotes the number of adapters at layer $l$ before the update.
Each adapter consists of a procedure descriptor $d_i^l(\cdot)$ and a procedure unit $f_i^l(\cdot)$, with separate trainable parameters.
The procedure descriptor assesses whether procedural guidance is covered by existing adapters, while the procedure unit, implemented as an MLP, transforms LM hidden states to support grounded procedure prediction.

\paragraph{Procedure descriptor.}
For each layer $l$, we instantiate each procedure descriptor $d_i^l(\cdot)$ as an autoencoder over the hidden state sequence of the frozen LM at that layer.
For variable-length inputs, we implement each descriptor as a transformer-based sequence autoencoder that reconstructs the hidden state sequence under the corresponding attention mask.
For each sample $(s_t,g_n,p_t) \in \mathcal{D}_n^{\mathrm{proc}}$, we form an input sequence by concatenating textual representations of the state $s_t$, the goal $g_n$, and the grounded procedure $p_t$.
Let $\mathbf{H}_{t,\mathrm{full}}^l$ denote the corresponding hidden state sequence at layer $l$.
The reconstruction loss of $d_i^l$ on the current procedural guidance is:
\begin{equation}
    \mathcal{L}_{\mathrm{desc}}^{l,i}
    = \frac{1}{|\mathcal{D}_n^{\mathrm{proc}}|}
    \sum_{(s_t,g_n,p_t)\in\mathcal{D}_n^{\mathrm{proc}}}
    \left\|
    \mathbf{H}_{t,\mathrm{full}}^l
    - d_i^l(\mathbf{H}_{t,\mathrm{full}}^l)
    \right\|_2^2 .
\end{equation}
In implementation, the reconstruction norm is evaluated only over non-padding positions indicated by the attention mask.
For coverage assessment, this loss is evaluated for each existing descriptor using the full sequence that contains $s_t$, $g_n$, and $p_t$.
The resulting reconstruction error is compared against the descriptor's running statistics to determine whether the current procedural guidance is already covered by existing adapters at layer $l$.
Existing descriptors are not retrained during this step.
If a new adapter is added, its descriptor is trained on $\mathcal{D}_n^{\mathrm{proc}}$ using the same reconstruction objective.
Using the full sequence allows descriptor matching to account for the grounded procedure associated with the state and goal, rather than only the familiarity of the state and goal context.

\paragraph{Procedure unit.}
Descriptor-based coverage assessment uses hidden states from the full sequence containing $s_t$, $g_n$, and $p_t$.
However, the target grounded procedure $p_t$ is not available during task execution.
Therefore, adapter routing and grounded procedure prediction are conditioned only on $s_t$ and $g_n$.
Let $\mathbf{H}_{t, \mathrm{ctx}}^l$ denote the hidden state sequence at layer $l$ for the textual context formed from $(s_t,g_n)$.
During adapter training, the layer-wise routing function $u^l(\cdot)$ computes weights for the procedure units from $\mathbf{H}_{t,\mathrm{ctx}}^l$:
\begin{equation}
    \mathbf{w}_t^l
    =
    \mathrm{TopK}\!\left(
    \mathrm{softmax}\!\left(u^l(\mathbf{H}_{t,\mathrm{ctx}}^l)\right)
    \right).
\end{equation}
After coverage assessment and any required adapter expansion, the selected procedure units are combined with the context hidden states during training through residual composition:
\begin{equation}
    \mathbf{H}_{t,\mathrm{out}}^l
    =
    \mathbf{H}_{t,\mathrm{ctx}}^l
    +
    \sum_{i=1}^{K_n^l}
    w_{t,i}^l f_i^l(\mathbf{H}_{t,\mathrm{ctx}}^l).
\end{equation}
Thus, each procedure unit receives only the hidden states induced by the state and goal context as input.
When a new adapter is added at layer $l$, its descriptor is first trained with the reconstruction objective above.
The new procedure unit and the new routing component are then trained on $\mathcal{D}_n^{\mathrm{proc}}$ using a causal language modeling loss to predict the tokens of $p_t$ and auxiliary objectives to guide adapter routing.
During this training, the base LM, previously learned descriptors, previously learned procedure units, and previous routing parameters remain frozen.
The descriptor $d_{K_n^l}^l$ and procedure unit $f_{K_n^l}^l$ are incorporated into $\mathcal{A}_n^l$, and the corresponding routing component is added to $u^l$.
Algorithm~\ref{alg:proceduralization} summarizes Neurosymbolic Proceduralization.

\begin{algorithm}[H]
\caption{Neurosymbolic Proceduralization}
\label{alg:proceduralization}
\begin{algorithmic}[1]
\REQUIRE Updated rule base $\mathcal{R}_n$, current experience $\mathcal{D}_n\!=\!(g_n,\mathcal{E}_n)$, previous procedural adapter set $\mathcal{A}_{n-1}$, adapter-equipped layers $\mathcal{L}_A$, coverage threshold $\tau$
\ENSURE Updated procedural adapter set $\mathcal{A}_n$
\STATE $\mathcal{D}_n^{\mathrm{proc}}\gets \emptyset$

\STATE \textcolor{blue}{\textit{/* Symbolic procedure grounding */}}
\FOR{each transition $e_t=(s_t,a_t,s_{t+1})$ in $\mathcal{E}_n$}
    \STATE $q_t\gets(a_t,\ldots,a_{T-1})$
    \STATE $p_t\gets \Phi_{\mathrm{GRO}}(s_t, g_n, q_t;\mathcal{R}_n)$
    \IF{$p_t$ exists}
        \STATE $\mathcal{D}_n^{\mathrm{proc}}\gets \mathcal{D}_n^{\mathrm{proc}}\cup\{(s_t,g_n,p_t)\}$
    \ENDIF
\ENDFOR

\IF{$\mathcal{D}_n^{\mathrm{proc}}=\emptyset$}
    \RETURN $\mathcal{A}_{n-1}$
\ENDIF

\STATE $\mathcal{A}_n\gets \mathcal{A}_{n-1}$
\STATE $\mathcal{L}_{\mathrm{new}}\gets \emptyset$

\STATE \textcolor{blue}{\textit{/* Incremental adapter compilation */}}
\FOR{each layer $l$ in $\mathcal{L}_A$}
    \STATE Compute normalized descriptor scores $\{z_i^l\}_{i=1}^{K_{n-1}^l}$ on $\mathcal{D}_n^{\mathrm{proc}}$ \algeq{eq:desc}
    \IF{$K_{n-1}^l=0$ or $z_i^l>\tau$ for all $i=1,\ldots,K_{n-1}^l$}
        \STATE $\mathcal{L}_{\mathrm{new}}\gets \mathcal{L}_{\mathrm{new}}\cup\{l\}$
    \ENDIF
\ENDFOR

\IF{$\mathcal{L}_{\mathrm{new}}\neq\emptyset$}
    \FOR{each layer $l$ in $\mathcal{L}_{\mathrm{new}}$}
        \STATE Initialize a new descriptor $d_{\mathrm{new}}^l$ and a new procedure unit $f_{\mathrm{new}}^l$
        \STATE Expand $u^l$ with a new routing component $u_{\mathrm{new}}^l$
    \ENDFOR

    \STATE Freeze the base LM, previous adapter parameters, and previous routing parameters
    \STATE Train $\{d_{\mathrm{new}}^l\}_{l\in\mathcal{L}_{\mathrm{new}}}$ on $\mathcal{D}_n^{\mathrm{proc}}$ with the descriptor reconstruction loss \algeq{eq:desc}
    \STATE Train $\{f_{\mathrm{new}}^l,u_{\mathrm{new}}^l\}_{l\in\mathcal{L}_{\mathrm{new}}}$ on $\mathcal{D}_n^{\mathrm{proc}}$ with the causal language modeling loss \algeq{eq:unit}
    
    \FOR{each layer $l$ in $\mathcal{L}_{\mathrm{new}}$}
        \STATE $\mathcal{A}_n^l\gets \mathcal{A}_{n-1}^l\cup\{(d_{\mathrm{new}}^l,f_{\mathrm{new}}^l)\}$
    \ENDFOR
\ENDIF

\RETURN $\mathcal{A}_n$
\end{algorithmic}
\end{algorithm}

\subsection{Implementation}
We implement $\ourmodel$ with PyTorch 2.6.0 and CUDA 12.8 on an AMD EPYC and RTX PRO 6000 workstation.
We implement $\Phi_{\mathrm{VAL}}$ following PDDL-VAL\footnote{\url{https://github.com/KCL-Planning/VAL}}.
The rule induction and symbolic validation loop runs for at most 3 refinement iterations.
We instantiate $\Phi_{\mathrm{GRO}}$ using PDDL-VAL for validation and Fast Downward\footnote{\url{https://github.com/aibasel/downward}} for replanning.
Table~\ref{app:tab:implementation} lists adapter training hyperparameters.

\begin{table*}[ht]
\vspace{-4pt}
\centering
\caption{Adapter training details of $\ourmodel$}
\label{app:tab:implementation}
\begin{tabular}{ll}
\toprule
Hyperparameter & Value \\
\midrule
Adapter layers & [21, 23, 25, 27] \\
Routing & $\mathrm{Top2}$ \\
Coverage threshold $\tau$ & 0.54 \\
Descriptor training & 200 epochs, learning rate $2\times10^{-3}$ \\
Procedure-unit training & 400 epochs, learning rate $5\times10^{-5}$ \\
\bottomrule
\end{tabular}
\end{table*}

\clearpage
\section{Evaluation}\label{app:sec:evaluation}

\subsection{Environment Settings}\label{app:sec:evaluation:exp_setting}
We construct a simulation-based lifelong learning testbed with shared metrics and benchmark-specific open-ended environments instantiated from 4 embodied benchmarks, where PDDLGym is instantiated as two open-ended environments based on the Minecraft and Rearrangement domains.
The testbed includes VirtualHome from Embodied-Agent-Interface~\cite{test:eai}, ALFWorld~\cite{test:alfworld}, EB-Habitat from EmbodiedBench~\cite{test:embodiedbench}, and PDDLGym~\cite{test:pddlgym}.
Detailed descriptions of how each benchmark is used are provided in this subsection.
Each environment is organized as a sequence of multi-step planning tasks.
To enable evaluation under a consistent interface, we standardize each environment into a PDDL-style symbolic format consisting of the current observation and goal.
Examples of an environment observation and a grounded action sequence are shown below.
The lifelong learning metrics used to evaluate performance over the task streams are described in Section~\ref{app:sec:evaluation:metrics}.

\definecolor{darkgray}{rgb}{0.2,0.2,0.2}
\definecolor{lightgray}{rgb}{0.95,0.95,0.95}

\begin{figure*}[ht]
\centering
\begin{tcolorbox}[
    colback=lightgray,
    colframe=darkgray,
    coltitle=white,
    title=Example of environment observation,
    fonttitle=\bfseries,
    arc=1mm,
    breakable,
    width=0.95\linewidth,
    boxsep=2pt,
    left=3pt,
    right=3pt,
    top=3pt,
    bottom=3pt,
]
\footnotesize
\texttt{(:init} \\ 
\texttt{\hspace*{1.5em}(obj\_next\_to kitchen\_counter dish\_soap)} \\ 
\texttt{\hspace*{1.5em}(obj\_next\_to plate kitchen\_counter)} \\ 
\texttt{\hspace*{1.5em}(obj\_next\_to microwave kitchen\_counter)} \\ 
\texttt{\hspace*{1.5em}(grabbable dish\_soap)} \\ 
\texttt{\hspace*{1.5em}(movable dish\_soap)} \\ 
\texttt{\hspace*{1.5em}(grabbable plate)} \\ 
\texttt{\hspace*{1.5em}(movable plate)} \\ 
\texttt{\hspace*{1.5em}(dirty plate)} \\ 
\texttt{\hspace*{1.5em}(surfaces dishwasher)} \\ 
\texttt{\hspace*{1.5em}(can\_open dishwasher)} \\ 
\texttt{\hspace*{1.5em}(containers dishwasher)} \\ 
\texttt{\hspace*{1.5em}(has\_plug dishwasher)} \\ 
\texttt{\hspace*{1.5em}(has\_switch dishwasher)} \\ 
\texttt{\hspace*{1.5em}(plugged\_out dishwasher)} \\ 
\texttt{\hspace*{1.5em}(off dishwasher)} \\
\texttt{\hspace*{1.5em}(open dishwasher)} \\
\texttt{\hspace*{1.5em}...} \\
\texttt{)} \\
~\\
\texttt{(:goal} \\ 
\texttt{\hspace*{1.5em}(and} \\ 
\texttt{\hspace*{3em}(closed dishwasher)} \\ 
\texttt{\hspace*{3em}(on dishwasher)} \\ 
\texttt{\hspace*{3em}(obj\_ontop dish\_soap dishwasher)} \\ 
\texttt{\hspace*{3em}(obj\_ontop plate dishwasher)} \\ 
\texttt{\hspace*{1.5em})} \\
\texttt{)}
\end{tcolorbox}
\vspace{-6pt}
\caption{Example of an environment observation}
\label{fig:env_observation_example}
\end{figure*}

\begin{figure*}[ht]
\centering
\begin{tcolorbox}[
    colback=lightgray,
    colframe=darkgray,
    coltitle=white,
    title=Example of grounded action sequence,
    fonttitle=\bfseries,
    arc=1mm,
    breakable,
    width=0.95\linewidth,
    boxsep=2pt,
    left=3pt,
    right=3pt,
    top=3pt,
    bottom=3pt,
]
\footnotesize
\texttt{- (walk\_towards character dishwasher)} \\ 
\texttt{- (plug\_in character dishwasher)} \\ 
\texttt{- (close character dishwasher)} \\ 
\texttt{- (switch\_on character dishwasher)} \\ 
\texttt{- (walk\_towards character dish\_soap)} \\ 
\texttt{- (grab character dish\_soap)} \\ 
\texttt{- (walk\_towards character dishwasher)} \\ 
\texttt{- (put\_on character dish\_soap dishwasher)} \\ 
\texttt{- (walk\_towards character plate)} \\ 
\texttt{- (grab character plate)} \\ 
\texttt{- (walk\_towards character dishwasher)} \\ 
\texttt{- (put\_on character plate dishwasher)}
\end{tcolorbox}
\vspace{-6pt}
\caption{Example of a grounded action sequence}
\label{fig:agent_action_sequence_example}
\end{figure*}

\newpage
\subsubsection{VirtualHome}
\begin{figure*}[ht]
\centering
\subfigure[VirtualHome scene 0]{
    \centering
    \includegraphics[width=0.45\linewidth]{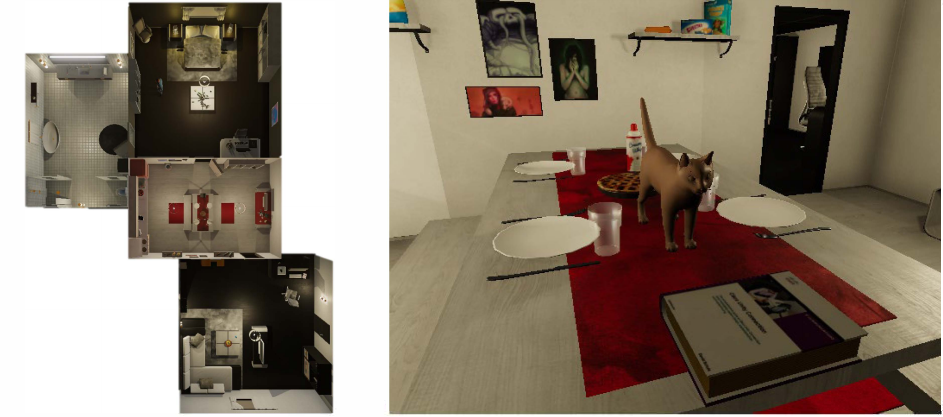}
}
\subfigure[VirtualHome scene 1]{
    \centering
    \includegraphics[width=0.45\linewidth]{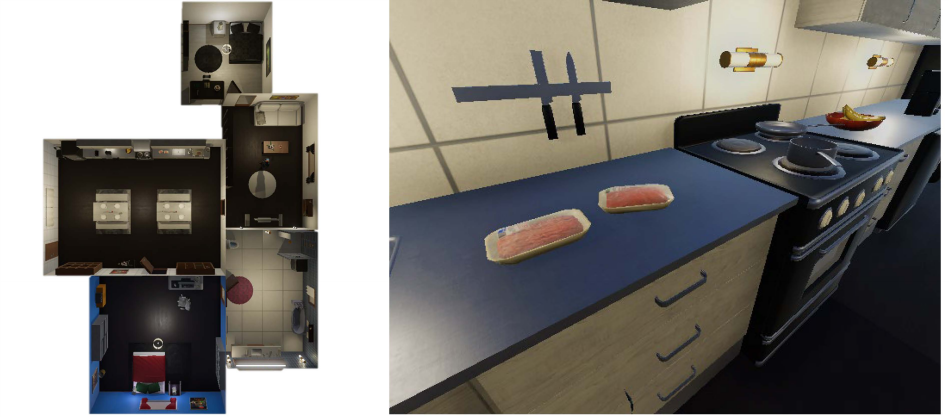}
}
\subfigure[VirtualHome scene 2]{
    \centering
    \includegraphics[width=0.45\linewidth]{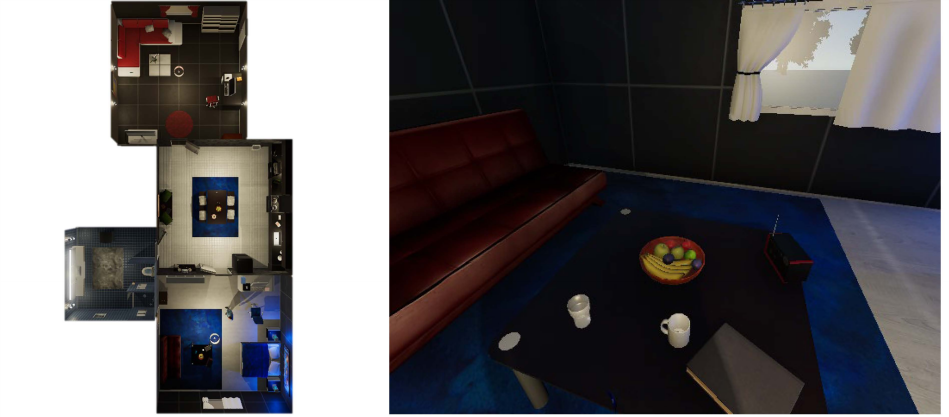}
}
\subfigure[VirtualHome scene 3]{
    \centering
    \includegraphics[width=0.45\linewidth]{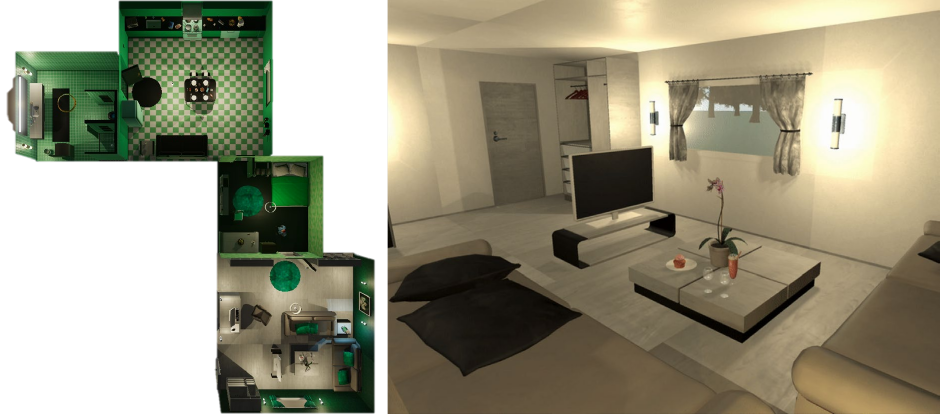}
}
\caption{Illustrative examples of scenes from VirtualHome}
\label{app:fig:ben:vh}
\end{figure*}

VirtualHome~\cite{test:virtualhome} is an embodied simulation platform for household activities in indoor scenes.
Figure~\ref{app:fig:ben:vh} shows example scenes.
In this environment, agents interact with their surroundings using high-level actions to accomplish diverse and complex tasks, such as "Make coffee" or "Wash dishes with the dishwasher".
These characteristics make VirtualHome suitable for evaluating the adaptive and structured reasoning capabilities of LM-based embodied agents.
We use the open-source Embodied-Agent-Interface~\cite{test:eai}, which provides 338 PDDL-defined tasks and 342 benchmark tasks.
PDDL-defined tasks provide a stable basis for standardizing state, goal, and action representations, while benchmark tasks cover broader household goals, object sets, and scene configurations.

\paragraph{Open-ended environment.}
We construct the VirtualHome-based open-ended environment with a seen task stream for lifelong learning and a separate unseen task set for evaluation.
The seen task set contains 306 tasks selected from the 338 PDDL-defined tasks, retaining those for which an executable plan can be computed with minor simulator-specific extensions.
Within the seen task set, 55 tasks are designated as a warm-up set.
Each warm-up task is paired with an expert plan computed by a symbolic planner~\cite{sy:fd}.
The unseen task set consists of 228 novel tasks selected from the 342 benchmark tasks by applying the same executable-plan criterion.
This executable-plan filtering accounts for the difference between the task counts provided by Embodied-Agent-Interface and the final counts used in our experiments.
Details of the tasks and actions are presented in Table~\ref{app:tab:ben:vh}.

\begin{table*}[ht]
\caption{Examples of task goals and actions in the VirtualHome-based open-ended environment}
\label{app:tab:ben:vh}
\begin{center}
\begin{adjustbox}{width=0.99\linewidth}
\begin{tabular}{l ll}
\toprule
& \textbf{Type} & \textbf{Example} \\
\midrule
\multirow{6}{*}{Tasks} 
                        & Plug \& Switch & (:goal (and (closed cd\_player) (plugged\_in cd\_player) (on cd\_player) )) \\
                        & Hold & (:goal (and (holds\_lh character tooth\_paste) (holds\_rh character toothbrush) )) \\
                        & Sit/Lie & (:goal (and (lying character) (ontop character bed) )) \\ 
                        & Be next to & (:goal (and (next\_to character shower) )) \\
                        & Object on & (:goal (and (obj\_ontop plate table) )) \\ 
                        & Object in & (:goal (and (open freezer) (plugged\_in freezer) (obj\_inside food\_food freezer) )) \\
                        
\midrule
\multirow{13}{*}{Actions} 
& (\textbf{walk\_towards} ?char - character ?obj - object) & (walk\_towards character computer) \\ 
& (\textbf{walk\_into} ?char - character ?room - object) & (walk\_into character bathroom) \\
& (\textbf{sit} ?char - character ?obj - object) & (sit character couch) \\
& (\textbf{standup} ?char - character) & (standup character) \\
& (\textbf{grab} ?char - character ?obj - object) & (grab character plate) \\
& (\textbf{open} ?char - character ?obj - object) & (open character dishwasher) \\
& (\textbf{close} ?char - character ?obj - object) & (close character dishwasher) \\
& (\textbf{put\_on} ?char - character ?obj1 - object ?obj2 - object) & (put\_on character ground\_coffee coffee\_maker) \\
& (\textbf{put\_inside} ?char - character ?obj1 - object ?obj2 - object) & (put\_inside character plate kitchen\_cabinet) \\ 
& (\textbf{switch\_on} ?char - character ?obj - object) & (switch\_on character computer) \\
& (\textbf{turn\_to} ?char - character ?obj - object) & (turn\_to character toilet) \\
& (\textbf{lie} ?char - character ?obj - object) & (lie character bed) \\
& (\textbf{plug\_in} ?char - character ?obj - object) & (plug\_in character dishwasher) \\
\bottomrule
\end{tabular}
\end{adjustbox}
\end{center}
\end{table*}

\newpage
\subsubsection{ALFWorld}
\begin{figure*}[htbp]
    \centering
    \subfigure[Bedroom-type example]{
        \includegraphics[width=0.468\linewidth]{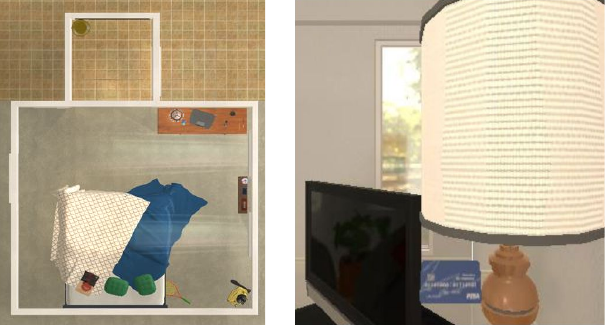}
    }
    \hfill
    \subfigure[Bathroom-type example]{
        \includegraphics[width=0.468\linewidth]{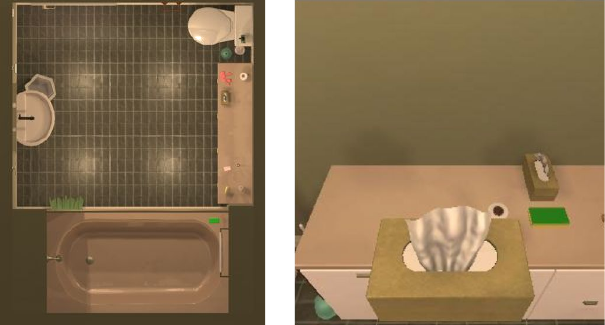}
    }
    
    \subfigure[Living-room-type example]{
        \includegraphics[width=0.468\linewidth]{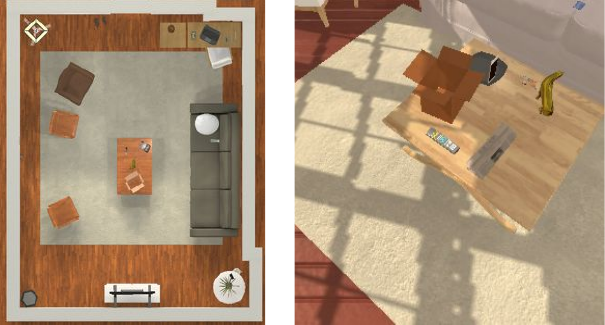}
    }
    \hfill
    \subfigure[Kitchen-type example]{
        \includegraphics[width=0.468\linewidth]{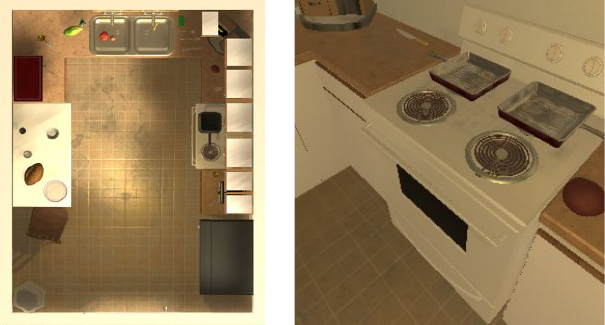}
    }
    \vspace{-4pt}
    \caption{Illustrative examples of scenes from ALFWorld}
    \label{app:fig:ben:alfworld}
\end{figure*}

ALFWorld~\cite{test:alfworld} is a TextWorld~\cite{test:textworld}-based embodied benchmark built on the tasks and interaction capabilities of ALFRED~\cite{test:alfred}.
Figure~\ref{app:fig:ben:alfworld} shows example scenes.
In this environment, agents interact with household objects using high-level actions to accomplish long-horizon compositional tasks, such as ``Heat an egg and place it in the garbage can'' and ``Clean a spatula and put it on the dining table''.
These characteristics make ALFWorld suitable for evaluating the compositional and long-horizon reasoning capabilities of LM-based embodied agents.
We use the open-source ALFWorld, which provides a domain file and problem files for 3{,}827 tasks.
These tasks require composing multiple subgoals and resolving action arguments through multi-hop object-receptacle relations.

\paragraph{Open-ended environment.}
We construct the ALFWorld-based open-ended environment with a seen task stream for lifelong learning and a separate unseen task set for evaluation.
The seen task set contains 300 tasks randomly sampled from the 3{,}827 ALFWorld tasks, encountered sequentially during lifelong learning.
Within the seen task set, 60 tasks are designated as a warm-up set.
Each warm-up task is paired with an expert plan computed by a symbolic planner~\cite{sy:fd}.
The unseen task set consists of 300 held-out tasks randomly sampled to be distinct from the seen task set, introducing different object-receptacle configurations and goal specifications for evaluation.
Details of the tasks and actions are listed in Table~\ref{app:tab:ben:alfw}.

\begin{table*}[ht]
\caption{Examples of task goals and actions in the ALFWorld-based open-ended environment}
\vspace{-4pt}
\label{app:tab:ben:alfw}
\begin{center}
\begin{adjustbox}{width=0.99\linewidth}
\begin{tabular}{l ll}
\toprule
& \textbf{Type} & \textbf{Example} \\
\midrule
\multirow{14}{*}{Tasks} 
                        & \multirow[]{2}{*}{Heat} 
                          & (:goal (and (exists (?r - receptacle) (exists (?o - object) (and (heatable ?o) (objecttype ?o eggtype)\\ 
                          & & (receptacletype ?r garbagecantype) (ishot ?o) (inreceptacle ?o ?r) ))))) \\
                        & \multirow[]{2}{*}{Cool} 
                          & (:goal (and (exists (?r - receptacle) (exists (?o - object) (and (coolable ?o) (objecttype ?o lettucetype) \\ 
                          & & (receptacletype ?r countertoptype) (iscool ?o) (inreceptacle ?o ?r) ))))) \\
                        & \multirow[]{2}{*}{Clean} 
                          & (:goal (and (exists (?r - receptacle) (exists (?o - object) (and (cleanable ?o) (objecttype ?o spatulatype)  \\ 
                          & & (receptacletype ?r diningtabletype) (isclean ?o) (inreceptacle ?o ?r) ))))) \\
                        & \multirow[]{2}{*}{Pick \& Place} 
                          & (:goal (and (exists (?r - receptacle) (exists (?o - object) (and (inreceptacle ?o ?r) \\ 
                          & & (objecttype ?o soapbottletype) (receptacletype ?r countertoptype) ))))) \\
                        & \multirow[]{3}{*}{Pick2 \& Place} 
                          & (:goal (and (exists (?r - receptacle) (exists (?o1 - object) (and (objecttype ?o1 vasetype) \\ 
                          & & (receptacletype ?r desktype) (inreceptacle ?o1 ?r) (exists (?o2 - object) (and (not (= ?o1 ?o2)) \\
                          & & (objecttype ?o2 vasetype) (receptacletype ?r desktype) (inreceptacle ?o2 ?r) ))))))) \\
                        & \multirow[]{3}{*}{Examine} 
                          & (:goal (and (exists (?ot - object ?r - receptacle ?a - agent ?l - location) (and (objecttype ?ot desklamptype) \\
                          & & (toggleable ?ot) (istoggled ?ot) (receptacleatlocation ?r ?l) (atlocation ?a ?l) (inreceptacle ?ot ?r))) \\
                          & & (exists (?o - object ?a - agent) (and (objecttype ?o booktype) (holds ?a ?o) )))) \\ 
\midrule
\multirow{7}{*}{Actions} 
                        & (\textbf{gotolocation} ?a - agent ?lstart - location ?lend - location ?r - receptacle) & (gotolocation agent1 loc\_5 loc\_12 countertop\_1) \\ 
                        & (\textbf{pickupobject} ?a - agent ?l - location ?o - object ?r - receptacle) & (pickupobject agent1 loc\_21 tomato\_1 countertop\_1) \\
                        & (\textbf{openobject} ?a - agent ?l - location ?r - receptacle) & (openobject agent1 loc\_2 cabinet\_1) \\
                        & (\textbf{heatobject} ?a - agent ?l - location ?r - receptacle ?o - object) & (heatobject agent1 loc\_1 microwave\_1 tomato\_1) \\
                        & (\textbf{coolobject} ?a - agent ?l - location ?r - receptacle ?o - object) & (coolobject agent1 loc\_4 fridge\_1 tomato\_1) \\
                        & (\textbf{cleanobject} ?a - agent ?l - location ?r - receptacle ?o - object) & (cleanobject agent1 loc\_7 sink\_1 cup\_4) \\
                        & (\textbf{toggleobject} ?a - agent ?l - location ?o - object ?r - receptacle) & (toggleobject agent1 loc\_4 desklamp\_1 desk\_1) \\
\bottomrule
\end{tabular}
\end{adjustbox}
\end{center}
\end{table*}

\newpage
\subsubsection{EB-Habitat}
\begin{figure*}[htbp]
\centering
\subfigure[EB-Habitat observation 0]{
    \includegraphics[width=0.28\linewidth]{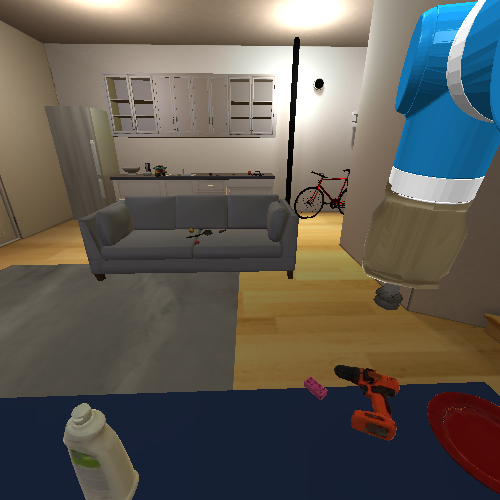}
}
\subfigure[EB-Habitat observation 1]{
    \includegraphics[width=0.28\linewidth]{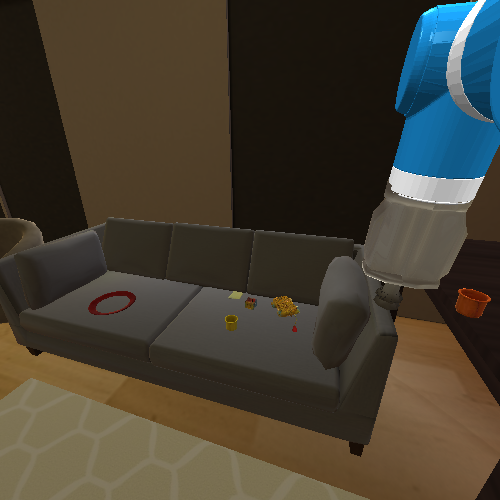}
}

\subfigure[EB-Habitat observation 2]{
    \includegraphics[width=0.28\linewidth]{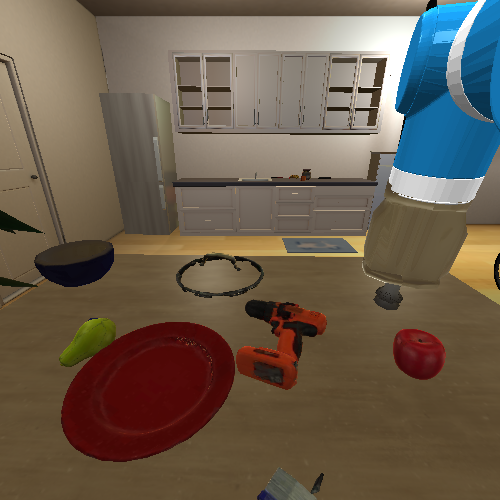}
}
\subfigure[EB-Habitat observation 3]{
    \includegraphics[width=0.28\linewidth]{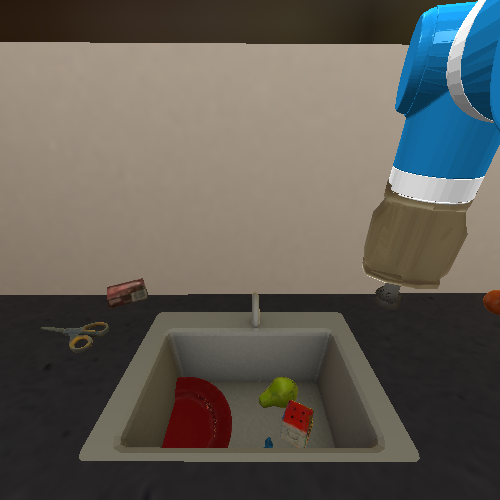}
}
\caption{Illustrative examples of observations from an indoor scene in EB-Habitat}
\label{app:fig:ben:EB-habitat}
\end{figure*}

EB-Habitat, a high-level planning environment in EmbodiedBench~\cite{test:embodiedbench}, is built on the Habitat 2.0 simulator~\cite{test:habitat}.
Figure~\ref{app:fig:ben:EB-habitat} shows example observations.
In this environment, agents must locate target objects and compose high-level skills to accomplish rearrangement tasks, such as ``Place the book on the shelf'' and ``Move the apple to the kitchen counter''.
These characteristics make EB-Habitat suitable for evaluating the instruction-grounded reasoning and multi-step action composition capabilities of LM-based embodied agents.
We use the open-source EmbodiedBench~\cite{test:embodiedbench}, which provides 300 tasks in EB-Habitat.
These tasks require grounding natural-language instructions to target objects and composing multiple high-level skills to achieve the specified rearrangement goals.

\paragraph{Open-ended environment.}
We construct the EB-Habitat-based open-ended environment with a task stream for lifelong learning.
The task set contains 48 tasks selected from the 300 tasks provided by EmbodiedBench, retaining those for which an executable plan can be computed under the standardized interface.
Within the task set, 9 tasks are designated as a warm-up set.
Each warm-up task is paired with an expert plan computed by a symbolic planner~\cite{sy:fd}.
This executable-plan filtering accounts for the difference between the 300 tasks provided by EmbodiedBench and the final task count used in our experiments.
Details of the tasks and actions are presented in Table~\ref{app:tab:ben:EB-habitat}.

\begin{table*}[htbp]
\caption{Examples of task goals and actions in the EB-Habitat-based open-ended environment}
\label{app:tab:ben:EB-habitat}
\begin{center}
\begin{adjustbox}{width=0.99\linewidth}
\begin{tabular}{l ll}
\toprule
& \textbf{Type} & \textbf{Example} \\
\midrule
\multirow{4}{*}{Tasks}
& Fridge closing
& (:goal (and (closed\_fridge refrigerator\_push\_point))) \\
& Pick \& Place
& (:goal (or (and (on\_top wrench left\_counter\_in\_the\_kitchen) (not\_holding)))) \\
& \multirow{2}{*}{Pick2 \& Place}
& (:goal (or (and (on\_top banana left\_counter\_in\_the\_kitchen)  \\
& & (on\_top can left\_counter\_in\_the\_kitchen) (not\_holding)))) \\
& Remove from location
& (:goal (and (not\_holding) (or (or (not (on\_top can left\_counter\_in\_the\_kitchen)))))) \\
\midrule
\multirow{8}{*}{Actions}
& (\textbf{nav} ?from - static\_obj\_type ?to - static\_obj\_type)
& (nav cabinet\_7 refrigerator\_push\_point) \\
& (\textbf{pick} ?obj - movable\_entity\_type ?from - place\_receptacle)
& (pick banana sink\_in\_the\_kitchen) \\
& (\textbf{place} ?obj - movable\_entity\_type ?recep - place\_receptacle)
& (place banana left\_counter\_in\_the\_kitchen) \\
& (\textbf{pick\_from\_cab} ?obj - movable\_entity\_type ?cab - cab\_type)
& (pick\_from\_cab mug cabinet\_7) \\
& (\textbf{place\_in\_cab} ?obj - movable\_entity\_type ?cab - cab\_type)
& (place\_in\_cab mug cabinet\_7) \\
& (\textbf{pick\_from\_fridge} ?obj - movable\_entity\_type ?fridge - fridge\_type)
& (pick\_from\_fridge apple refrigerator\_push\_point) \\
& (\textbf{open\_fridge} ?fridge\_id - fridge\_type)
& (open\_fridge refrigerator\_push\_point) \\
& (\textbf{close\_fridge} ?fridge\_id - fridge\_type)
& (close\_fridge refrigerator\_push\_point) \\
\bottomrule
\end{tabular}
\end{adjustbox}
\end{center}
\end{table*}

\newpage

\subsubsection{PDDLGym}
\begin{figure*}[htbp]
\centering
\subfigure[Task with goal ``(:goal (and (inventory new-0) (agentat loc-0-3)))'']
{
    \centering
    \includegraphics[width=0.27\linewidth]{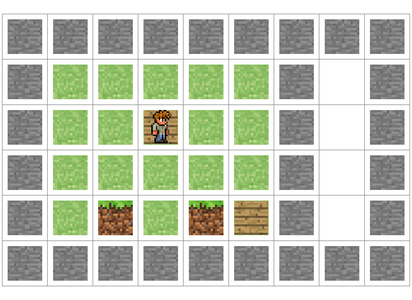}
    \includegraphics[width=0.27\linewidth]{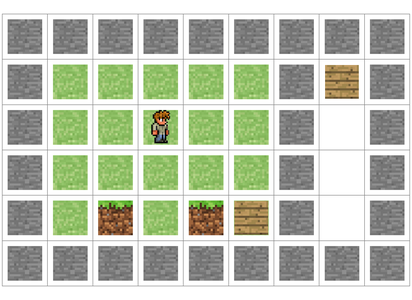}
    \includegraphics[width=0.27\linewidth]{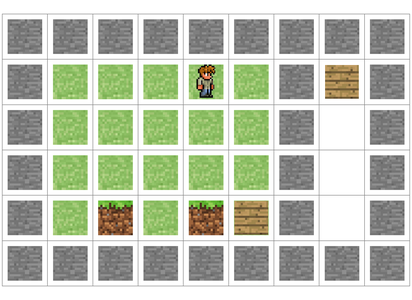}
    
}
\centering
\subfigure[Task with goal ``(:goal (and (equipped grass-2 agent) (inventory log-3)))'']
{
    \centering
    \includegraphics[width=0.20\linewidth]{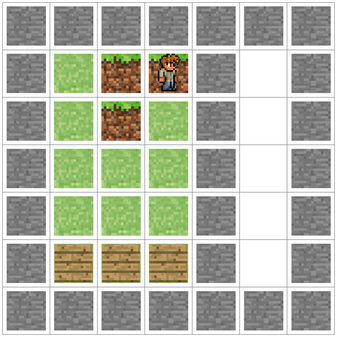}
    \includegraphics[width=0.20\linewidth]{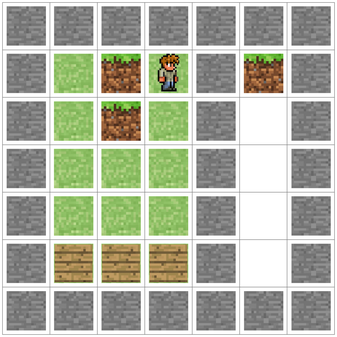}
    \includegraphics[width=0.20\linewidth]{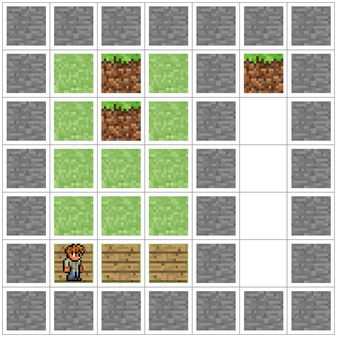}
    \includegraphics[width=0.20\linewidth]{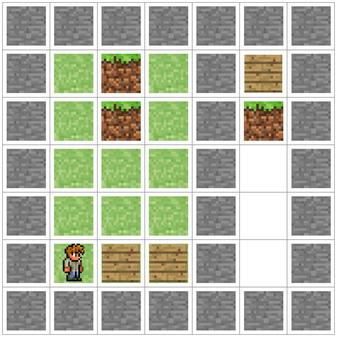}
}
\caption{Illustrative examples of tasks in the Minecraft domain}
\label{app:fig:ben:minecraft}
\end{figure*}

PDDLGym~\cite{test:pddlgym} is a benchmark that converts planning problems expressed in PDDL~\cite{sy:pddl} into OpenAI Gym environments~\cite{openaigym}, providing a unified interface across domains.
Figure~\ref{app:fig:ben:minecraft} shows example tasks from the Minecraft domain.
PDDLGym tasks require reasoning over symbolic predicates and composing parameterized operators to satisfy multi-step goal conditions.
These characteristics make PDDLGym suitable for evaluating the object-centric reasoning, long-horizon planning, and symbolic reasoning capabilities of LM-based embodied agents.
We use the open-source PDDLGym, focusing on the Minecraft and Rearrangement domains, which provide 430 and 420 problem files, respectively.
Minecraft focuses on object manipulation and crafting, while Rearrangement focuses on moving specific objects to designated locations under spatial and sequential constraints.

\paragraph{Open-ended environment.}
We construct two PDDLGym-based open-ended environments with task streams for lifelong learning, using the Minecraft and Rearrangement domains.
In the main paper, results from these two domains are averaged and reported under the PDDLGym label for benchmark-level comparison, while the Appendix reports the two domains separately.
The Minecraft and Rearrangement task sets contain 387 and 400 tasks, respectively.
To construct these sets, we test each original problem file under the standardized interface and retain only tasks for which an executable plan can be computed.
From the plan-computable tasks, we separate the warm-up set from the task set.
The warm-up set contains 29 Minecraft tasks and 20 Rearrangement tasks, each paired with an expert plan computed by a symbolic planner~\cite{sy:fd, sy:ff}.
This makes the PDDLGym setting different from the other open-ended environments and provides a stricter test of whether warm-up knowledge transfers to later lifelong learning tasks.
This filtering and warm-up split account for the difference between the original PDDLGym problem count and the final task count used in our experiments.
Details of the tasks and actions for the Minecraft domain are presented in Table~\ref{app:tab:ben:minecraft}.

\begin{table*}[htbp]
\caption{Examples of task goals and actions in the Minecraft domain}
\vspace{-2pt}
\label{app:tab:ben:minecraft}
\begin{center}
\begin{adjustbox}{width=0.99\linewidth}
\begin{tabular}{l ll}
    \toprule
    & \textbf{Type} & \textbf{Example} \\
    \midrule
    \multirow{6}{*}{Tasks}  
    & Collect \& Equip & (:goal (and (equipped new-2 agent) (equipped grass-0 agent))) \\
    & Collect \& Move & (:goal (and (equipped grass-2 agent) (agentat loc-3-1))) \\
    & Craft \& Equip & (:goal (and (equipped new-2 agent) (isplanks new-2))) \\
    & Move \& Inventory & (:goal (and (inventory new-0) (agentat loc-0-3))) \\
    & Equip \& Inventory & (:goal (and (equipped new-2 agent) (inventory grass-2))) \\
    & Craft \& Inventory & (:goal (and (inventory grass-0) (isplanks new-0))) \\
    \midrule
    \multirow{5}{*}{Actions}
    & (\textbf{recall} ?var0 - moveable ?var1 - agent) & (recall grass-0 agent) \\
    & (\textbf{move} ?var0 - static ?var1 - static) & (move loc-2-0 loc-2-1) \\
    & (\textbf{craftplank} ?var0 - moveable ?var1 - agent ?var2 - moveable) & (craftplank new-0 agent log-2) \\
    & (\textbf{equip} ?var0 - moveable ?var1 - agent) & (equip log-2 agent) \\
    & (\textbf{pick} ?var0 - moveable ?var1 - static) & (pick grass-0 loc-0-1) \\
    \bottomrule
\end{tabular}
\end{adjustbox}
\end{center}
\end{table*}

\clearpage
\subsection{Metrics}\label{app:sec:evaluation:metrics}

Following prior lifelong learning evaluation frameworks~\cite{metric:darpa, llea:survey}, we use two groups of metrics.
Lifetime metrics measure performance across the task stream, while task-level metrics measure the quality of individual task executions.

\subsubsection{Lifetime Metrics}
Rather than evaluating after every individual task, we partition the task stream $\mathcal{S}=(\mathcal{T}_1, \dots, \mathcal{T}_N)$ into $K$ evaluation blocks.
At the end of each evaluation block $k$, we freeze the current knowledge state and evaluate the agent on the full task stream.
For separate evaluation sets, such as unseen task sets, we use the same task-level metrics and report $\mathrm{AP}$ using the final frozen knowledge state after lifelong learning.
When $\mathrm{AP}$ is computed on a separate evaluation set, $N$ denotes the number of tasks in that set.
For each task-level metric $q \in \mathcal{Q}_{\mathrm{task}}=\{\mathrm{SR}, \mathrm{GC}, \mathrm{SPL}\}$, let $J_i^{(k)}[q]$ denote the performance of the frozen agent on task $\mathcal{T}_i$ at block $k$, measured under $q$.
We define the Average Performance ($\mathrm{AP}$) at block $k$ and the Average Incremental Performance ($\mathrm{AIP}$) up to block $k$ as follows.

\paragraph{Average Performance ($\mathrm{AP}^{(k)}$).}
This metric measures the agent's performance at a single evaluation block by averaging a task-level metric $q$ over all tasks with the knowledge state frozen at block $k$:
\begin{equation}
    \mathrm{AP}^{(k)}[q] = \frac{1}{N}\sum_{i=1}^{N} J_i^{(k)}[q].
\end{equation}

\paragraph{Average Incremental Performance ($\mathrm{AIP}^{(k)}$).}
This metric averages $\mathrm{AP}$ over the first $k$ evaluation blocks, rewarding agents that maintain strong performance throughout the task stream rather than recovering only near the end:
\begin{equation}
    \mathrm{AIP}^{(k)}[q] = \frac{1}{k}\sum_{r=1}^{k} \mathrm{AP}^{(r)}[q].
\end{equation}

By varying $q$, the same lifetime metric formulation can be instantiated with different task-level metrics.
We report $\mathrm{AP}^{(K)}$ and $\mathrm{AIP}^{(K)}$, where $K$ denotes the final evaluation block.
$\mathrm{AP}^{(K)}$ reflects the agent's final performance at the end of the stream, while $\mathrm{AIP}^{(K)}$ captures how early and consistently the agent performs over the full stream.

\subsubsection{Task-level Metrics}
At the task level, we use three metrics that evaluate task completion, goal satisfaction, and path efficiency, following~\cite{test:alfred, metric:spl}.
For each task $\mathcal{T}_i$ evaluated at block $k$, we compute a per-task score $J_i^{(k)}[q]$ for each task-level metric $q \in \{\mathrm{SR}, \mathrm{GC}, \mathrm{SPL}\}$.
These per-task scores are averaged over tasks to compute $\mathrm{AP}^{(k)}[q]$, and the resulting block-wise averages are used to compute $\mathrm{AIP}^{(k)}[q]$.

\paragraph{Success Rate ($\mathrm{SR}$).}
Success Rate is a binary metric indicating whether the agent successfully completes a task.
For task $\mathcal{T}_i$ evaluated at block $k$, we define the per-task success score as:
\begin{equation}
    J_i^{(k)}[\mathrm{SR}] = \mathbbm{1}\!\left[\mathcal{T}_i \text{ is successfully completed}\right].
\end{equation}
Here, $\mathbbm{1}[\cdot]$ returns $1$ if the condition holds and $0$ otherwise.
We report $\mathrm{SR}$ as a percentage.

\paragraph{Goal Condition ($\mathrm{GC}$).}
Goal Condition measures the fraction of goal conditions satisfied at the end of a task.
For task $\mathcal{T}_i$ evaluated at block $k$, we define the per-task goal condition score as:
\begin{equation}
    J_i^{(k)}[\mathrm{GC}]
    = \frac{\text{number of satisfied goal conditions in } \mathcal{T}_i}{\text{total number of goal conditions in } \mathcal{T}_i}.
\end{equation}
We report $\mathrm{GC}$ as a percentage.

\paragraph{Success weighted by Path Length ($\mathrm{SPL}$).}
Success weighted by Path Length measures task success while accounting for the efficiency of the executed action sequence.
For task $\mathcal{T}_i$ evaluated at block $k$, we define the per-task SPL score as:
\begin{equation}
    J_i^{(k)}[\mathrm{SPL}] = J_i^{(k)}[\mathrm{SR}] \cdot 
    \frac{\text{expert plan length for } \mathcal{T}_i}{\max(\text{executed plan length for } \mathcal{T}_i, \ \text{expert plan length for } \mathcal{T}_i)}.
\end{equation}

\clearpage
\section{Baselines}\label{app:sec:baseline}

\subsection{Baseline Overview}

All baselines receive a task specification consisting of a domain description that lists the available predicates and actions in natural language, together with the current environment observation and goal in the standardized format.
Given this input, each baseline produces a grounded action sequence.
During the warm-up phase, each baseline populates its initial knowledge by processing the warm-up set, verifying each resulting action sequence to ensure correctness.
To prevent the initial knowledge from being contaminated by errors introduced during warm-up, we use GPT-5.1-mini only for this initialization phase.
During continual evaluation, all baselines use the base LMs specified in the main paper.
We illustrate example input and output formats in Figure~\ref{fig:symbolic_io_examples}.

\begin{figure*}[ht]
\centering
\begin{minipage}[t]{0.46\textwidth}
\begin{tcolorbox}[
    colback=lightgray,
    colframe=darkgray,
    coltitle=white,
    title=Example Input,
    fonttitle=\bfseries,
    arc=1mm,
    width=0.95\linewidth,
    boxsep=2pt,
    left=3pt,
    right=3pt,
    top=3pt,
    bottom=3pt,
    height=10.8cm,
    valign=top,
]
\footnotesize
\textbf{\texttt{[Domain Description]}} \\  
A household robotics environment where a robot... \\

\textbf{Predicates:} \\
\texttt{- Object states}: \texttt{open/closed}, \texttt{on/off}, ...\\
\texttt{- Spatial relations}: \texttt{next\_to}, \texttt{inside}, ...\\
\texttt{...} \\ 

\textbf{Actions:} \\
\texttt{- (walk\_towards char obj)}: Walk to ... \\
\texttt{- (grab char obj)}: Pick up ... \\
\texttt{...} \\ 

\vspace{2mm}
\textbf{\texttt{[Observation and Goal]}} \\  
\texttt{(define (problem )} \\
\texttt{\hspace*{1em}(:domain virtualhome)} \\
\texttt{\hspace*{1em}(:objects} \\
\texttt{\hspace*{2em}dishwasher plate dish\_soap} \\
\texttt{\hspace*{2em}...} \\
\texttt{\hspace*{1em})} \\
\texttt{\hspace*{1em}(:init} \\
\texttt{\hspace*{2em}(can\_open dishwasher)} \\
\texttt{\hspace*{2em}...} \\
\texttt{\hspace*{1em})} \\
\texttt{\hspace*{1em}(:goal} \\
\texttt{\hspace*{2em}(and (closed dishwasher)} \\
\texttt{\hspace*{2em}...} \\
\texttt{\hspace*{1em})} \\
\texttt{)}
\end{tcolorbox}
\end{minipage}
\hspace{0.3cm}
\begin{minipage}[t]{0.46\textwidth}
\begin{tcolorbox}[
    colback=lightgray,
    colframe=darkgray,
    coltitle=white,
    title=Example Output,
    fonttitle=\bfseries,
    arc=1mm,
    width=0.95\linewidth,
    boxsep=2pt,
    left=3pt,
    right=3pt,
    top=3pt,
    bottom=3pt,
    height=10.8cm,
    valign=center,
]
\footnotesize
\textbf{\texttt{[Action Plan]}} \\  
\texttt{- (walk\_towards character dish\_soap)} \\
\texttt{- (walk\_towards character dishwasher)} \\
\texttt{- (plug\_in character dishwasher)} \\
\texttt{...} \\
\texttt{- (close character dishwasher)} \\
\texttt{- (switch\_on character dishwasher)} \\
\texttt{- (put\_on character dish\_soap dishwasher)} \\
\end{tcolorbox}
\end{minipage}
\caption{Example input and output formats. The input combines a natural language domain description with the current environment observation and goal in the standardized format, and the output is a grounded action sequence.}
\label{fig:symbolic_io_examples}
\end{figure*}

Table~\ref{tab:baseline_comparison} summarizes the characteristics of each baseline method across five dimensions: 
\textbf{Abstraction} indicates whether the method stores raw interaction experiences or abstracts them into higher-level knowledge representations.
\textbf{Knowledge Type} denotes whether the stored memory captures declarative knowledge (\textit{what is true}) or procedural knowledge (\textit{how to act}).
\textbf{Representation} refers to the format in which abstracted knowledge is stored, whether as natural language (NL), symbolic 
rules, or neural parameters.
\textbf{Validation} indicates whether the method verifies the 
logical consistency of extracted knowledge through symbolic tools.
\textbf{Direct} indicates whether the stored knowledge contributes to inference without being serialized into the prompt, either by being embedded in model parameters or by being invoked through symbolic tools.

\begin{table*}[ht]
\centering
\caption{Comparison of baseline methods}
\begin{tabular}{l|ccccc}
\toprule
\textbf{Baseline} & \textbf{Abstraction} & \textbf{Knowledge Type} & \textbf{Representation} & \textbf{Validation} & \textbf{Direct} \\
\midrule
RAP & \xmark & -- & -- & \xmark & \xmark \\
\midrule
ExpeL & \cmark & Declarative & NL & \xmark & \xmark \\
A-Mem & \cmark & Declarative & NL & \xmark & \xmark \\
NeSyC & \cmark & Declarative & Symbolic & \cmark & \cmark \\
\midrule
BoT & \cmark & Procedural & NL & \xmark & \xmark  \\
ReasonFlux & \cmark & Procedural & NL & \xmark & \xmark  \\
NeSyPr & \cmark & Procedural & Neural & \xmark & \cmark \\
\bottomrule
\end{tabular}
\label{tab:baseline_comparison}
\end{table*}

\begin{itemize}[leftmargin=*, itemsep=2pt, topsep=4pt]
    \item \textbf{Experience retrieval approaches} retrieve similar experiences during inference to guide planning. 
    \begin{itemize}[leftmargin=*, itemsep=2pt, topsep=4pt]
        \item RAP~\cite{mem:storage:rap} stores successful reasoning and plan pairs and retrieves similar experiences at inference based on task specification, using them as in-context examples.
    \end{itemize}
    
    \item \textbf{Declarative memory-based approaches} extract structured knowledge about \textit{what is true} from experience and leverage it for decision-making, either through LM reasoning or symbolic tools.
    \begin{itemize}[leftmargin=*, itemsep=2pt, topsep=4pt]
        \item ExpeL~\cite{mem:declarative:expel} extracts natural language insights via reflection on successes and failures, and uses them together with retrieved in-context examples to advise planning.
        \item A-Mem~\cite{mem:declarative:amem} dynamically reconsolidates newly acquired experiences with past interaction memory through evolution operations, thereby refining the memory structure over time.
        \item NeSyC~\cite{nesy:nesyc} iterates between LM hypothesis generation and symbolic validation to continually learn declarative knowledge as a PDDL domain for symbolic planning.
    \end{itemize}
    
    \item \textbf{Procedural memory-based approaches} distill reusable action procedures about \textit{how to act} from experience and instantiate them at inference time for efficient action generation.
    \begin{itemize}[leftmargin=*, itemsep=2pt, topsep=4pt]
        \item BoT~\cite{mem:procedural:bot} extracts monolithic natural language thought templates from past problem-solving experiences and retrieves them for instantiation at inference.
        \item ReasonFlux~\cite{mem:procedural:reasonflux} maintains a library of thought blocks and composes them into a task-specific template at inference time, enabling compositional procedural reasoning.
        \item NeSyPr~\cite{nesy:nesypr} compiles symbolic reasoning into neural procedural representations and directly instantiates them in LM, replacing multi-step symbolic reasoning with single-step LM inference.
    \end{itemize}
\end{itemize}

\subsection{Baseline Implementation Details}

All retrieval modules across baselines share a hybrid scorer 
combining \textit{all-mpnet-base-v2} embedding cosine similarity and \textit{normalized BM25} with equal weight ($\alpha=0.5$).

\subsubsection{Retrieval-Augmented Planning (RAP)} 
This method retrieves relevant rationale-action plan pairs from an experience pool to interleave chain-of-thought reasoning with plan generation. 
We adapt this framework to the continual settings by retrieving the most similar past experiences as few-shot examples, generating a reasoned action plan from the task specification, and appending the resulting rationale and action plan back into the experience pool when environment feedback indicates success.

We implement RAP referring to the official repository~\footnote{\url{https://github.com/PanasonicConnect/rap}}.
Implementation of RAP consists of: 
(1) \textit{example retrieval}, where the top-$k$ most similar past experiences are retrieved from an experience pool using the task specification as the retrieval key, 
(2) \textit{reasoning and action generation}, where an LM receives the task specification along with the retrieved few-shot examples and generates a chain-of-thought rationale followed by an action plan,
(3) \textit{experience accumulation}, where successful experiences (task specification, rationale, action plan) are stored back into the pool for future retrieval.

\begin{table*}[htbp]
\centering
\caption{Hyperparameter settings for RAP}
\label{app:hyper:react}
\begin{tabular}{l c}
\toprule
\textbf{Hyperparameters} & \textbf{Value} \\
\midrule
In-context examples ($k$) & 3 \\
\bottomrule
\end{tabular}
\end{table*}

\subsubsection{Experiential Learning (ExpeL)} 
This method augments experience-driven learning by extracting insights from contrasting successful and failed trajectories, enabling an agent to continually accumulate transferable knowledge. 

We implement ExpeL referring to the original paper~\footnote{Zhao et al., ``ExpeL: LLM Agents Are Experiential Learners,'' AAAI 2024}.
Implementation of the adapted ExpeL consists of: 
(1) \textit{example retrieval}, where the top-$k$ most similar successful experiences are retrieved from the experience pool using the task specification as the retrieval key,
(2) \textit{insight-augmented reasoning}, where an LM receives the task specification together with retrieved examples and accumulated insights, then generates a chain-of-thought rationale followed by an action plan,
(3) \textit{insight extraction}, where after each episode, the most similar trajectory of opposite outcome (success vs.\ failure) is paired with the current trajectory and an LM extracts new natural language insights by contrasting the two,
(4) \textit{insight management}, where the insight set is deduplicated via embedding similarity thresholding and pruned to a maximum capacity by iteratively removing the most redundant pair.

\begin{table*}[htbp]
\centering
\caption{Hyperparameter settings for ExpeL}
\label{app:hyper:expel}
\begin{tabular}{l c}
\toprule
\textbf{Hyperparameters} & \textbf{Value} \\
\midrule
In-context examples ($k$) & 3 \\
Maximum insights & 10 \\
Deduplication threshold & 0.9 \\
\bottomrule
\end{tabular}
\end{table*}

\subsubsection{Agentic Memory (A-Mem)} 
This method maintains a dynamic memory graph where new memories are integrated into the memory network through LM-guided agentic refinement, progressively evolving the overall structure. 
We adapt this framework to the continual settings by using new experiences to iteratively evolve the retrieval contexts of neighboring memories, making them more discriminative with respect to new experiences, thereby progressively improving retrieval clarity for more helpful knowledge.

We implement A-Mem referring to the official repository~\footnote{\url{https://github.com/WujiangXu/A-mem}}.
Implementation of the adapted A-Mem consists of:
(1) \textit{note construction}, where an LM extracts a retrieval context from the task specification, forming a structured memory note,
(2) \textit{memory retrieval}, where the context is used as a retrieval key to fetch top-$k$ most relevant notes from the memory graph,
(3) \textit{reasoning and planning}, where an LM receives the task specification together with retrieved memory notes and generates a rationale followed by an action plan,
(4) \textit{memory evolution}, where after each episode, the top-$k$ notes with the most similar context keys are retrieved and contrasted by an LM, which then refines their contexts to be more discriminative, progressively improving the retrieval clarity of the memory graph.

\begin{table*}[htbp]
\centering
\caption{Hyperparameter settings for A-Mem}
\label{app:hyper:amem}
\begin{tabular}{l c}
\toprule
\textbf{Hyperparameters} & \textbf{Value} \\
\midrule
Retrieved memories ($k$) & 3 \\
Link similarity threshold & 0.7 \\
\bottomrule
\end{tabular}
\end{table*}

\subsubsection{Neurosymbolic Continual Learner (NeSyC)} 
This method maintains a symbolic rule set storing generalized action rules refined from past interaction experiences, and uses these rules with ASP planning at inference time to support symbolic tool-based problem solving.
We adapt this framework to continual settings by allowing the symbolic rule set to persist across episodes and be incrementally refined from newly collected interaction experiences, rather than being reinitialized for each episode.

We implement NeSyC referring to the official repository~\footnote{\url{https://github.com/pjw971022/NeSyC-LLM}}.
Implementation of NeSyC consists of: 
(1) \textit{PDDL-based symbolic rule representation},
we replace the original ASP-based symbolic representation with a PDDL domain representation.
Specifically, generalized action rules are encoded as PDDL operators with preconditions and effects, and are connected to a PDDL planner for symbolic problem solving.
(2) \textit{Execution-based positive and negative feedback},
we adapt NeSyC to simulation-based environments by collecting execution feedback for each action.
Successful executions are treated as positive evidence, while failed executions are treated as negative evidence.
Such feedback is used to trigger rule refinement, allowing the agent to revise incomplete or overly permissive action rules.
(3) \textit{Contrastive generality improvement scheme},
by representing symbolic knowledge in PDDL, we simplify the contrastive refinement process using PDDL VAL~\cite{sy:val}.
Instead of relying heavily on the LM to verify whether a rule is sufficiently general or overly permissive, we use the symbolic validator to check whether candidate rules are consistent with positive executions while excluding negative executions.
(4) \textit{Task planning},
we replace the original ASP-based inference procedure with PDDL-based task planning.
At inference time, the current state and task goal are encoded as a PDDL problem, and the maintained action rules are used by the planner to generate an action plan.

\begin{table*}[htbp]
\centering
\caption{Hyperparameter settings for NeSyC}
\label{app:hyper:nesyc}
\begin{tabular}{l c}
\toprule
\textbf{Hyperparameters} & \textbf{Value} \\
\midrule
Maximum number of refinements & 3 \\
Maximum candidate rules per refinement & 6 \\
Planning timeout (seconds) & 10 \\
\bottomrule
\end{tabular}
\end{table*}

\subsubsection{Buffer of Thoughts (BoT)} 
This method maintains a meta buffer storing a collection of natural language thought templates distilled from past reasoning, and instantiates the most relevant template at inference time to guide structured problem solving. 
We adapt this framework for continual settings by using it to retrieve the most similar thought template from the buffer for a given task specification, instantiate it with task-specific reasoning to produce an action plan, and distill new thought templates from successful reasoning traces back into the buffer for future reuse.

We implement BoT referring to the official repository~\footnote{\url{https://github.com/YangLing0818/buffer-of-thought-llm}}.
Implementation of BoT consists of: 
(1) \textit{template retrieval}, where the task specification is compared against all stored template keys via embedding similarity, and the most similar thought template is retrieved from the buffer,
(2) \textit{reasoning instantiation}, where the LM instantiates the retrieved thought template with task-specific reasoning, guided by in-context examples and generates a concrete action plan,
(3) \textit{thought distillation}, where the LM distills the instantiated reasoning into a new thought template, 
(4) \textit{buffer update}, where the distilled template is compared against existing buffer entries and added only if its similarity to existing templates falls below a threshold.

\begin{table*}[htbp]
\centering
\caption{Hyperparameter settings for BoT}
\label{app:hyper:bot}
\begin{tabular}{l c}
\toprule
\textbf{Hyperparameters} & \textbf{Value} \\
\midrule
Instantiation examples & 3 \\
Template similarity threshold & 0.7 \\
\bottomrule
\end{tabular}
\end{table*}

\subsubsection{ReasonFlux} 
This method structures LM reasoning through a library of modular thought blocks that are retrieved and composed at inference time into a fitted thought template, which is then instantiated to guide structured problem solving. 
We include ReasonFlux as a non-continual procedural memory baseline, with its thought block library fixed after initialization, to isolate the generalization benefit of composing multiple procedural knowledge components at inference time.

We implement ReasonFlux referring to the original paper~\footnote{Yang et al., ``ReasonFlux: Hierarchical LLM Reasoning via Scaling Thought Templates,'' arXiv 2025}.
Implementation of ReasonFlux consists of: 
(1) \textit{template planning}, where an LM selects a sequence of thought blocks from the library that are relevant to the given task,
(2) \textit{template composition}, where each planned thought block is matched to the most similar entry in the library via embedding retrieval and assembled into a multi-step thought template,
(3) \textit{reasoning instantiation}, where an LM fills the retrieved thought template with task-specific reasoning referring to examples, and generates an action plan.

\begin{table*}[htbp]
\centering
\caption{Hyperparameter settings for ReasonFlux}
\label{app:hyper:reasonflux}
\begin{tabular}{l c}
\toprule
\textbf{Hyperparameters} & \textbf{Value} \\
\midrule
Instantiation examples & 3 \\
\bottomrule
\end{tabular}
\end{table*}

\subsubsection{Neurosymbolic Proceduralization (NeSyPr)}
This method maintains a vector-quantized procedural memory storing composable procedure units compiled from symbolic tool-computed plans, and uses feedback-labeled positive and negative procedure banks with contrastive decoding at inference time to generate action plans without online symbolic tools.
We adapt this framework to continual settings by maintaining the procedural memory and feedback-labeled procedure banks across episodes, allowing successful and failed procedures collected from previous episodes to continuously guide and refine future action planning.

We implement NeSyPr referring to the original paper~\footnote{Choi et al., ``NeSyPr: Neurosymbolic Proceduralization For Efficient Embodied Reasoning.'' NeurIPS 2025}. 
Implementation of NeSyPr consists of: 
(1) \textit{PDDL-based symbolic supervision},
we use a PDDL planner as the symbolic tool for generating task-specific expert plans for the warm-up set.
Given the current symbolic state and goal, the planner produces action sequences that serve as supervision for proceduralizing symbolic reasoning into the LM-based agent.
(2) \textit{Procedural memory construction},
we convert planner-generated expert trajectories into procedural knowledge and store them in procedural memory.
This allows the agent to reuse symbolic planning knowledge without explicitly invoking the symbolic planner during inference.
(3) \textit{Execution-based positive and negative procedure banks},
we adapt NeSyPr to simulation-based continual environments by collecting execution feedback for generated procedures during inference.
Successful procedures are stored in the positive procedure bank, while failed procedures are stored in the negative procedure bank.
These feedback-labeled procedure banks are maintained across episodes and used to guide future action generation.

\begin{table*}[htbp]
\centering
\caption{Hyperparameter settings for NeSyPr}
\label{app:hyper:nesypr}
\begin{tabular}{l c}
\toprule
\textbf{Hyperparameters} & \textbf{Value} \\
\midrule
Procedure retrieval top-$k$ & 1 \\
Contrastive decoding weight ($\alpha$) &  0.1 \\
Procedure-unit size & 32 \\
Procedure-book size & 1024 \\
Positive procedure bank size & 1024 \\
Negative procedure bank size & 1024 \\
\bottomrule
\end{tabular}
\end{table*}

\clearpage
\section{Additional Experimental Results}

\subsection{Open-Ended Environment Results and Analysis}

\begin{table*}[ht]
\caption{
Detailed performance in VirtualHome across lifelong learning evaluation blocks.
These results correspond to Table~\ref{tab:main:1} and Figure~\ref{fig:main:1} in the main paper (Section~\ref{sec:eval:main}).
Results are reported over three random seeds for inference-based methods and nine random seeds for learning-based methods.
}
\label{app:tab:main:virtualhome}
\begin{center}
\begin{sc}
\begin{subtable}[Average Performance at evaluation blocks 1--3]{
\begin{adjustbox}{width=0.98\linewidth}
\begin{tabular}{l ccc ccc ccc}
    \toprule
    VirtualHome & \multicolumn{3}{c}{AP$^{(1)}$} & \multicolumn{3}{c}{AP$^{(2)}$} & \multicolumn{3}{c}{AP$^{(3)}$} \\
    \cmidrule(lr){1-1} \cmidrule(lr){2-4} \cmidrule(lr){5-7} \cmidrule(lr){8-10}
    Method & SR (\%) & GC (\%) & SPL & SR (\%) & GC (\%) & SPL & SR (\%) & GC (\%) & SPL  \\
    \midrule
    RAP
    & \mstd{41.0}{3.8} & \mstd{45.5}{3.8} & \mstd{0.41}{0.04}
    & \mstd{38.3}{5.4} & \mstd{43.2}{5.8} & \mstd{0.38}{0.06}
    & \mstd{44.0}{1.8} & \mstd{48.2}{2.6} & \mstd{0.43}{0.02}
    \\
    \rowcolor{lightgray}
    ExpeL$^\star$
    & \mstd{58.3}{6.4} & \mstd{63.1}{5.2} & \mstd{0.55}{0.08}
    & \mstd{62.6}{3.4} & \mstd{66.9}{2.6} & \mstd{0.60}{0.04}
    & \mstd{63.2}{3.2} & \mstd{68.1}{2.7} & \mstd{0.61}{0.03}
    \\
    \rowcolor{lightgray}
    A-Mem$^\star$
    & \mstd{34.2}{6.0} & \mstd{39.5}{5.5} & \mstd{0.32}{0.06}
    & \mstd{32.8}{6.4} & \mstd{38.2}{6.4} & \mstd{0.31}{0.06}
    & \mstd{30.7}{5.4} & \mstd{35.9}{5.7} & \mstd{0.29}{0.05}
    \\ 
    \rowcolor{lightgray}
    NeSyC
    & \mstd{38.5}{13.7} & \mstd{39.3}{13.6} & \mstd{0.35}{0.14}
    & \mstd{54.3}{14.4} & \mstd{56.0}{12.4} & \mstd{0.54}{0.14}
    & \mstd{52.5}{15.0} & \mstd{54.5}{13.7} & \mstd{0.53}{0.15}
    \\
    BoT
    & \mstd{58.1}{9.6} & \mstd{62.4}{9.2} & \mstd{0.57}{0.10}
    & \mstd{60.1}{8.4} & \mstd{64.9}{8.9} & \mstd{0.58}{0.08}
    & \mstd{60.5}{6.7} & \mstd{66.4}{6.4} & \mstd{0.59}{0.07}
    \\
    ReasonFlux
    & \mstd{64.9}{1.5} & \mstd{70.0}{1.4} & \mstd{0.64}{0.02}
    & \mstd{64.9}{1.5} & \mstd{70.0}{1.4} & \mstd{0.64}{0.02}
    & \mstd{64.9}{1.5} & \mstd{70.0}{1.4} & \mstd{0.64}{0.02}
    \\
    NeSyPr
    & \mstd{63.1}{1.6} & \mstd{68.2}{1.4} & \mstd{0.63}{0.01}
    & \mstd{63.8}{1.6} & \mstd{68.5}{1.5} & \mstd{0.63}{0.02}
    & \mstd{64.0}{1.6} & \mstd{68.5}{1.5} & \mstd{0.64}{0.02}
    \\
    \rowcolor{lightgray}
    $\ourmodel$ (Ours)
    & \mstd{62.2}{2.6} & \mstd{67.3}{2.6} & \mstd{0.62}{0.03}
    & \mstd{67.2}{4.7} & \mstd{71.4}{4.6} & \mstd{0.67}{0.05}
    & \mstd{72.4}{1.1} & \mstd{75.5}{1.4} & \mstd{0.72}{0.01}
    \\
    \midrule
    Gideon (Oracle)
    & \mstd{51.6}{3.2} & \mstd{56.3}{3.3} & \mstd{0.52}{0.03}
    & \mstd{73.3}{1.7} & \mstd{75.5}{1.8} & \mstd{0.73}{0.02}
    & \mstd{88.0}{1.5} & \mstd{90.3}{1.5} & \mstd{0.88}{0.01}
    \\
    \bottomrule
\end{tabular}
\end{adjustbox}
}
\end{subtable}
\begin{subtable}[Average Performance at evaluation blocks 4--5 and Average Incremental Performance at block 5]{
\begin{adjustbox}{width=0.98\linewidth}
\begin{tabular}{l ccc ccc ccc}
    \toprule
    VirtualHome & \multicolumn{3}{c}{AP$^{(4)}$} & \multicolumn{3}{c}{AP$^{(5)}$} & \multicolumn{3}{c}{AIP$^{(5)}$} \\
    \cmidrule(rl){1-1} \cmidrule(rl){2-4} \cmidrule(rl){5-7} \cmidrule(rl){8-10}
    Method & SR (\%) & GC (\%) & SPL & SR (\%) & GC (\%) & SPL & SR (\%) & GC (\%) & SPL  \\
    \midrule
    RAP
    & \mstd{45.1}{2.1} & \mstd{49.5}{1.6} & \mstd{0.45}{0.02}
    & \mstd{52.6}{2.8} & \mstd{55.1}{2.7} & \mstd{0.52}{0.03}
    & \mstd{44.2}{1.2} & \mstd{48.3}{1.6} & \mstd{0.44}{0.01}
    \\
    \rowcolor{lightgray}
    ExpeL$^\star$
    & \mstd{63.2}{3.1} & \mstd{67.8}{3.2} & \mstd{0.61}{0.03}
    & \mstd{66.3}{5.1} & \mstd{70.5}{5.3} & \mstd{0.64}{0.05}
    & \mstd{62.7}{2.3} & \mstd{67.3}{2.7} & \mstd{0.60}{0.04}
    \\
    \rowcolor{lightgray}
    A-Mem$^\star$
    & \mstd{27.0}{8.3} & \mstd{32.0}{8.9} & \mstd{0.25}{0.08}
    & \mstd{25.4}{8.0} & \mstd{29.5}{7.5} & \mstd{0.24}{0.08}
    & \mstd{30.0}{6.3} & \mstd{35.0}{6.3} & \mstd{0.28}{0.06}
    \\
    \rowcolor{lightgray}
    NeSyC
    & \mstd{53.9}{16.9} & \mstd{55.8}{15.0} & \mstd{0.54}{0.17}
    & \mstd{60.4}{13.2} & \mstd{61.4}{11.9} & \mstd{0.60}{0.13}
    & \mstd{51.9}{14.6} & \mstd{53.4}{13.3} & \mstd{0.51}{0.15}
    \\
    BoT
    & \mstd{62.5}{7.3} & \mstd{67.6}{8.0} & \mstd{0.61}{0.08}
    & \mstd{67.6}{6.3} & \mstd{71.3}{7.3} & \mstd{0.65}{0.08}
    & \mstd{61.8}{7.5} & \mstd{66.5}{7.8} & \mstd{0.60}{0.08}
    \\
    ReasonFlux
    & \mstd{64.9}{1.5} & \mstd{70.0}{1.4} & \mstd{0.64}{0.02}
    & \mstd{64.9}{1.5} & \mstd{70.0}{1.4} & \mstd{0.64}{0.02}
    & \mstd{64.9}{1.5} & \mstd{70.0}{1.4} & \mstd{0.64}{0.02}
    \\ 
    NeSyPr
    & \mstd{63.8}{1.6} & \mstd{68.4}{1.6} & \mstd{0.63}{0.02}
    & \mstd{64.2}{1.7} & \mstd{68.7}{1.3} & \mstd{0.64}{0.02}
    & \mstd{63.8}{1.6} & \mstd{68.5}{1.5} & \mstd{0.63}{0.02}
    \\
    \rowcolor{lightgray}
    $\ourmodel$ (Ours)
    & \mstd{75.7}{1.7} & \mstd{79.6}{2.2} & \mstd{0.75}{0.02}
    & \mstd{81.5}{1.0} & \mstd{85.2}{1.5} & \mstd{0.81}{0.01}
    & \mstd{71.8}{2.2} & \mstd{75.8}{2.5} & \mstd{0.72}{0.02}
    \\
    \midrule
    Gideon (Oracle)
    & \mstd{93.2}{3.4} & \mstd{94.5}{2.5} & \mstd{0.93}{0.03}
    & \mstd{99.7}{0.0} & \mstd{100.0}{0.0} & \mstd{1.00}{0.00}
    & \mstd{81.1}{1.9} & \mstd{83.3}{1.8} & \mstd{0.81}{0.02}
    \\
    \bottomrule
\end{tabular}
\end{adjustbox}
}
\end{subtable}
\end{sc}
\end{center}
\footnotesize $^\star$ Uses a larger 1.7B base LM
\end{table*}

\paragraph{VirtualHome.}
Table~\ref{app:tab:main:virtualhome} reports block-wise VirtualHome results on the seen task stream, complementing the main results in Table~\ref{tab:main:1} and Figure~\ref{fig:main:1}.
This experiment examines whether each method continues to improve throughout lifelong learning.
Across evaluation blocks, $\ourmodel$ steadily improves and becomes the strongest non-oracle method after the early stage.
Compared with experience retrieval, declarative memory, and procedural memory baselines, $\ourmodel$ achieves higher final and incremental performance, showing that coupling declarative rule revision with procedural adapter compilation is more effective than relying on a single memory type.
The remaining gap to Gideon indicates that complete environment knowledge still provides an upper bound, while $\ourmodel$ narrows this gap without oracle access to such knowledge.

Under $\mathrm{SR}$, $\ourmodel$ reaches $81.5\%$ at $\mathrm{AP}^{(5)}$ and $71.8\%$ at $\mathrm{AIP}^{(5)}$, indicating strong final performance with consistent improvement throughout lifelong learning.
Among declarative baselines, $\ourmodel$ outperforms ExpeL despite ExpeL using a $3\times$ larger base LM, while NeSyC shows higher variance despite sharing the same 0.6B base LM.
This suggests that declarative knowledge alone, even when symbolically validated, can remain less stable without procedural consolidation.
Among procedural baselines, BoT and ReasonFlux achieve competitive early or final performance, but their gains remain weaker than $\ourmodel$ after lifelong learning.
These results support that declarative revision and incremental procedural compilation jointly improve final performance and learning consistency throughout lifelong learning.

\newpage
\begin{table*}[ht]
\caption{
Detailed performance in ALFWorld across lifelong learning evaluation blocks.
These results correspond to Table~\ref{tab:main:1} and Figure~\ref{fig:main:1} in the main paper (Section~\ref{sec:eval:main}).
}
\label{app:tab:main:alfworld}
\begin{center}
\begin{sc}
\begin{subtable}[Average Performance at evaluation blocks 1--3]{
\begin{adjustbox}{width=0.98\linewidth}
\begin{tabular}{l ccc ccc ccc}
    \toprule
    ALFWorld & \multicolumn{3}{c}{AP$^{(1)}$} & \multicolumn{3}{c}{AP$^{(2)}$} & \multicolumn{3}{c}{AP$^{(3)}$} \\
    \cmidrule(lr){1-1} \cmidrule(lr){2-4} \cmidrule(lr){5-7} \cmidrule(lr){8-10}
    Method & SR (\%) & GC (\%) & SPL & SR (\%) & GC (\%) & SPL & SR (\%) & GC (\%) & SPL  \\
    \midrule
    RAP
    & \mstd{12.1}{0.2} & \mstd{27.9}{0.8} & \mstd{0.12}{0.00}
    & \mstd{12.1}{0.6} & \mstd{27.2}{1.3} & \mstd{0.12}{0.01}
    & \mstd{11.3}{1.5} & \mstd{26.5}{1.0} & \mstd{0.11}{0.02} 
    \\
    \rowcolor{lightgray}
    ExpeL$^\star$
    & \mstd{7.2}{1.1} & \mstd{22.8}{1.7} & \mstd{0.07}{0.01}
    & \mstd{9.0}{0.5} & \mstd{24.9}{1.0} & \mstd{0.09}{0.01}
    & \mstd{8.0}{1.2} & \mstd{23.9}{1.9} & \mstd{0.08}{0.01}
    \\
    \rowcolor{lightgray}
    A-Mem$^\star$
    & \mstd{0.6}{0.4} & \mstd{10.9}{1.0} & \mstd{0.00}{0.00}
    & \mstd{1.7}{0.7} & \mstd{14.2}{2.0} & \mstd{0.02}{0.01}
    & \mstd{1.2}{0.6} & \mstd{13.5}{1.3} & \mstd{0.01}{0.01}
    \\
    \rowcolor{lightgray}
    NeSyC
    & \mstd{20.4}{24.4} & \mstd{35.9}{36.9} & \mstd{0.20}{0.24}
    & \mstd{32.4}{20.0} & \mstd{58.1}{29.2} & \mstd{0.32}{0.20}
    & \mstd{39.3}{17.8} & \mstd{67.9}{17.9} & \mstd{0.39}{0.18}
    \\
    BoT
    & \mstd{3.4}{1.5} & \mstd{13.1}{4.4} & \mstd{0.03}{0.02}
    & \mstd{3.0}{0.7} & \mstd{13.0}{4.1} & \mstd{0.03}{0.01}
    & \mstd{3.4}{1.5} & \mstd{13.6}{4.4} & \mstd{0.03}{0.02}
    \\ 
    ReasonFlux
    & \mstd{3.8}{0.9} & \mstd{16.6}{2.3} & \mstd{0.04}{0.01}
    & \mstd{3.8}{0.9} & \mstd{16.6}{2.3} & \mstd{0.04}{0.01}
    & \mstd{3.8}{0.9} & \mstd{16.6}{2.3} & \mstd{0.04}{0.01}
    \\
    NeSyPr
    & \mstd{25.4}{1.9} & \mstd{40.6}{3.5} & \mstd{0.25}{0.02}
    & \mstd{25.7}{1.9} & \mstd{40.7}{3.4} & \mstd{0.26}{0.02}
    & \mstd{25.8}{1.9} & \mstd{40.9}{3.2} & \mstd{0.26}{0.02}
    \\
    \rowcolor{lightgray}
    $\ourmodel$ (Ours)
    & \mstd{32.5}{3.3} & \mstd{52.2}{2.6} & \mstd{0.32}{0.03}
    & \mstd{53.7}{2.5} & \mstd{67.4}{3.7} & \mstd{0.53}{0.03}
    & \mstd{56.7}{3.3} & \mstd{71.2}{2.9} & \mstd{0.56}{0.03}
    \\
    \midrule
    Gideon (Oracle)
    & \mstd{42.2}{0.5} & \mstd{62.1}{0.2} & \mstd{0.42}{0.01}
    & \mstd{50.4}{0.5} & \mstd{82.8}{0.8} & \mstd{0.50}{0.00}
    & \mstd{71.1}{0.7} & \mstd{91.9}{0.7} & \mstd{0.71}{0.01}
    \\
    \bottomrule
\end{tabular}
\end{adjustbox}
}
\end{subtable}
\begin{subtable}[Average Performance at evaluation blocks 4--5 and Average Incremental Performance at block 5]{
\begin{adjustbox}{width=0.98\linewidth}
\begin{tabular}{l ccc ccc ccc}
    \toprule
    ALFWorld & \multicolumn{3}{c}{AP$^{(4)}$} & \multicolumn{3}{c}{AP$^{(5)}$} & \multicolumn{3}{c}{AIP$^{(5)}$} \\
    \cmidrule(rl){1-1} \cmidrule(rl){2-4} \cmidrule(rl){5-7} \cmidrule(rl){8-10}
    Method & SR (\%) & GC (\%) & SPL & SR (\%) & GC (\%) & SPL & SR (\%) & GC (\%) & SPL  \\
    \midrule
    RAP
    & \mstd{11.8}{0.2} & \mstd{26.6}{0.5} & \mstd{0.12}{0.00}
    & \mstd{12.3}{0.5} & \mstd{26.2}{0.4} & \mstd{0.12}{0.00}
    & \mstd{11.9}{0.3} & \mstd{26.9}{0.5} & \mstd{0.12}{0.00}  
    \\
    \rowcolor{lightgray}
    ExpeL$^\star$
    & \mstd{8.1}{0.7} & \mstd{24.6}{0.7} & \mstd{0.08}{0.01}
    & \mstd{9.2}{0.6} & \mstd{25.3}{1.1} & \mstd{0.09}{0.01} 
    & \mstd{8.3}{0.5} & \mstd{24.3}{1.2} & \mstd{0.08}{0.00}  
    \\
    \rowcolor{lightgray}
    A-Mem$^\star$
    & \mstd{1.3}{0.5} & \mstd{12.8}{0.6} & \mstd{0.01}{0.00}
    & \mstd{1.3}{0.7} & \mstd{13.0}{3.1} & \mstd{0.01}{0.01}
    & \mstd{1.2}{0.3} & \mstd{12.9}{0.7} & \mstd{0.01}{0.00} 
    \\
    \rowcolor{lightgray}
    NeSyC
    & \mstd{39.7}{17.5} & \mstd{68.0}{19.7} & \mstd{0.40}{0.18}
    & \mstd{40.9}{17.9} & \mstd{68.5}{19.9} & \mstd{0.41}{0.18}
    & \mstd{34.5}{19.6} & \mstd{59.7}{24.7} & \mstd{0.35}{0.20}
    \\
    BoT
    & \mstd{3.4}{1.5} & \mstd{13.6}{4.4} & \mstd{0.03}{0.02}
    & \mstd{4.1}{0.8} & \mstd{14.4}{3.5} & \mstd{0.04}{0.01} 
    & \mstd{3.5}{1.2} & \mstd{13.5}{4.2} & \mstd{0.03}{0.01}  
    \\
    ReasonFlux
    & \mstd{3.8}{0.9} & \mstd{16.6}{2.3} & \mstd{0.04}{0.01} 
    & \mstd{3.8}{0.9} & \mstd{16.6}{2.3} & \mstd{0.04}{0.01} 
    & \mstd{3.8}{0.9} & \mstd{16.6}{2.3} & \mstd{0.04}{0.01} 
    \\
    NeSyPr
    & \mstd{25.8}{1.8} & \mstd{40.7}{3.3} & \mstd{0.26}{0.02}
    & \mstd{26.0}{1.5} & \mstd{41.0}{3.2} & \mstd{0.26}{0.01}
    & \mstd{25.7}{1.8} & \mstd{40.8}{3.3} & \mstd{0.26}{0.02}
    \\
    \rowcolor{lightgray}
    $\ourmodel$ (Ours)
    & \mstd{63.2}{1.8} & \mstd{76.9}{2.4} & \mstd{0.63}{0.02}
    & \mstd{76.8}{0.3} & \mstd{81.4}{7.1} & \mstd{0.77}{0.00}
    & \mstd{56.6}{2.3} & \mstd{69.8}{3.6} & \mstd{0.56}{0.02}
    \\
    \midrule
    Gideon (Oracle)
    & \mstd{91.7}{0.7} & \mstd{95.5}{1.2} & \mstd{0.92}{0.01}
    & \mstd{100.0}{0.0} & \mstd{100.0}{0.0} & \mstd{1.00}{0.00}
    & \mstd{71.1}{0.5} & \mstd{86.5}{0.6} & \mstd{0.71}{0.00}
    \\
    \bottomrule
\end{tabular}
\end{adjustbox}
}
\end{subtable}
\end{sc}
\end{center}
\footnotesize $^\star$ Uses a larger 1.7B base LM
\end{table*}

\paragraph{ALFWorld.}
Table~\ref{app:tab:main:alfworld} reports detailed ALFWorld results across evaluation blocks, complementing the main results in Table~\ref{tab:main:1} and Figure~\ref{fig:main:1}.
This experiment examines whether each method continues to improve throughout lifelong learning in an environment that requires multi-hop argument binding over the initial state.
Across evaluation blocks, $\ourmodel$ steadily improves and remains the strongest non-oracle method from the first block onward.
Compared with experience retrieval, declarative memory, and procedural memory baselines, $\ourmodel$ achieves higher final and incremental performance, showing that coupling declarative rule revision with procedural adapter compilation is more effective than relying on a single memory type.
The remaining gap to Gideon indicates that complete environment knowledge still provides an upper bound, while $\ourmodel$ narrows this gap without oracle access to such knowledge.

Under $\mathrm{SR}$, $\ourmodel$ reaches $76.8\%$ at $\mathrm{AP}^{(5)}$ and $56.6\%$ at $\mathrm{AIP}^{(5)}$, indicating strong final performance with consistent improvement throughout lifelong learning.
LM-centered baselines (RAP, ExpeL, A-Mem, BoT, and ReasonFlux) remain below $13\%$ at $\mathrm{AP}^{(5)}$, suggesting that memory augmentation without symbolic structure is insufficient for resolving multi-hop argument binding in ALFWorld.
Among neurosymbolic baselines, NeSyPr improves over LM-centered methods but remains weaker than NeSyC, indicating that procedural knowledge benefits from symbolic structure but is limited without continual declarative revision.
NeSyC performs better than other baselines by maintaining a symbolically validated declarative rule base, but its performance remains substantially below $\ourmodel$ and shows high variance.
Together with the main \textsc{Unseen} evaluation, where $\ourmodel$ reaches $65.8\%$ compared with $43.7\%$ for NeSyC and $7.0\%$ for NeSyPr, these results support that continual declarative revision and incremental procedural compilation are important for lifelong learning in environments demanding structured reasoning.

\newpage
\begin{table*}[ht]
\caption{
Detailed performance in EB-Habitat across lifelong learning evaluation blocks.
These results correspond to Figure~\ref{fig:main:1} in the main paper (Section~\ref{sec:eval:main}).
}
\label{app:tab:main:habitat}
\begin{center}
\begin{sc}
\begin{subtable}[Average Performance at evaluation blocks 1--3]{
\begin{adjustbox}{width=0.98\linewidth}
\begin{tabular}{l ccc ccc ccc}
    \toprule
    EB-Habitat & \multicolumn{3}{c}{AP$^{(1)}$} & \multicolumn{3}{c}{AP$^{(2)}$} & \multicolumn{3}{c}{AP$^{(3)}$} \\
    \cmidrule(lr){1-1} \cmidrule(lr){2-4} \cmidrule(lr){5-7} \cmidrule(lr){8-10}
    Method & SR (\%) & GC (\%) & SPL & SR (\%) & GC (\%) & SPL & SR (\%) & GC (\%) & SPL  \\
    \midrule
    RAP
    & \mstd{15.2}{1.8} & \mstd{20.4}{3.1} & \mstd{0.14}{0.02}
    & \mstd{18.8}{10.4} & \mstd{23.5}{8.8} & \mstd{0.19}{0.10}
    & \mstd{18.1}{8.4} & \mstd{24.0}{10.2} & \mstd{0.18}{0.08} 
    \\
    \rowcolor{lightgray}
    ExpeL$^\star$
    & \mstd{41.3}{8.1} & \mstd{46.1}{6.4} & \mstd{0.41}{0.08}
    & \mstd{47.1}{7.2} & \mstd{52.7}{8.3} & \mstd{0.46}{0.07}
    & \mstd{51.4}{5.4} & \mstd{56.0}{4.4} & \mstd{0.51}{0.06}
    \\
    \rowcolor{lightgray}
    A-Mem$^\star$
    & \mstd{8.7}{4.7} & \mstd{12.4}{4.8} & \mstd{0.08}{0.05}
    & \mstd{9.4}{5.4} & \mstd{15.4}{8.2} & \mstd{0.08}{0.06}
    & \mstd{10.9}{3.1} & \mstd{15.9}{5.7} & \mstd{0.09}{0.03}
    \\
    \rowcolor{lightgray}
    NeSyC
    & \mstd{20.3}{26.7} & \mstd{22.2}{26.0} & \mstd{0.20}{0.27}
    & \mstd{48.2}{19.5} & \mstd{50.1}{18.8} & \mstd{0.48}{0.19}
    & \mstd{54.1}{23.9} & \mstd{56.1}{23.5} & \mstd{0.54}{0.24} 
    \\
    BoT
    & \mstd{21.0}{8.0} & \mstd{27.6}{7.9} & \mstd{0.21}{0.08}
    & \mstd{18.1}{2.7} & \mstd{25.0}{4.3} & \mstd{0.18}{0.03}
    & \mstd{28.3}{1.8} & \mstd{33.2}{1.0} & \mstd{0.28}{0.02}
    \\
    ReasonFlux
    & \mstd{23.2}{6.2} & \mstd{32.5}{7.1} & \mstd{0.23}{0.06} 
    & \mstd{23.2}{6.2} & \mstd{32.5}{7.1} & \mstd{0.23}{0.06} 
    & \mstd{23.2}{6.2} & \mstd{32.5}{7.1} & \mstd{0.23}{0.06} 
    \\
    NeSyPr
    & \mstd{26.1}{2.7} & \mstd{34.6}{2.1} & \mstd{0.25}{0.03}
    & \mstd{25.2}{1.2} & \mstd{34.4}{0.8} & \mstd{0.24}{0.02}
    & \mstd{26.5}{2.4} & \mstd{35.1}{1.4} & \mstd{0.26}{0.02}  
    \\
    \rowcolor{lightgray}
    $\ourmodel$ (Ours)
    & \mstd{51.5}{2.5} & \mstd{54.0}{1.0} & \mstd{0.49}{0.04}
    & \mstd{63.8}{2.5} & \mstd{65.7}{2.5} & \mstd{0.63}{0.03}
    & \mstd{73.9}{4.3} & \mstd{75.8}{2.4} & \mstd{0.73}{0.05}  
    \\
    \midrule
    Gideon (Oracle)
    & \mstd{61.6}{5.5} & \mstd{64.6}{4.0} & \mstd{0.62}{0.05}
    & \mstd{68.1}{1.3} & \mstd{69.1}{1.5} & \mstd{0.68}{0.01}
    & \mstd{79.7}{4.5} & \mstd{81.0}{4.0} & \mstd{0.79}{0.04}  \\
    \bottomrule
\end{tabular}
\end{adjustbox}
}
\end{subtable}
\begin{subtable}[Average Performance at evaluation blocks 4--5 and Average Incremental Performance at block 5]{
\begin{adjustbox}{width=0.98\linewidth}
\begin{tabular}{l ccc ccc ccc}
    \toprule
    EB-Habitat & \multicolumn{3}{c}{AP$^{(4)}$} & \multicolumn{3}{c}{AP$^{(5)}$} & \multicolumn{3}{c}{AIP$^{(5)}$} \\
    \cmidrule(rl){1-1} \cmidrule(rl){2-4} \cmidrule(rl){5-7} \cmidrule(rl){8-10}
    Method & SR (\%) & GC (\%) & SPL & SR (\%) & GC (\%) & SPL & SR (\%) & GC (\%) & SPL  \\
    \midrule
    RAP
    & \mstd{15.2}{5.3} & \mstd{20.2}{5.8} & \mstd{0.14}{0.05}
    & \mstd{15.9}{5.4} & \mstd{20.7}{5.9} & \mstd{0.16}{0.05} 
    & \mstd{16.7}{5.6} & \mstd{21.7}{5.4} & \mstd{0.16}{0.06}  
    \\
    \rowcolor{lightgray}
    ExpeL$^\star$
    & \mstd{48.6}{5.4} & \mstd{54.9}{6.8} & \mstd{0.48}{0.06}
    & \mstd{47.1}{10.8} & \mstd{51.9}{9.0} & \mstd{0.47}{0.11}
    & \mstd{47.1}{5.7} & \mstd{52.3}{5.6} & \mstd{0.46}{0.06}
    \\
    \rowcolor{lightgray}
    A-Mem$^\star$
    & \mstd{6.5}{1.8} & \mstd{10.2}{2.5} & \mstd{0.05}{0.02}
    & \mstd{3.6}{2.1} & \mstd{9.8}{6.2} & \mstd{0.03}{0.01}
    & \mstd{7.8}{2.8} & \mstd{12.7}{4.4} & \mstd{0.07}{0.03}
    \\
    \rowcolor{lightgray}
    NeSyC
    & \mstd{68.8}{26.9} & \mstd{70.9}{26.8} & \mstd{0.69}{0.27}
    & \mstd{80.6}{22.6} & \mstd{82.8}{22.6} & \mstd{0.81}{0.23}
    & \mstd{54.4}{23.9} & \mstd{56.4}{23.5} & \mstd{0.54}{0.24}
    \\
    BoT
    & \mstd{28.3}{3.1} & \mstd{32.8}{3.3} & \mstd{0.28}{0.03}
    & \mstd{29.0}{2.0} & \mstd{35.2}{0.4} & \mstd{0.28}{0.02}
    & \mstd{24.9}{2.6} & \mstd{30.7}{1.2} & \mstd{0.25}{0.03}  
    \\
    ReasonFlux
    & \mstd{23.2}{6.2} & \mstd{32.5}{7.1} & \mstd{0.23}{0.06} 
    & \mstd{23.2}{6.2} & \mstd{32.5}{7.1} & \mstd{0.23}{0.06} 
    & \mstd{23.2}{6.2} & \mstd{32.5}{7.1} & \mstd{0.23}{0.06} 
    \\
    NeSyPr
    & \mstd{26.5}{1.8} & \mstd{34.8}{1.2} & \mstd{0.26}{0.02}
    & \mstd{28.3}{2.2} & \mstd{36.4}{0.9} & \mstd{0.27}{0.02}
    & \mstd{26.5}{2.0} & \mstd{35.1}{1.3} & \mstd{0.26}{0.02}
    \\
    \rowcolor{lightgray}
    $\ourmodel$ (Ours)
    & \mstd{86.2}{1.3} & \mstd{88.0}{1.2} & \mstd{0.86}{0.02}
    & \mstd{94.2}{1.3} & \mstd{94.4}{1.6} & \mstd{0.94}{0.01}
    & \mstd{73.9}{2.4} & \mstd{75.6}{1.7} & \mstd{0.73}{0.03}
    \\
    \midrule
    Gideon (Oracle)
    & \mstd{92.8}{1.3} & \mstd{93.0}{0.8} & \mstd{0.92}{0.01}
    & \mstd{100.0}{0.0} & \mstd{100.0}{0.0} & \mstd{1.00}{0.00}
    & \mstd{80.4}{2.5} & \mstd{81.5}{2.1} & \mstd{0.80}{0.02}
    \\
    \bottomrule
\end{tabular}
\end{adjustbox}
}
\end{subtable}
\end{sc}
\end{center}
\footnotesize $^\star$ Uses a larger 1.7B base LM
\end{table*}

\paragraph{EB-Habitat.}
Table~\ref{app:tab:main:habitat} reports detailed EB-Habitat results across evaluation blocks, complementing the main results in Figure~\ref{fig:main:1}.
This experiment examines whether each method continues to improve throughout lifelong learning in EB-Habitat.
Across evaluation blocks, $\ourmodel$ steadily improves and remains the strongest non-oracle method from the first block onward.
Compared with experience retrieval, declarative memory, and procedural memory baselines, $\ourmodel$ achieves higher final and incremental performance, showing that coupling declarative rule revision with procedural adapter compilation is consistently effective in this environment.
The remaining gap to Gideon indicates that complete environment knowledge still provides an upper bound, while $\ourmodel$ narrows this gap without oracle access to such knowledge.

Under $\mathrm{SR}$, $\ourmodel$ reaches $94.2\%$ at $\mathrm{AP}^{(5)}$ and $73.9\%$ at $\mathrm{AIP}^{(5)}$, indicating strong final performance with consistent improvement throughout lifelong learning.
Among declarative baselines, NeSyC achieves the strongest final performance but shows high variance, while ExpeL performs competitively in earlier blocks despite using a larger base LM.
Among procedural baselines, BoT, ReasonFlux, and NeSyPr remain substantially below $\ourmodel$ across final and incremental evaluations.
These results suggest that EB-Habitat benefits from coupling declarative rule revision with procedural compilation, as its rearrangement tasks require grounding object-centric goals into executable high-level actions while maintaining reliable multi-step execution.

\newpage
\begin{table*}[ht]
\caption{
Detailed performance in the PDDLGym Minecraft domain across lifelong learning evaluation blocks.
These results correspond to Figure~\ref{fig:main:1} in the main paper (Section~\ref{sec:eval:main}).
}
\label{app:tab:main:pddlgym:minecraft}
\begin{center}
\begin{sc}
\begin{subtable}[Average Performance at evaluation blocks 1--3]{
\begin{adjustbox}{width=0.98\linewidth}
\begin{tabular}{l ccc ccc ccc}
    \toprule
    PDDLGym-Mine. & \multicolumn{3}{c}{AP$^{(1)}$} & \multicolumn{3}{c}{AP$^{(2)}$} & \multicolumn{3}{c}{AP$^{(3)}$} \\
    \cmidrule(lr){1-1} \cmidrule(lr){2-4} \cmidrule(lr){5-7} \cmidrule(lr){8-10}
    Method & SR (\%) & GC (\%) & SPL & SR (\%) & GC (\%) & SPL & SR (\%) & GC (\%) & SPL  \\
    \midrule
    RAP
    & \mstd{12.7}{3.6} & \mstd{31.8}{3.4} & \mstd{0.13}{0.04}
    & \mstd{12.6}{3.3} & \mstd{29.3}{3.9} & \mstd{0.12}{0.03}
    & \mstd{12.6}{1.3} & \mstd{29.4}{3.2} & \mstd{0.12}{0.01}
    \\
    \rowcolor{lightgray}
    ExpeL$^\star$
    & \mstd{30.9}{0.6} & \mstd{51.9}{2.7} & \mstd{0.30}{0.00}
    & \mstd{28.4}{2.6} & \mstd{47.3}{3.0} & \mstd{0.28}{0.03}
    & \mstd{30.6}{2.4} & \mstd{48.7}{5.7} & \mstd{0.30}{0.02}
    \\
    \rowcolor{lightgray}
    A-Mem$^\star$
    & \mstd{16.1}{2.0} & \mstd{38.0}{1.2} & \mstd{0.05}{0.02}
    & \mstd{15.4}{1.0} & \mstd{39.6}{2.2} & \mstd{0.04}{0.00}
    & \mstd{14.9}{2.7} & \mstd{40.5}{3.5} & \mstd{0.04}{0.01}
    \\
    \rowcolor{lightgray}
    NeSyC
    & \mstd{34.9}{12.4} & \mstd{34.9}{12.4} & \mstd{0.35}{0.12}
    & \mstd{45.5}{7.3} & \mstd{45.5}{7.3} & \mstd{0.46}{0.07}
    & \mstd{45.5}{7.3} & \mstd{45.5}{7.3} & \mstd{0.46}{0.07}
    \\
    BoT
    & \mstd{16.4}{3.1} & \mstd{36.6}{5.9} & \mstd{0.11}{0.05}
    & \mstd{14.4}{2.6} & \mstd{32.2}{1.6} & \mstd{0.10}{0.04}
    & \mstd{12.9}{4.2} & \mstd{29.5}{4.5} & \mstd{0.08}{0.02}
    \\
    ReasonFlux
    & \mstd{14.1}{4.0} & \mstd{33.8}{9.9} & \mstd{0.12}{0.06}
    & \mstd{14.1}{4.0} & \mstd{33.8}{9.9} & \mstd{0.12}{0.06}
    & \mstd{14.1}{4.0} & \mstd{33.8}{9.9} & \mstd{0.12}{0.06}
    \\
    NeSyPr
    & \mstd{31.4}{1.2} & \mstd{63.2}{1.5} & \mstd{0.31}{0.01}
    & \mstd{31.8}{1.6} & \mstd{63.2}{1.9} & \mstd{0.31}{0.02}
    & \mstd{31.7}{1.6} & \mstd{63.4}{1.7} & \mstd{0.31}{0.02}  \\
    \rowcolor{lightgray}
    $\ourmodel$ (Ours)
    & \mstd{46.8}{2.3} & \mstd{78.9}{1.7} & \mstd{0.47}{0.02}
    & \mstd{58.5}{2.0} & \mstd{82.5}{1.6} & \mstd{0.58}{0.02}
    & \mstd{74.9}{5.6} & \mstd{88.7}{3.3} & \mstd{0.75}{0.06}  \\
    \midrule
    Gideon (Oracle)
    & \mstd{46.9}{0.5} & \mstd{75.2}{0.6} & \mstd{0.47}{0.01}
    & \mstd{60.8}{1.2} & \mstd{84.0}{1.0} & \mstd{0.61}{0.01}
    & \mstd{75.6}{0.8} & \mstd{90.8}{0.2} & \mstd{0.76}{0.01}  \\
    \bottomrule
\end{tabular}
\end{adjustbox}}
\end{subtable}
\begin{subtable}[Average Performance at evaluation blocks 4--5 and Average Incremental Performance at block 5]{
\begin{adjustbox}{width=0.98\linewidth}
\begin{tabular}{l ccc ccc ccc}
    \toprule
    PDDLGym-Mine. & \multicolumn{3}{c}{AP$^{(4)}$} & \multicolumn{3}{c}{AP$^{(5)}$} & \multicolumn{3}{c}{AIP$^{(5)}$} \\
    \cmidrule(rl){1-1} \cmidrule(rl){2-4} \cmidrule(rl){5-7} \cmidrule(rl){8-10}
    Method & SR (\%) & GC (\%) & SPL & SR (\%) & GC (\%) & SPL & SR (\%) & GC (\%) & SPL  \\
    \midrule
    RAP
    & \mstd{13.3}{0.6} & \mstd{30.0}{3.6} & \mstd{0.13}{0.01}
    & \mstd{12.9}{2.1} & \mstd{28.0}{2.4} & \mstd{0.13}{0.02}
    & \mstd{12.8}{1.2} & \mstd{29.7}{3.1} & \mstd{0.13}{0.01}  
    \\
    \rowcolor{lightgray}
    ExpeL$^\star$
    & \mstd{29.3}{2.7} & \mstd{47.3}{5.0} & \mstd{0.29}{0.02}
    & \mstd{28.7}{1.2} & \mstd{47.6}{4.6} & \mstd{0.28}{0.01}  
    & \mstd{29.6}{1.7} & \mstd{48.6}{4.0} & \mstd{0.29}{0.02}  
    \\
    \rowcolor{lightgray}
    A-Mem$^\star$
    & \mstd{15.3}{1.4} & \mstd{45.2}{3.3} & \mstd{0.04}{0.01}
    & \mstd{15.9}{1.8} & \mstd{41.2}{1.7} & \mstd{0.04}{0.01}
    & \mstd{15.5}{1.3} & \mstd{40.9}{0.9} & \mstd{0.04}{0.01}  
    \\
    \rowcolor{lightgray}
    NeSyC
    & \mstd{47.7}{6.9} & \mstd{47.7}{6.9} & \mstd{0.48}{0.07}
    & \mstd{52.2}{0.0} & \mstd{52.2}{0.0} & \mstd{0.52}{0.00}
    & \mstd{45.2}{6.8} & \mstd{45.2}{6.8} & \mstd{0.45}{0.07}
    \\
    BoT
    & \mstd{14.6}{2.7} & \mstd{33.0}{2.8} & \mstd{0.10}{0.04}
    & \mstd{15.5}{3.7} & \mstd{34.7}{2.3} & \mstd{0.11}{0.05} 
    & \mstd{14.8}{3.2} & \mstd{33.2}{2.6} & \mstd{0.10}{0.04}
    \\
    ReasonFlux
    & \mstd{14.1}{4.0} & \mstd{33.8}{9.9} & \mstd{0.12}{0.06}
    & \mstd{14.1}{4.0} & \mstd{33.8}{9.9} & \mstd{0.12}{0.06}
    & \mstd{14.1}{4.0} & \mstd{33.8}{9.9} & \mstd{0.12}{0.06}
    \\
    NeSyPr
    & \mstd{32.3}{1.3} & \mstd{63.5}{1.5} & \mstd{0.32}{0.01}
    & \mstd{32.1}{1.4} & \mstd{63.2}{1.6} & \mstd{0.32}{0.02}
    & \mstd{31.8}{1.4} & \mstd{63.3}{1.6} & \mstd{0.32}{0.01}
    \\
    \rowcolor{lightgray}
    $\ourmodel$ (Ours)
    & \mstd{90.7}{5.5} & \mstd{94.7}{2.6} & \mstd{0.91}{0.05}
    & \mstd{91.1}{0.6} & \mstd{93.8}{1.4} & \mstd{0.91}{0.01}
    & \mstd{72.4}{3.2} & \mstd{87.7}{2.1} & \mstd{0.72}{0.03}
    \\
    \midrule
    Gideon (Oracle)
    & \mstd{88.3}{0.5} & \mstd{95.4}{0.5} & \mstd{0.88}{0.01}
    & \mstd{100.0}{0.0} & \mstd{100.0}{0.0} & \mstd{1.00}{0.00}
    & \mstd{74.3}{0.6} & \mstd{89.1}{0.5} & \mstd{0.74}{0.01}
    \\
    \bottomrule
\end{tabular}
\end{adjustbox}
}
\end{subtable}
\end{sc}
\end{center}
\footnotesize $^\star$ Uses a larger 1.7B base LM
\end{table*}

\paragraph{Minecraft.}
Table~\ref{app:tab:main:pddlgym:minecraft} reports detailed PDDLGym Minecraft results across evaluation blocks, complementing the main results in Figure~\ref{fig:main:1}.
This experiment examines whether each method continues to improve throughout lifelong learning in an object-manipulation and crafting domain.
Across evaluation blocks, $\ourmodel$ improves steadily and remains the strongest non-oracle method from the first block onward.
Compared with experience retrieval, declarative memory, and procedural memory baselines, $\ourmodel$ achieves higher final and incremental performance, showing that coupling declarative rule revision with procedural adapter compilation is consistently effective in this domain.
The remaining gap to Gideon indicates that complete environment knowledge still provides an upper bound, while $\ourmodel$ narrows this gap without oracle access to such knowledge.

Under $\mathrm{SR}$, $\ourmodel$ reaches $91.1\%$ at $\mathrm{AP}^{(5)}$ and $72.4\%$ at $\mathrm{AIP}^{(5)}$, indicating strong final performance with consistent improvement throughout lifelong learning.
Among declarative baselines, NeSyC achieves the strongest final performance, but remains substantially below $\ourmodel$.
Among procedural baselines, NeSyPr performs best, especially under $\mathrm{GC}$, but also remains below $\ourmodel$ across final and incremental evaluations.
These results suggest that Minecraft benefits from coupling declarative rule revision with procedural compilation, as its tasks require composing object relations, movement, and crafting actions over multiple steps.

\newpage
\begin{table*}[ht]
\caption{
Detailed performance in the PDDLGym Rearrangement domain across lifelong learning evaluation blocks.
These results correspond to Figure~\ref{fig:main:1} in the main paper (Section~\ref{sec:eval:main}).
}
\label{app:tab:main:pddlgym:rearrangement}
\begin{center}
\begin{sc}
\begin{subtable}[Average Performance at evaluation blocks 1--3]{
\begin{adjustbox}{width=0.98\linewidth}
\begin{tabular}{l ccc ccc ccc}
    \toprule
    PDDLGym-Rear. & \multicolumn{3}{c}{AP$^{(1)}$} & \multicolumn{3}{c}{AP$^{(2)}$} & \multicolumn{3}{c}{AP$^{(3)}$} \\
    \cmidrule(lr){1-1} \cmidrule(lr){2-4} \cmidrule(lr){5-7} \cmidrule(lr){8-10}
    Method & SR (\%) & GC (\%) & SPL & SR (\%) & GC (\%) & SPL & SR (\%) & GC (\%) & SPL  \\
    \midrule
    RAP
    & \mstd{9.1}{3.5} & \mstd{50.6}{5.4} & \mstd{0.09}{0.04}
    & \mstd{8.1}{5.2} & \mstd{48.7}{7.1} & \mstd{0.08}{0.05}
    & \mstd{10.4}{4.7} & \mstd{50.1}{6.4} & \mstd{0.10}{0.05}  
    \\
    \rowcolor{lightgray}
    ExpeL$^\star$
    & \mstd{59.8}{4.5} & \mstd{89.6}{2.3} & \mstd{0.60}{0.04}
    & \mstd{60.3}{3.6} & \mstd{87.6}{1.9} & \mstd{0.60}{0.04}
    & \mstd{56.7}{6.5} & \mstd{86.5}{3.0} & \mstd{0.56}{0.06}
    \\
    \rowcolor{lightgray}
    A-Mem$^\star$
    & \mstd{13.2}{6.5} & \mstd{56.1}{5.0} & \mstd{0.13}{0.07}
    & \mstd{10.6}{7.0} & \mstd{57.3}{19.6} & \mstd{0.10}{0.07}
    & \mstd{11.3}{9.5} & \mstd{66.2}{12.9} & \mstd{0.11}{0.09}
    \\
    \rowcolor{lightgray}
    NeSyC
    & \mstd{46.1}{25.2} & \mstd{46.1}{25.2} & \mstd{0.46}{0.25}
    & \mstd{46.1}{25.2} & \mstd{46.1}{25.2} & \mstd{0.46}{0.25}
    & \mstd{59.6}{25.2} & \mstd{59.6}{25.2} & \mstd{0.60}{0.25}
    \\
    BoT
    & \mstd{43.7}{8.5} & \mstd{76.9}{7.1} & \mstd{0.44}{0.09}
    & \mstd{44.8}{5.6} & \mstd{77.0}{7.0} & \mstd{0.45}{0.06}
    & \mstd{45.0}{9.1} & \mstd{75.2}{8.8} & \mstd{0.45}{0.09}  
    \\
    ReasonFlux
    & \mstd{25.9}{5.3} & \mstd{68.2}{3.5} & \mstd{0.26}{0.05}
    & \mstd{25.9}{5.3} & \mstd{68.2}{3.5} & \mstd{0.26}{0.05}
    & \mstd{25.9}{5.3} & \mstd{68.2}{3.5} & \mstd{0.26}{0.05}
    \\    
    NeSyPr
    & \mstd{19.6}{1.4} & \mstd{64.1}{2.6} & \mstd{0.19}{0.01}
    & \mstd{19.4}{1.8} & \mstd{63.0}{2.4} & \mstd{0.19}{0.02}
    & \mstd{19.5}{1.6} & \mstd{63.4}{2.1} & \mstd{0.19}{0.02}
    \\
    \rowcolor{lightgray}
    $\ourmodel$ (Ours)
    & \mstd{43.9}{4.3} & \mstd{74.5}{0.7} & \mstd{0.43}{0.05}
    & \mstd{53.0}{9.4} & \mstd{90.8}{2.4} & \mstd{0.53}{0.09}
    & \mstd{67.5}{4.6} & \mstd{94.2}{0.6} & \mstd{0.67}{0.05}
    \\
    \midrule
    Gideon (Oracle)
    & \mstd{50.0}{2.6} & \mstd{91.1}{0.9} & \mstd{0.50}{0.03}
    & \mstd{69.3}{0.4} & \mstd{94.9}{0.5} & \mstd{0.69}{0.00}
    & \mstd{77.0}{1.1} & \mstd{97.0}{0.3} & \mstd{0.77}{0.01}
    \\
    \bottomrule
\end{tabular}
\end{adjustbox}
}
\end{subtable}
\begin{subtable}[Average Performance at evaluation blocks 4--5 and Average Incremental Performance at block 5]{
\begin{adjustbox}{width=0.98\linewidth}
\begin{tabular}{l ccc ccc ccc}
    \toprule
    PDDLGym-Rear. & \multicolumn{3}{c}{AP$^{(4)}$} & \multicolumn{3}{c}{AP$^{(5)}$} & \multicolumn{3}{c}{AIP$^{(5)}$} \\
    \cmidrule(rl){1-1} \cmidrule(rl){2-4} \cmidrule(rl){5-7} \cmidrule(rl){8-10}
    Method & SR (\%) & GC (\%) & SPL & SR (\%) & GC (\%) & SPL & SR (\%) & GC (\%) & SPL  \\
    \midrule
    RAP
    & \mstd{8.8}{3.1} & \mstd{48.3}{5.0} & \mstd{0.09}{0.03}
    & \mstd{11.5}{4.6} & \mstd{51.8}{7.9} & \mstd{0.11}{0.05}
    & \mstd{9.6}{4.2} & \mstd{49.9}{6.1} & \mstd{0.09}{0.04}  
    \\
    \rowcolor{lightgray}
    ExpeL$^\star$
    & \mstd{59.2}{6.9} & \mstd{87.6}{1.9} & \mstd{0.59}{0.07}
    & \mstd{64.3}{6.3} & \mstd{89.7}{2.7} & \mstd{0.64}{0.06} 
    & \mstd{60.1}{5.4 } & \mstd{88.2}{2.0} & \mstd{0.60}{0.05}  
    \\
    \rowcolor{lightgray}
    A-Mem$^\star$
    & \mstd{18.2}{10.3} & \mstd{80.1}{5.1} & \mstd{0.18}{0.10}
    & \mstd{19.8}{12.3} & \mstd{67.9}{12.3} & \mstd{0.19}{0.12} 
    & \mstd{14.6}{8.4} & \mstd{65.5}{10.1} & \mstd{0.14}{0.08}  \\
    \rowcolor{lightgray}
    NeSyC
    & \mstd{76.4}{23.6} & \mstd{76.4}{23.6} & \mstd{0.76}{0.24}
    & \mstd{86.5}{17.8} & \mstd{86.5}{17.8} & \mstd{0.87}{0.18}
    & \mstd{63.0}{23.4} & \mstd{63.0}{23.4} & \mstd{0.63}{0.23}
    \\
    BoT
    & \mstd{45.7}{7.8} & \mstd{73.2}{7.1} & \mstd{0.46}{0.08}
    & \mstd{44.8}{5.9} & \mstd{73.5}{5.9} & \mstd{0.45}{0.06} 
    & \mstd{44.8}{7.3} & \mstd{75.1}{7.0} & \mstd{0.45}{0.07}  
    \\
    ReasonFlux
    & \mstd{25.9}{5.3} & \mstd{68.2}{3.5} & \mstd{0.26}{0.05}
    & \mstd{25.9}{5.3} & \mstd{68.2}{3.5} & \mstd{0.26}{0.05}
    & \mstd{25.9}{5.3} & \mstd{68.2}{3.5} & \mstd{0.26}{0.05}
    \\
    NeSyPr
    & \mstd{20.0}{1.4} & \mstd{63.8}{2.4} & \mstd{0.20}{0.01}
    & \mstd{20.1}{1.3} & \mstd{64.2}{2.4} & \mstd{0.20}{0.01}
    & \mstd{19.7}{1.5} & \mstd{63.7}{2.4} & \mstd{0.20}{0.01}
    \\
    \rowcolor{lightgray}
    $\ourmodel$ (Ours)
    & \mstd{79.0}{3.0} & \mstd{95.4}{1.1} & \mstd{0.79}{0.03}
    & \mstd{97.5}{1.5} & \mstd{99.4}{0.4} & \mstd{0.98}{0.01}
    & \mstd{68.2}{4.5} & \mstd{90.9}{1.0} & \mstd{0.68}{0.05}
    \\
    \midrule
    Gideon (Oracle)
    & \mstd{89.6}{0.4} & \mstd{98.0}{0.1} & \mstd{0.90}{0.00}
    & \mstd{100.0}{0.0} & \mstd{100.0}{0.0} & \mstd{1.00}{0.00}
    & \mstd{77.2}{0.9} & \mstd{96.2}{0.3} & \mstd{0.77}{0.01}
    \\
    \bottomrule
\end{tabular}
\end{adjustbox}
}
\end{subtable}
\end{sc}
\end{center}
\footnotesize $^\star$ Uses a larger 1.7B base LM
\end{table*}

\paragraph{Rearrangement.}
Table~\ref{app:tab:main:pddlgym:rearrangement} reports detailed PDDLGym Rearrangement results across evaluation blocks, complementing the main results in Figure~\ref{fig:main:1}.
This experiment examines whether each method continues to improve throughout lifelong learning in an object-rearrangement domain.
Across evaluation blocks, $\ourmodel$ steadily improves and becomes the strongest non-oracle method after the early stage.
Compared with experience retrieval, declarative memory, and procedural memory baselines, $\ourmodel$ achieves higher final and incremental performance, showing that coupling declarative rule revision with procedural adapter compilation is consistently effective in this domain.
The remaining gap to Gideon indicates that complete environment knowledge still provides an upper bound, while $\ourmodel$ narrows this gap without oracle access to such knowledge.

Under $\mathrm{SR}$, $\ourmodel$ reaches $97.5\%$ at $\mathrm{AP}^{(5)}$ and $68.2\%$ at $\mathrm{AIP}^{(5)}$, indicating strong final performance with consistent improvement throughout lifelong learning.
Among declarative baselines, ExpeL performs competitively in the early blocks, while NeSyC achieves strong final performance but remains below $\ourmodel$ in both final and incremental evaluations.
Among procedural baselines, BoT gives the strongest performance in this domain, but it also remains substantially below $\ourmodel$.
These results indicate that Rearrangement benefits from accumulating explicit symbolic constraints and compiling them into executable procedures, since the domain requires placing objects into target configurations while satisfying spatial and sequential dependencies.

\newpage
\begin{table*}[t]
\caption{
Detailed ablation results for the components of $\ourmodel$.
These results correspond to Table~\ref{tab:abl} in the main paper (Section~\ref{sec:eval:abl}).
}
\begin{center}
\begin{sc}
\begin{adjustbox}{width=0.99\linewidth}
\begin{tabular}{l ccc ccc ccc}
    \toprule
    VirtualHome & \multicolumn{3}{c}{Seen AP$^{(10)}$} & \multicolumn{3}{c}{Seen AIP$^{(10)}$} & \multicolumn{3}{c}{Unseen AP} \\
    \cmidrule(lr){1-1} \cmidrule(lr){2-4} \cmidrule(lr){5-7} \cmidrule(lr){8-10}
    Method & SR (\%) & GC (\%) & SPL & SR (\%) & GC (\%) & SPL & SR (\%) & GC (\%) & SPL  \\
    \midrule
    $\ourmodel$ (Full)
    & \mstd{81.5}{1.0} & \mstd{85.2}{1.5} & \mstd{0.81}{0.01}
    & \mstd{71.8}{0.9} & \mstd{75.1}{0.8} & \mstd{0.72}{0.01}
    & \mstd{75.1}{1.2} & \mstd{80.4}{1.1} & \mstd{0.75}{0.01}  \\
     \ w/o. \textnormal{process (\romannumeral 1)}
    & \mstd{67.6}{2.3} & \mstd{71.5}{2.6} & \mstd{0.67}{0.02}
    & \mstd{58.7}{2.2} & \mstd{62.0}{2.3} & \mstd{0.59}{0.02}
    & \mstd{46.7}{7.1} & \mstd{53.0}{5.0} & \mstd{0.47}{0.07}  \\
    \ w/o. \textnormal{process (\romannumeral 2)}
    & \mstd{54.8}{11.3} & \mstd{55.4}{11.3} & \mstd{0.55}{0.11}
    & \mstd{45.6}{8.3} & \mstd{46.1}{8.3} & \mstd{0.46}{0.08}
    & \mstd{54.3}{12.5} & \mstd{55.4}{13.5} & \mstd{0.54}{0.12}  \\
    \ w. stream variation
    & \mstd{80.2}{2.4} & \mstd{84.4}{2.2} & \mstd{0.80}{0.02}
    & \mstd{74.5}{2.4} & \mstd{78.5}{2.6} & \mstd{0.74}{0.02}
    & \mstd{73.1}{2.3} & \mstd{78.9}{1.6} & \mstd{0.73}{0.02}  \\
    \bottomrule
\end{tabular}
\end{adjustbox}
\end{sc}
\end{center}
\label{app:tab:abl}
\end{table*}

\paragraph{Ablation on components of $\ourmodel$.}
Table~\ref{app:tab:abl} reports the detailed ablation results for the components of $\ourmodel$ on VirtualHome, complementing the results in Table~\ref{tab:abl}.
For this Appendix analysis, we use $K=10$ evaluation blocks when computing $\mathrm{Seen}$ $\mathrm{AP}^{(K)}$ and $\mathrm{Seen}$ $\mathrm{AIP}^{(K)}$ to provide a more detailed view of the lifelong learning process.
In this table, process~(\romannumeral 1) denotes Neurosymbolic Generalization and process~(\romannumeral 2) denotes Neurosymbolic Proceduralization.
Compared with the two ablated variants, the full $\ourmodel$ achieves stronger performance across $\mathrm{Seen}$ $\mathrm{AP}^{(10)}$, $\mathrm{Seen}$ $\mathrm{AIP}^{(10)}$, and $\mathrm{Unseen}$ $\mathrm{AP}$.
Removing process~(\romannumeral 1) mainly reduces generalization to $\mathrm{Unseen}$ tasks, where $\mathrm{SR}$ drops from $75.1\%$ to $46.7\%$.
This supports the role of Neurosymbolic Generalization in forming declarative rules that transfer beyond the $\mathrm{Seen}$ task stream.
Removing process~(\romannumeral 2) produces a larger drop on $\mathrm{Seen}$ performance, with $\mathrm{SR}$ decreasing from $81.5\%$ to $54.8\%$ on $\mathrm{Seen}$ $\mathrm{AP}^{(10)}$ and from $71.8\%$ to $45.6\%$ on $\mathrm{Seen}$ $\mathrm{AIP}^{(10)}$.
This indicates that Neurosymbolic Proceduralization is important for compiling rule-derived procedures into the adapter set.
The stream variation setting remains close to $\ourmodel$ (Full) and does not show consistent degradation, suggesting that $\ourmodel$ is not strongly affected by changes in task order.

\begin{table*}[ht]
\caption{
Detailed results for variation in the base LM used in $\ourmodel$.
These results correspond to Table~\ref{tab:lm} in the main paper (Section~\ref{sec:eval:abl}).
}
\begin{center}
\begin{sc}
\begin{adjustbox}{width=0.99\linewidth}
\begin{tabular}{l ccc ccc ccc}
    \toprule
    VirtualHome & \multicolumn{3}{c}{Seen AP$^{(10)}$} & \multicolumn{3}{c}{Seen AIP$^{(10)}$} & \multicolumn{3}{c}{Unseen AP} \\
    \cmidrule(lr){1-1} \cmidrule(lr){2-4} \cmidrule(lr){5-7} \cmidrule(lr){8-10}
    Base LM & SR (\%) & GC (\%) & SPL & SR (\%) & GC (\%) & SPL & SR (\%) & GC (\%) & SPL  \\
    \midrule
    Qwen3-0.6B
    & \mstd{81.5}{1.0} & \mstd{85.2}{1.5} & \mstd{0.81}{0.01}
    & \mstd{71.8}{0.9} & \mstd{75.1}{0.8} & \mstd{0.72}{0.01}
    & \mstd{75.1}{1.2} & \mstd{80.4}{1.1} & \mstd{0.75}{0.01}  \\
    Qwen3.5-0.8B
    & \mstd{84.9}{1.9} & \mstd{88.9}{1.6} & \mstd{0.85}{0.02}
    & \mstd{78.3}{1.5} & \mstd{82.7}{1.5} & \mstd{0.78}{0.01}
    & \mstd{83.0}{1.8} & \mstd{88.1}{2.8} & \mstd{0.83}{0.03}  \\
    Llama3.2-1B
    & \mstd{82.5}{0.4} & \mstd{86.6}{0.8} & \mstd{0.82}{0.01}
    & \mstd{78.3}{0.9} & \mstd{82.1}{0.7} & \mstd{0.78}{0.01}
    & \mstd{81.3}{1.1} & \mstd{86.4}{0.8} & \mstd{0.81}{0.01}  \\
    Llama3.2-3B
    & \mstd{85.4}{1.3} & \mstd{88.9}{1.2} & \mstd{0.85}{0.01}
    & \mstd{79.6}{2.4} & \mstd{83.3}{2.4} & \mstd{0.80}{0.02}
    & \mstd{83.2}{1.5} & \mstd{87.8}{1.6} & \mstd{0.83}{0.02}  \\
    \bottomrule
\end{tabular}
\end{adjustbox}
\end{sc}
\end{center}
\label{app:tab:lm}
\end{table*}

\paragraph{Variation in base LM for $\ourmodel$.}
Table~\ref{app:tab:lm} reports the detailed results for varying the base LM used in $\ourmodel$ on VirtualHome, complementing the results in Table~\ref{tab:lm}.
We use the same setting, partitioning the lifelong learning stream into $K=10$ evaluation blocks when computing $\mathrm{Seen}$ $\mathrm{AP}^{(K)}$ and $\mathrm{Seen}$ $\mathrm{AIP}^{(K)}$, to provide a more detailed view of the lifelong learning process.
Qwen3-0.6B is used as the default base LM and achieves $81.5\%~\mathrm{SR}$ on $\mathrm{Seen}$ $\mathrm{AP}^{(10)}$, $71.8\%~\mathrm{SR}$ on $\mathrm{Seen}$ $\mathrm{AIP}^{(10)}$, and $75.1\%~\mathrm{SR}$ on $\mathrm{Unseen}$ $\mathrm{AP}$.
Replacing the default LM with Qwen3.5-0.8B, Llama3.2-1B, or Llama3.2-3B improves $\mathrm{SR}$ across $\mathrm{Seen}$ $\mathrm{AP}^{(10)}$, $\mathrm{Seen}$ $\mathrm{AIP}^{(10)}$, and $\mathrm{Unseen}$ $\mathrm{AP}$.
The improvement is relatively small on $\mathrm{Seen}$ $\mathrm{AP}^{(10)}$, ranging from $1.0\%$ to $3.9\%$, and larger on $\mathrm{Seen}$ $\mathrm{AIP}^{(10)}$ and $\mathrm{Unseen}$ $\mathrm{AP}$, where the gains range from $6.5\%$ to $7.8\%$ and from $6.2\%$ to $8.1\%$, respectively.
The same trend is observed for $\mathrm{GC}$ and $\mathrm{SPL}$.
The newer or larger base LMs generally yield higher $\mathrm{Seen}$ $\mathrm{AIP}^{(10)}$, indicating that $\ourmodel$ reaches effective behavior earlier throughout lifelong learning when supported by stronger LM priors.
Among the tested base LMs, Llama3.2-3B has the largest parameter count and obtains the highest $\mathrm{SR}$ across $\mathrm{Seen}$ $\mathrm{AP}^{(10)}$, $\mathrm{Seen}$ $\mathrm{AIP}^{(10)}$, and $\mathrm{Unseen}$ $\mathrm{AP}$.

\newpage
\begin{table*}[t]
\caption{
Analysis of scalability grouped by final procedural adapter set size for $\ourmodel$
}
\begin{center}
\begin{sc}
\begin{adjustbox}{width=0.99\linewidth}
\begin{tabular}{ll ccc ccc ccc}
    \toprule
    \multicolumn{2}{l}{VirtualHome}  & \multicolumn{3}{c}{Seen AP$^{(10)}$} & \multicolumn{3}{c}{Seen AIP$^{(10)}$} & \multicolumn{3}{c}{Unseen AP} \\
    \cmidrule(lr){1-2} \cmidrule(lr){3-5} \cmidrule(lr){6-8} \cmidrule(lr){9-11}
    \# Adapters & Latency $(s)$ & SR (\%) & GC (\%) & SPL & SR (\%) & GC (\%) & SPL & SR (\%) & GC (\%) & SPL  \\
    \midrule
    \mstd{15.3}{2.5} & \mstd{0.36}{0.02}
    & \mstd{78.6}{2.7} & \mstd{82.5}{2.5} & \mstd{0.78}{0.03}
    & \mstd{69.9}{4.9} & \mstd{73.1}{4.7} & \mstd{0.70}{0.05}
    & \mstd{72.5}{4.4} & \mstd{79.0}{3.4} & \mstd{0.72}{0.05}  \\
    \mstd{24.5}{2.9} & \mstd{0.37}{0.03}
    & \mstd{78.8}{2.4} & \mstd{82.8}{1.9} & \mstd{0.79}{0.02}
    & \mstd{69.9}{3.6} & \mstd{73.5}{3.6} & \mstd{0.70}{0.04}
    & \mstd{74.2}{2.8} & \mstd{80.6}{2.7} & \mstd{0.74}{0.03}  \\
    \mstd{34.8}{2.0} & \mstd{0.38}{0.09}
    & \mstd{80.6}{0.8} & \mstd{84.0}{0.9} & \mstd{0.80}{0.01}
    & \mstd{71.9}{0.1} & \mstd{75.0}{0.3} & \mstd{0.71}{0.00}
    & \mstd{75.7}{1.5} & \mstd{81.1}{1.6} & \mstd{0.74}{0.01}  \\
    \mstd{58.3}{3.5} & \mstd{0.39}{0.02}
    & \mstd{82.2}{1.4} & \mstd{87.1}{1.7} & \mstd{0.82}{0.01}
    & \mstd{72.9}{3.9} & \mstd{77.1}{3.9} & \mstd{0.73}{0.04}
    & \mstd{73.1}{5.4} & \mstd{79.7}{6.0} & \mstd{0.73}{0.05}  \\
    \mstd{72.0}{0.0} & \mstd{0.44}{0.03}
    & \mstd{83.4}{0.7} & \mstd{87.3}{0.6} & \mstd{0.83}{0.01}
    & \mstd{71.4}{4.8} & \mstd{75.1}{4.6} & \mstd{0.71}{0.05}
    & \mstd{75.7}{0.4} & \mstd{81.6}{0.8} & \mstd{0.76}{0.00}  \\
    \mstd{90.8}{1.2} & \mstd{0.46}{0.06}
    & \mstd{81.4}{1.0} & \mstd{85.9}{0.7} & \mstd{0.81}{0.01}
    & \mstd{70.0}{2.5} & \mstd{73.8}{2.5} & \mstd{0.70}{0.03}
    & \mstd{76.8}{5.6} & \mstd{82.5}{5.7} & \mstd{0.77}{0.06}  \\
    \mstd{140.3}{4.5} & \mstd{0.50}{0.03}
    & \mstd{81.7}{0.5} & \mstd{85.7}{0.5} & \mstd{0.82}{0.01}
    & \mstd{66.8}{5.3} & \mstd{70.3}{5.1} & \mstd{0.67}{0.05}
    & \mstd{73.5}{2.0} & \mstd{79.7}{1.8} & \mstd{0.73}{0.02}  \\
    \mstd{168.7}{6.6} & \mstd{0.56}{0.04}
    & \mstd{82.4}{0.9} & \mstd{87.0}{0.8} & \mstd{0.82}{0.01}
    & \mstd{67.5}{2.7} & \mstd{71.4}{2.8} & \mstd{0.67}{0.03}
    & \mstd{74.7}{1.5} & \mstd{83.0}{1.2} & \mstd{0.75}{0.02}  \\
    \bottomrule
\end{tabular}
\end{adjustbox}
\end{sc}
\end{center}
\label{app:tab:sca}
\end{table*}

\paragraph{Scalability with final adapter set size.}
Table~\ref{app:tab:sca} reports the scalability analysis of $\ourmodel$ grouped by the final procedural adapter set size on VirtualHome.
We use the same $K=10$ setting when computing $\mathrm{Seen}$ $\mathrm{AP}^{(K)}$ and $\mathrm{Seen}$ $\mathrm{AIP}^{(K)}$ to provide a more detailed view of the lifelong learning process.
Each row aggregates runs with similar final adapter set sizes after incremental adapter expansion.
When the final adapter set is small, with an average size of $15.3$, $\ourmodel$ achieves $78.6\%~\mathrm{SR}$ on $\mathrm{Seen}$ $\mathrm{AP}^{(10)}$, $69.9\%~\mathrm{SR}$ on $\mathrm{Seen}$ $\mathrm{AIP}^{(10)}$, and $72.5\%~\mathrm{SR}$ on $\mathrm{Unseen}$ $\mathrm{AP}$.
As the final adapter set becomes moderately larger, performance improves on $\mathrm{Seen}$ $\mathrm{AP}^{(10)}$ and remains comparable on $\mathrm{Unseen}$ $\mathrm{AP}$.
For example, with an average final adapter set size of $72.0$, $\ourmodel$ achieves $83.4\%~\mathrm{SR}$ on $\mathrm{Seen}$ $\mathrm{AP}^{(10)}$, $71.4\%~\mathrm{SR}$ on $\mathrm{Seen}$ $\mathrm{AIP}^{(10)}$, and $75.7\%~\mathrm{SR}$ on $\mathrm{Unseen}$ $\mathrm{AP}$.
At the largest average adapter set size of $168.7$, $\ourmodel$ maintains $82.4\%~\mathrm{SR}$ on $\mathrm{Seen}$ $\mathrm{AP}^{(10)}$ and $74.7\%~\mathrm{SR}$ on $\mathrm{Unseen}$ $\mathrm{AP}$, although $\mathrm{Seen}$ $\mathrm{AIP}^{(10)}$ does not further improve.
The latency increases from $0.36$~s to $0.56$~s across the reported range.
These results indicate that an overly small final adapter set can limit the effectiveness of knowledge compilation, while moderate and larger adapter sets preserve strong final performance with only a slight increase in latency.

\begin{table*}[ht]
\caption{Analysis of hyperparameter sensitivity to routing $\mathrm{TopK}$ and the coverage threshold $\tau$ for $z_k$ in $\ourmodel$}
\begin{center}
\begin{sc}
\begin{adjustbox}{width=0.99\linewidth}
\begin{tabular}{l ccc ccc ccc}
    \toprule
    VirtualHome & \multicolumn{3}{c}{Seen AP$^{(10)}$} & \multicolumn{3}{c}{Seen AIP$^{(10)}$} & \multicolumn{3}{c}{Unseen AP}  \\
    \cmidrule(rl){1-1} \cmidrule(rl){2-4} \cmidrule(rl){5-7} \cmidrule(rl){8-10}
    Setting & SR (\%) & GC (\%) & SPL & SR (\%) & GC (\%) & SPL & SR (\%) & GC (\%) & SPL  \\
    \midrule
    $\mathrm{Top1}$
    & \mstd{80.5}{0.3} & \mstd{83.9}{0.3} & \mstd{0.80}{0.00} 
    & \mstd{73.8}{1.0} & \mstd{76.3}{1.3} & \mstd{0.73}{0.01} 
    & \mstd{76.3}{0.9} & \mstd{82.8}{1.7} & \mstd{0.76}{0.01}  \\
    $\mathrm{Top2}$
    & \mstd{81.5}{1.0} & \mstd{85.2}{1.5} & \mstd{0.81}{0.01}
    & \mstd{71.8}{0.9} & \mstd{75.1}{0.8} & \mstd{0.72}{0.01}
    & \mstd{75.1}{1.2} & \mstd{80.4}{1.1} & \mstd{0.75}{0.01}  \\
    $\mathrm{Top3}$
    & \mstd{80.8}{0.9} & \mstd{84.1}{0.4} & \mstd{0.80}{0.01}
    & \mstd{72.1}{3.6} & \mstd{74.6}{3.4} & \mstd{0.71}{0.04}
    & \mstd{75.5}{1.9} & \mstd{82.4}{1.6} & \mstd{0.75}{0.02}  \\
    $\mathrm{Top4}$
    & \mstd{81.7}{0.5} & \mstd{84.8}{0.9} & \mstd{0.81}{0.01}
    & \mstd{74.6}{2.5} & \mstd{76.8}{2.3} & \mstd{0.74}{0.02}
    & \mstd{76.4}{2.4} & \mstd{82.8}{2.5} & \mstd{0.76}{0.03}  \\
    $\mathrm{Top5}$
    & \mstd{79.4}{0.8} & \mstd{82.9}{0.6} & \mstd{0.79}{0.01}
    & \mstd{71.9}{1.0} & \mstd{74.1}{0.9} & \mstd{0.71}{0.01}
    & \mstd{74.2}{1.6} & \mstd{81.3}{1.9} & \mstd{0.74}{0.01}  \\
    $\mathrm{Top6}$
    & \mstd{80.3}{1.2} & \mstd{83.8}{1.2} & \mstd{0.80}{0.01}
    & \mstd{73.3}{4.3} & \mstd{75.7}{4.1} & \mstd{0.72}{0.04}
    & \mstd{75.8}{0.3} & \mstd{82.9}{0.3} & \mstd{0.75}{0.00}  \\
    All
    & \mstd{79.0}{1.5} & \mstd{82.2}{1.6} & \mstd{0.79}{0.02}
    & \mstd{73.3}{1.0} & \mstd{75.8}{1.1} & \mstd{0.72}{0.01}
    & \mstd{75.1}{1.3} & \mstd{82.2}{0.6} & \mstd{0.75}{0.01}  \\
    \midrule
    $\tau=0.1$
    & \mstd{80.7}{1.4} & \mstd{84.1}{1.1} & \mstd{0.80}{0.01} & \mstd{71.9}{2.4} & \mstd{75.2}{2.2} & \mstd{0.72}{0.02} & \mstd{75.2}{2.4} & \mstd{81.6}{1.3} & \mstd{0.75}{0.02}  \\
    $\tau=0.2$
    & \mstd{79.5}{2.1} & \mstd{83.3}{1.9} & \mstd{0.79}{0.02} & \mstd{71.7}{3.7} & \mstd{75.1}{3.6} & \mstd{0.71}{0.04} & \mstd{74.6}{1.3} & \mstd{80.2}{1.3} & \mstd{0.74}{0.01}  \\
    $\tau=0.3$
    & \mstd{76.7}{2.1} & \mstd{81.7}{2.3} & \mstd{0.77}{0.03} & \mstd{69.5}{2.6} & \mstd{73.2}{2.1} & \mstd{0.69}{0.03} & \mstd{72.0}{4.3} & \mstd{79.1}{1.7} & \mstd{0.72}{0.04}  \\
    $\tau=0.4$
    & \mstd{80.5}{0.7} & \mstd{84.2}{0.2} & \mstd{0.80}{0.01} & \mstd{73.6}{4.4} & \mstd{77.0}{4.3} & \mstd{0.74}{0.04} & \mstd{74.9}{1.1} & \mstd{81.5}{1.1} & \mstd{0.75}{0.01}  \\
    $\tau=0.5$
    & \mstd{81.2}{1.0} & \mstd{84.7}{1.0} & \mstd{0.81}{0.01} & \mstd{72.9}{4.9} & \mstd{76.3}{4.8} & \mstd{0.70}{0.05} & \mstd{77.3}{1.3} & \mstd{83.1}{1.4} & \mstd{0.77}{0.01}  \\
    $\tau=0.6$
    & \mstd{80.9}{3.0} & \mstd{84.7}{2.9} & \mstd{0.80}{0.03} & \mstd{71.8}{4.3} & \mstd{74.8}{4.1} & \mstd{0.72}{0.04} & \mstd{76.6}{4.4} & \mstd{83.1}{4.3} & \mstd{0.76}{0.05}  \\
    $\tau=0.7$
    & \mstd{80.8}{1.6} & \mstd{84.7}{1.0} & \mstd{0.80}{0.02} & \mstd{74.9}{6.0} & \mstd{77.8}{5.9} & \mstd{0.75}{0.06} & \mstd{75.9}{0.3} & \mstd{82.3}{0.5} & \mstd{0.76}{0.00}  \\
    $\tau=0.8$
    & \mstd{80.6}{3.2} & \mstd{84.6}{2.9} & \mstd{0.80}{0.03} & \mstd{70.1}{4.2} & \mstd{73.2}{4.1} & \mstd{0.70}{0.04} & \mstd{74.6}{6.1} & \mstd{80.7}{3.9} & \mstd{0.74}{0.06}  \\
    $\tau=0.9$
    & \mstd{79.4}{3.1} & \mstd{83.3}{3.3} & \mstd{0.79}{0.03} & \mstd{70.1}{3.3} & \mstd{73.4}{3.3} & \mstd{0.70}{0.03} & \mstd{74.3}{3.0} & \mstd{80.6}{2.7} & \mstd{0.74}{0.03}  \\
    $\tau=1.0$
    & \mstd{76.1}{1.6} & \mstd{79.4}{1.5} & \mstd{0.76}{0.02} & \mstd{67.3}{6.2} & \mstd{70.1}{6.3} & \mstd{0.67}{0.06} & \mstd{70.3}{4.3} & \mstd{76.6}{4.5} & \mstd{0.70}{0.04}  \\
    $\tau=1.5$
    & \mstd{75.2}{2.2} & \mstd{79.2}{1.9} & \mstd{0.75}{0.03} & \mstd{65.5}{2.1} & \mstd{68.9}{2.1} & \mstd{0.65}{0.02} & \mstd{70.3}{3.4} & \mstd{76.4}{2.9} & \mstd{0.70}{0.04}  \\
    $\tau=2.0$
    & \mstd{73.7}{2.8} & \mstd{77.3}{2.7} & \mstd{0.73}{0.03} & \mstd{66.9}{2.0} & \mstd{70.0}{1.6} & \mstd{0.67}{0.02} & \mstd{69.1}{1.3} & \mstd{75.5}{0.8} & \mstd{0.68}{0.01}  \\
    $\tau=3.0$
    & \mstd{74.4}{2.9} & \mstd{79.0}{2.7} & \mstd{0.74}{0.03} & \mstd{65.8}{5.1} & \mstd{69.7}{5.1} & \mstd{0.66}{0.05} & \mstd{67.7}{4.3} & \mstd{74.3}{3.8} & \mstd{0.67}{0.04}  \\
    $\tau=5.0$
    & \mstd{72.8}{2.3} & \mstd{77.6}{2.0} & \mstd{0.73}{0.02} & \mstd{65.5}{0.8} & \mstd{69.0}{0.8} & \mstd{0.65}{0.01} & \mstd{64.6}{2.1} & \mstd{71.9}{1.2} & \mstd{0.64}{0.02}  \\
    \bottomrule
\end{tabular}
\end{adjustbox}
\end{sc}
\end{center}
\label{app:tab:hyp}
\end{table*}

\paragraph{Hyperparameter sensitivity.}
Table~\ref{app:tab:hyp} reports the hyperparameter sensitivity of $\ourmodel$ on VirtualHome to the routing $\mathrm{TopK}$ setting and the coverage threshold $\tau$ applied to the normalized descriptor score $z_k$ in Eq.~\eqref{eq:desc}.
We use the same $K=10$ setting for $\mathrm{Seen}$ $\mathrm{AP}^{(K)}$ and $\mathrm{Seen}$ $\mathrm{AIP}^{(K)}$ to show the lifelong learning process in detail.
For $\mathrm{TopK}$ routing, performance remains largely stable as the number of selected adapters varies from $1$ to $6$ across $\mathrm{Seen}$ $\mathrm{AP}^{(10)}$, $\mathrm{Seen}$ $\mathrm{AIP}^{(10)}$, and $\mathrm{Unseen}$ $\mathrm{AP}$.
The All setting denotes softmax routing over all adapters without $\mathrm{TopK}$ selection, and does not improve overall performance compared with $\mathrm{TopK}$ routing.
For the coverage threshold, $\ourmodel$ maintains comparable performance when $\tau$ is below $1.0$.
When $\tau$ reaches $1.0$ or becomes larger, performance decreases more clearly, with lower $\mathrm{SR}$, $\mathrm{GC}$, and $\mathrm{SPL}$ across $\mathrm{Seen}$ $\mathrm{AP}^{(10)}$, $\mathrm{Seen}$ $\mathrm{AIP}^{(10)}$, and $\mathrm{Unseen}$ $\mathrm{AP}$.
This is because a higher $\tau$ makes adapter expansion more selective, causing proceduralization to occur more sparsely throughout lifelong learning.

\begin{table*}[ht]
\caption{
Analysis of robustness to noisy and malformed inputs on the VirtualHome unseen set
}
\begin{center}
\begin{sc}
\begin{adjustbox}{width=0.99\linewidth}
\begin{tabular}{l c ccc ccc ccc}
    \toprule
    VirtualHome & & \multicolumn{3}{c}{Unseen AP} & \multicolumn{3}{c}{Noisy AP} & \multicolumn{3}{c}{Malformed AP} \\
    \cmidrule(lr){1-2} \cmidrule(lr){3-5} \cmidrule(lr){6-8} \cmidrule(lr){9-11}
    Method & Timeout ($s$) & SR (\%) & GC (\%) & SPL & SR (\%) & GC (\%) & SPL & SR (\%) & GC (\%) & SPL  \\
    \midrule
    RAP$^\star$
    & 10
    & \mstd{78.5}{1.5} & \mstd{84.3}{1.6} & \mstd{0.78}{0.02}
    & \mstd{76.6}{3.0} & \mstd{80.8}{3.0} & \mstd{0.76}{0.03}
    & \mstd{79.0}{3.1} & \mstd{84.9}{1.1} & \mstd{0.79}{0.02}  \\
    NeSyC
    & 10
    & \mstd{61.0}{18.6} & \mstd{62.9}{16.9} & \mstd{0.61}{0.19}
    & \mstd{61.0}{18.6} & \mstd{62.9}{16.9} & \mstd{0.61}{0.19}
    & \mstd{5.8}{4.8} & \mstd{6.0}{5.0} & \mstd{0.06}{0.05}  \\
    $\ourmodel$ (Ours)
    & 10
    & \mstd{75.1}{1.2} & \mstd{80.4}{1.1} & \mstd{0.75}{0.01}
    & \mstd{72.3}{1.3} & \mstd{77.4}{3.2} & \mstd{0.72}{0.01}
    & \mstd{76.2}{2.2} & \mstd{83.0}{1.2} & \mstd{0.76}{0.02}  \\
    \bottomrule
\end{tabular}
\end{adjustbox}
\end{sc}
\end{center}
\footnotesize $^\star$ Uses GPT-5.4-mini as the base LM.
\label{app:tab:input}
\end{table*}

\paragraph{Robustness to noisy and malformed inputs.}
Table~\ref{app:tab:input} reports robustness to input perturbations on the VirtualHome unseen set.
$\mathrm{Unseen}$ $\mathrm{AP}$ uses the original unseen inputs.
$\mathrm{Noisy}$ $\mathrm{AP}$ adds task-irrelevant objects to the input, while $\mathrm{Malformed}$ $\mathrm{AP}$ introduces syntactic or formatting errors while preserving task-relevant semantic information.
RAP$^\star$ uses GPT-5.4-mini and serves as a strong LM reference in this analysis.
For methods such as NeSyC, which rely on symbolic tools to compute the final output plan, task-irrelevant objects have limited effect because they do not change the task-relevant symbolic state.
However, malformed inputs can disrupt symbolic parsing and planning, preventing the method from computing a valid plan within the timeout even when the required semantic information is preserved.
In contrast, $\ourmodel$ remains robust under malformed inputs, achieving $76.2\%~\mathrm{SR}$ compared with $75.1\%~\mathrm{SR}$ on the original unseen inputs.
These results indicate that $\ourmodel$ is less sensitive to malformed input structure than methods that depend on final symbolic plan computation.

\begin{figure*}[ht]
\begin{center}
\includegraphics[width=0.99\linewidth]{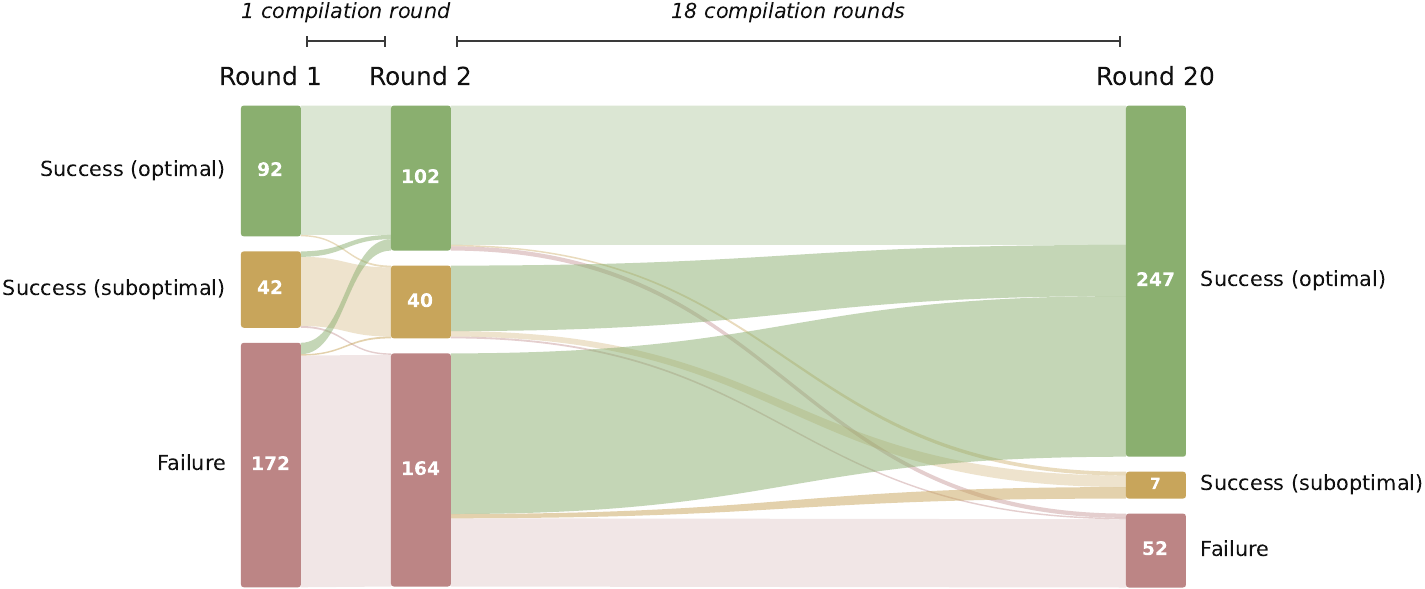}
\end{center}
\caption{
Learning stability of incremental adapter compilation.
Matched task IDs are tracked across compilation rounds and categorized as optimal success, suboptimal success, or failure, showing how successful tasks are retained and how failed or suboptimal tasks improve over time.
}
\label{app:fig:recovery_1}
\end{figure*}

{
\setlength{\subfigcapskip}{4pt}
\begin{figure*}[t]
\centering
\subfigure[Adapter usage counts during $\mathrm{Seen}$ evaluation]{
    \begin{minipage}{0.985\linewidth}
    \centering
    \includegraphics[width=\linewidth]{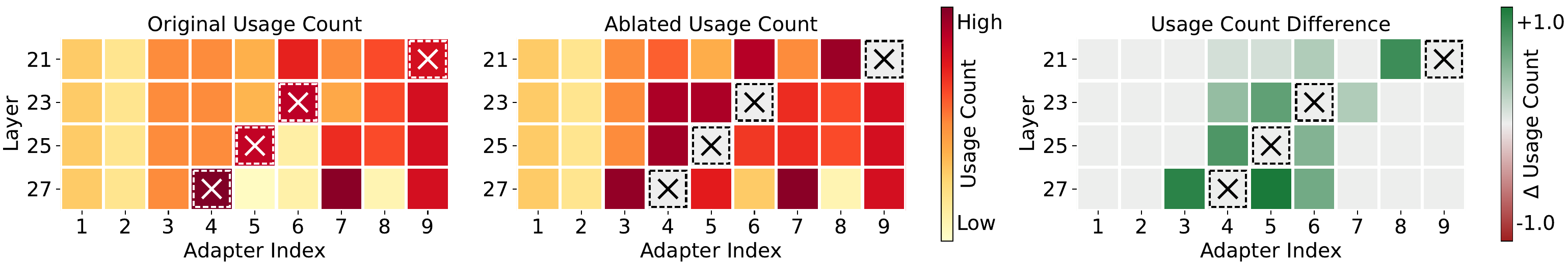}
    {\footnotesize
    Original $(\mathrm{SR}, \mathrm{GC}, \mathrm{SPL})=(81.7, 84.8, 0.81)$
    \quad
    Ablated $(\mathrm{SR}, \mathrm{GC}, \mathrm{SPL})=(80.7, 84.0, 0.80)$
    }
    \end{minipage}
}
\subfigure[Adapter usage counts during $\mathrm{Unseen}$ evaluation]{
    \begin{minipage}{0.985\linewidth}
    \centering
    \includegraphics[width=\linewidth]{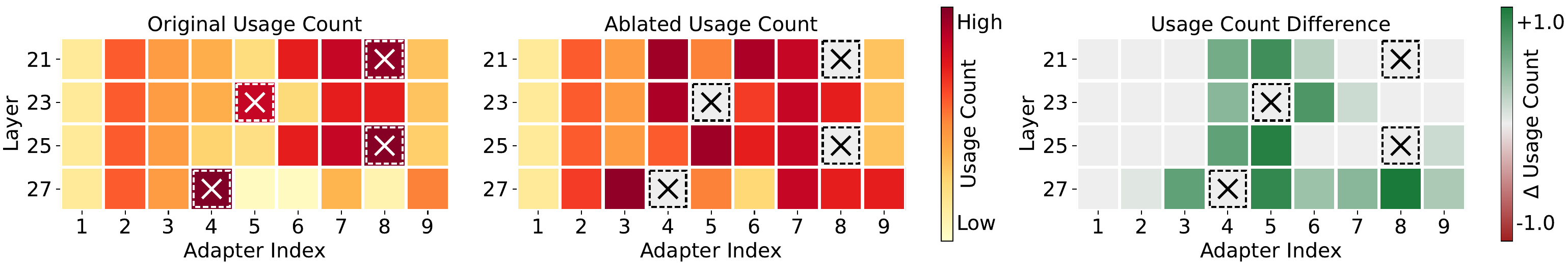}
    {\footnotesize
    Original $(\mathrm{SR}, \mathrm{GC}, \mathrm{SPL})=(77.2, 82.7, 0.77)$
    \quad
    Ablated $(\mathrm{SR}, \mathrm{GC}, \mathrm{SPL})=(75.4, 81.6, 0.74)$
    }
    \end{minipage}
}
\caption{
Inference stability of incremental adapter compilation.
After lifelong learning, the most frequently used adapter at each layer is removed.
The Original heatmap shows adapter usage counts before removal, the Ablated heatmap shows adapter usage counts after removal, and the Difference heatmap shows the resulting change in usage counts.
}
\label{app:fig:recovery_2}
\end{figure*}

\paragraph{Stability of incremental adapter compilation.}
Figure~\ref{app:fig:recovery_1} and Figure~\ref{app:fig:recovery_2} analyze the stability of incremental adapter compilation from learning and inference perspectives.

Figure~\ref{app:fig:recovery_1} tracks matched task IDs across compilation rounds to examine how task outcomes change during lifelong learning.
We classify a successful task as an optimal success when its executed plan length matches the expert plan length, and as a suboptimal success when it succeeds with a longer plan.
Most successful tasks remain successful as compilation proceeds, with only a $2.2\%$ forgetting rate from Round~1 to Round~20, measured as the fraction of tasks that are successful at Round~1 but fail at Round~20.
At the same time, many failed tasks are converted into successful tasks, showing that newly compiled adapters improve behavior throughout lifelong learning.
The figure also shows that some suboptimal successes become optimal successes in later rounds.
This indicates that incremental adapter compilation can improve previously learned behavior even though earlier compiled procedures are not directly edited.

Figure~\ref{app:fig:recovery_2} examines inference stability after lifelong learning by removing the most frequently used adapter at each layer.
After removal, adapter usage is redistributed to the remaining adapters, indicating that the adapter set can partially compensate for the removed adapters.
This intervention reduces $\mathrm{SR}$ by only $1.0\%$ on $\mathrm{Seen}$ tasks and $1.8\%$ on $\mathrm{Unseen}$ tasks.
These results suggest that inference is not dominated by a single highly used adapter, but is supported by distributed adapter usage.
Together, the learning and inference stability analyses show that incremental adapter compilation improves task outcomes over time while maintaining robustness to local adapter removal.

\clearpage

\subsection{Real-World Deployment Setup and Results}\label{app:subsec:realworld}

To support the \textbf{\textcolor{blue}{(Q4)}} analysis in Section~\ref{sec:eval:ana:real}, we examine whether $\ourmodel$ can revise its declarative rule base during real-world robotic deployment and reuse the revised knowledge across future task variants through proceduralization.
Rather than serving as a benchmark-scale evaluation, this analysis focuses on knowledge revision and reuse under realistic perception and manipulation conditions.

\begin{figure*}[htbp]
    \centering
    \subfigure[FR3]{
        \includegraphics[width=0.48\linewidth]{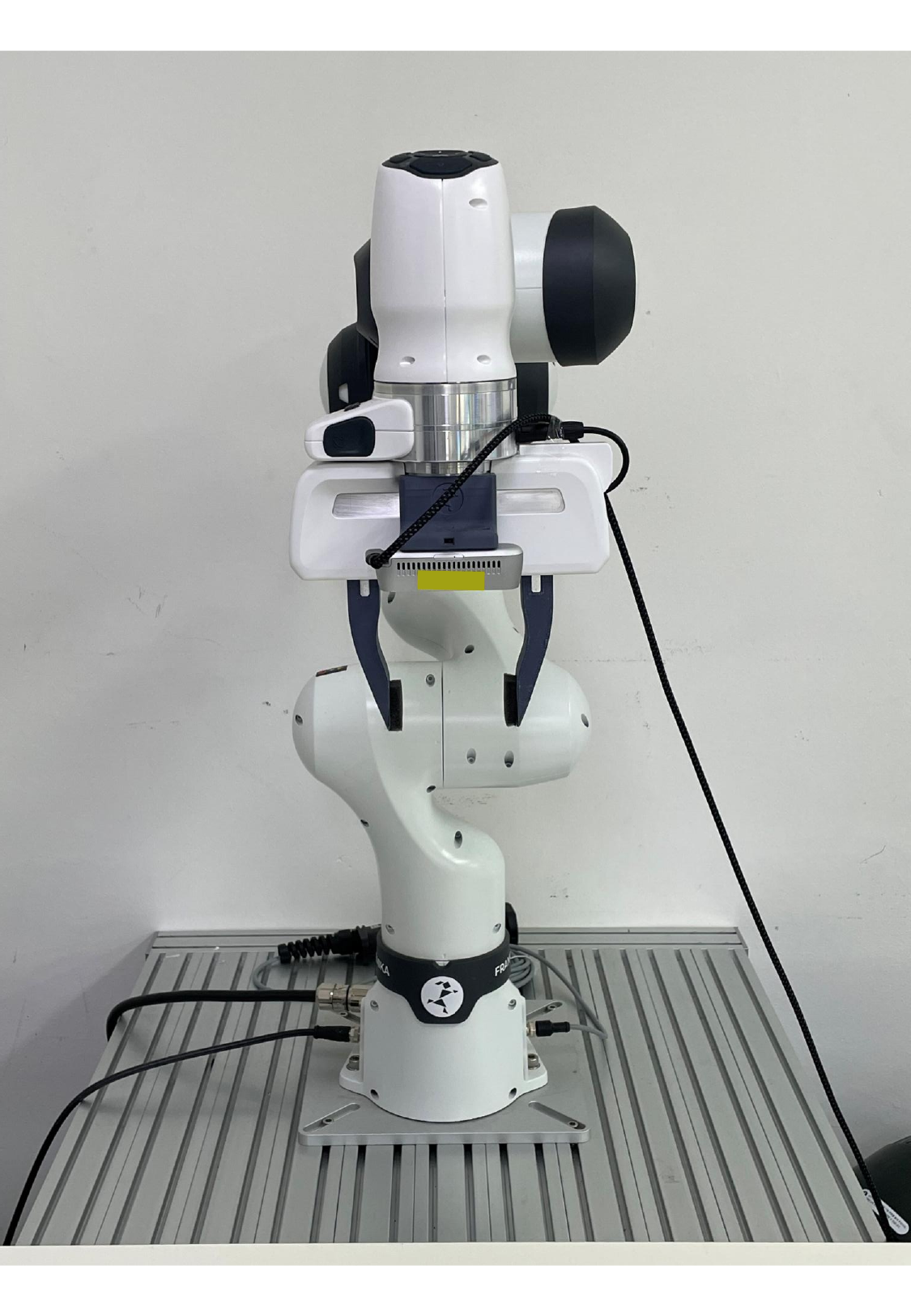}
    }
    \hfill
    \subfigure[UR7e]{
        \includegraphics[width=0.48\linewidth]{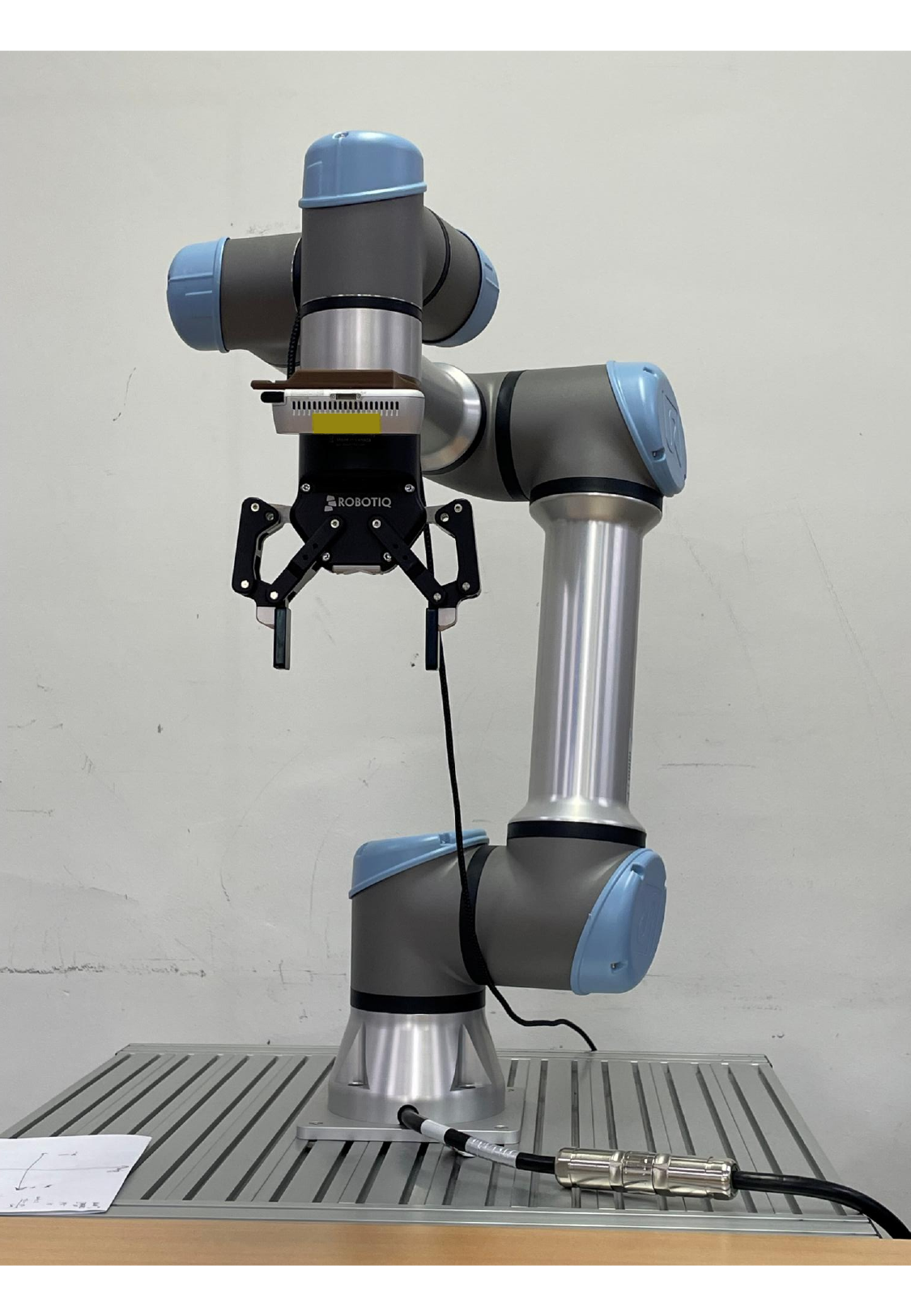}
    }
    \caption{Robots used in the real-world experiments}
    \label{app:fig:ben:realworld}
\end{figure*}

\paragraph{Robot setup.}
Figure~\ref{app:fig:ben:realworld} shows the two robots used in our real-world experiments.
We use a 7-DoF Franka Research 3 (FR3) robotic arm with a two-finger gripper and a 6-DoF UR7e robotic arm with a Robotiq 2F-85 parallel gripper.
Both robots operate in tabletop workspaces.
For perception, each robot uses an Intel RealSense D435 RGB-D camera mounted on the end-effector in an eye-in-hand configuration.
The captured RGB-D observations are processed by Segment Anything Model 3 (SAM 3)~\cite{realworld:sam3} for class-agnostic segmentation and by AnyGrasp~\cite{realworld:anygrasp} for grasp pose generation.

\begin{table*}[ht]
\caption{Task-relevant and task-irrelevant objects in the real-world experiments}
\begin{center}
\begin{adjustbox}{width=0.99\linewidth}
\begin{tabular}{l p{0.82\linewidth}}
\toprule
\textbf{Category} & \textbf{Object list} \\
\midrule
\multirow{4}{*}{Task-relevant}
& \textit{monitor stand, keyboard, mouse, cup, blue rag, mint-green rag, stapler, book,} \\
& \textit{notepad, black container, plastic container, desk mat, phone, wireless charger,} \\
& \textit{wireless earbuds, refrigerator, soda can, water bottle, vitamin bottle,} \\
& \textit{snack, plastic food container, hamburger} \\
\midrule
\multirow{4}{*}{Task-irrelevant}
& \textit{monitor, laptop, tablet, single-board computer, drawer, pen holder, black pen,} \\
& \textit{highlighter, document holder, documents, electrical tape, box cutter, screwdriver,} \\
& \textit{nuts and bolts, battery pack, LeRobot parts, energy drink, canned coffee,} \\
& \textit{club sandwich, plastic cup, foil pouch, kiwi, peach} \\
\bottomrule
\end{tabular}
\end{adjustbox}
\end{center}
\label{tab:task_categories}
\end{table*}

\begin{figure*}[htbp]
    \centering
    \subfigure[Office desk setting (FR3)]{
        \includegraphics[width=0.48\linewidth]{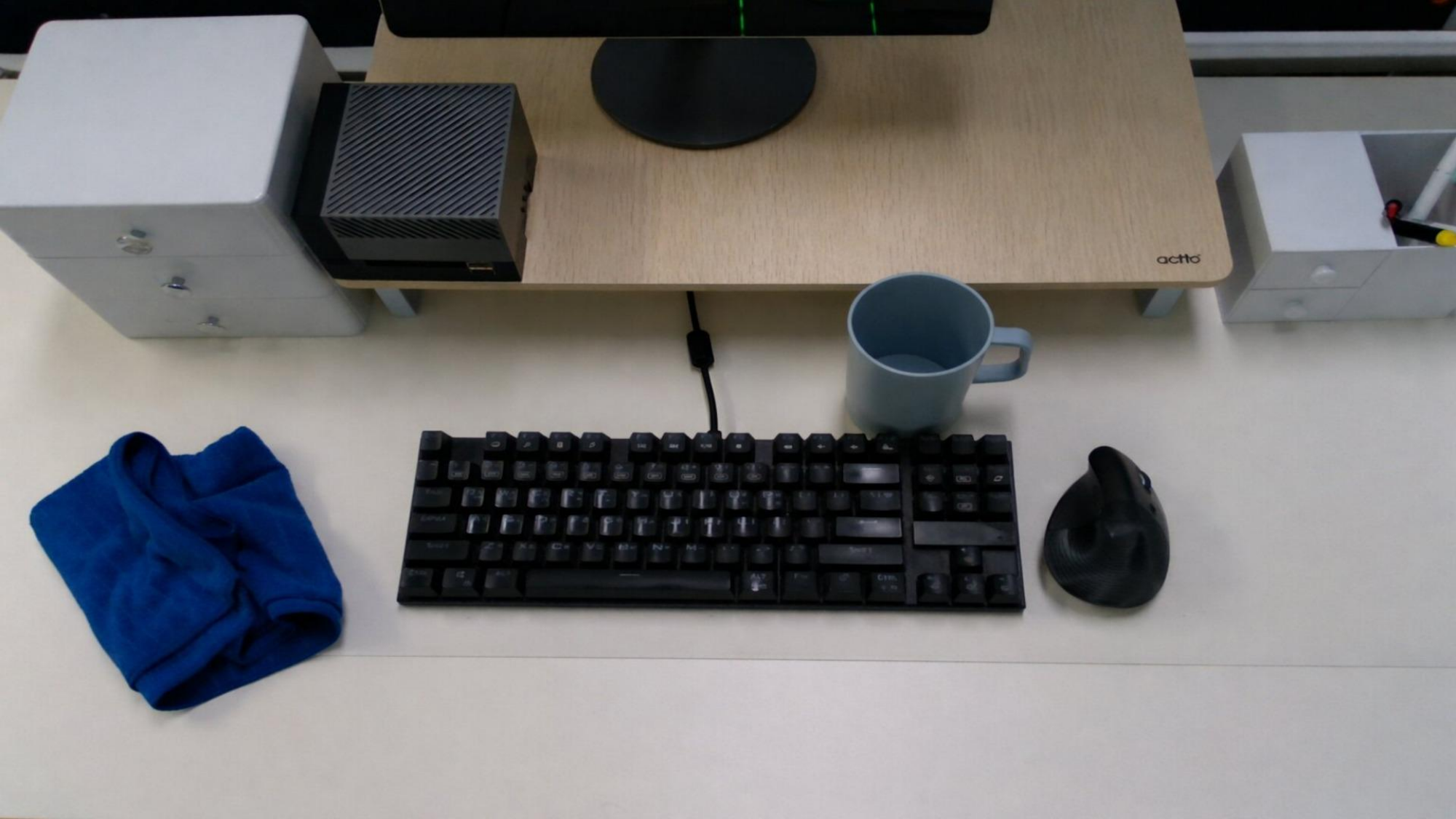}
    }
    \hfill
    \subfigure[Office desk setting (UR7e)]{
        \includegraphics[width=0.48\linewidth]{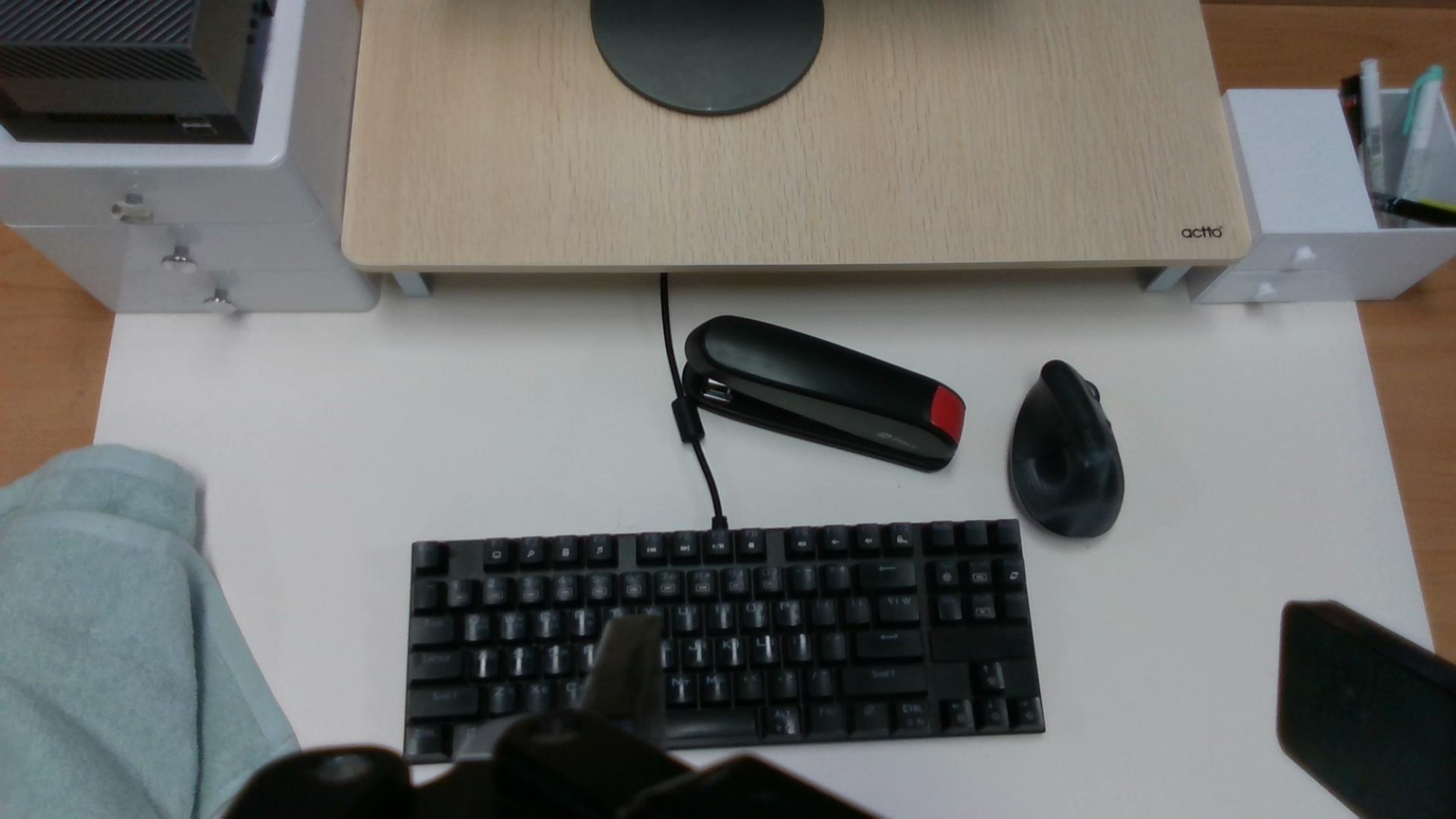}
    }

    \subfigure[Assembly setting (FR3)]{
        \includegraphics[width=0.48\linewidth]{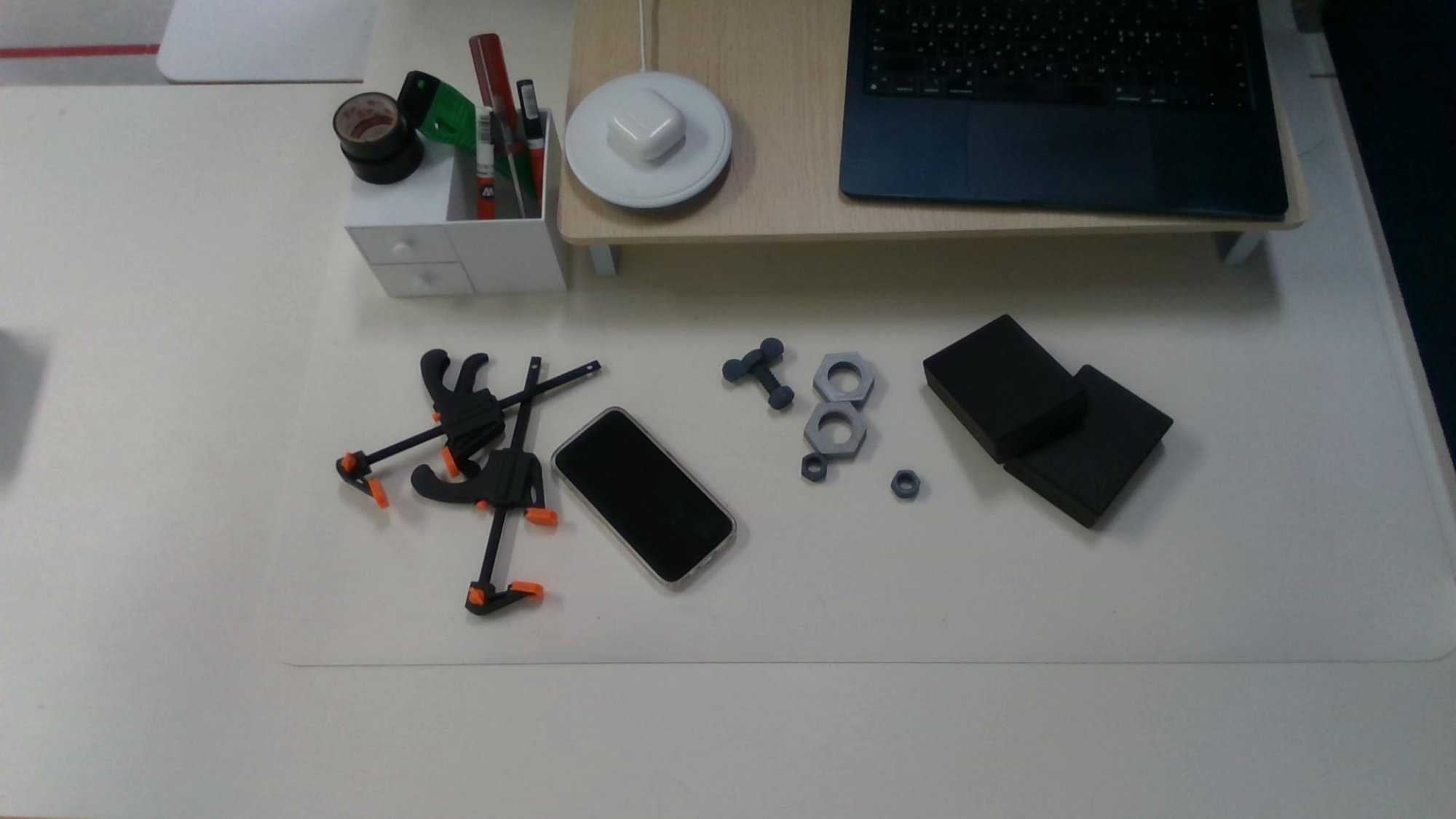}
    }
    \hfill
    \subfigure[Kitchen setting (UR7e)]{
        \includegraphics[width=0.48\linewidth]{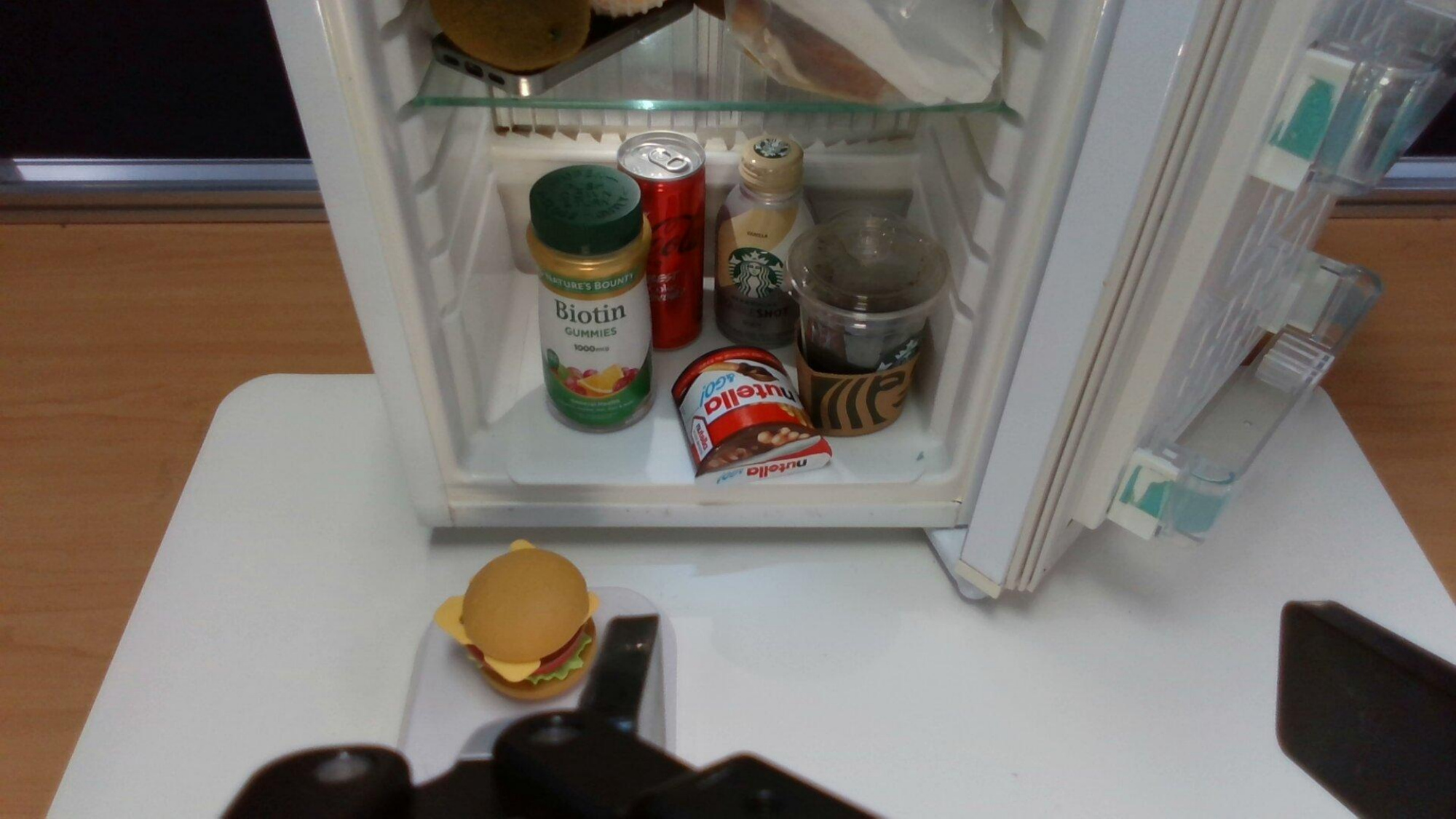}
    }
    \caption{Example end-effector camera views of the real-world settings used in our experiments}
    \label{app:fig:ben:realworld_task}
\end{figure*}

\paragraph{Object configuration.}
We construct the real-world settings using the objects listed in Table~\ref{tab:task_categories}.
Task-relevant objects include target objects and objects whose direct or indirect relations are required for task completion.
Task-irrelevant objects are included as surrounding objects but are not involved in satisfying the task goals.
For each task scenario, a subset of these objects is selected and arranged on a tabletop within the robot's reachable workspace.
This setup instantiates physically feasible manipulation scenes for both robots.
Figure~\ref{app:fig:ben:realworld_task} shows representative perceptual observations from the real-world settings.
Object placements vary across settings, task variants, and trials.

\paragraph{Task configuration.}
We evaluate real-world deployment in two task scenarios.
The first task scenario is desk cleaning in an office desk setting, evaluated on both FR3 and UR7e.
The second task scenario is light-meal preparation in a kitchen setting, evaluated on UR7e.
For the second task scenario, we additionally collect an FR3 demonstration of workspace clearing for assembly with phone charging in an assembly setting, where the robot removes an obstructing object from a wireless charger before placing a phone on it.
For each real-world evaluation case, namely FR3 desk cleaning, UR7e desk cleaning, and UR7e light-meal preparation, we use a base task and four task variants.
Task variants are defined by changes in task-relevant objects and their relations.
Repeated trials that differ only in random seed or task-irrelevant objects are not counted as separate task variants.
Across all trials and task variants, object configurations and positions are varied.
All base tasks and task variants are executed using a predefined set of primitive operations.
As summarized in Table~\ref{app:tab:ben:realworld}, the operation set consists of move, approach, pick, place, push, pull, sweep, wipe, rotate, press, open, and close.

\begin{table*}[htbp]
\caption{Examples of task goals and operations in the real-world experiments}
\label{app:tab:ben:realworld}
    \begin{center}
        \begin{tabular}{l ll}
            \toprule
            & \textbf{Type} & \textbf{Example} \\
            \midrule
            \multirow{2}{*}{Tasks}  
            & Desk cleaning
            & (:goal (and (clean desk))) \\
            & Light-meal preparation
            & (:goal (and (next\_to soda\_can hamburger))) \\
            \midrule
            \multirow{12}{*}{Operations}
            & (\textbf{move} ?loc - location)
            & (move desk) \\
            & (\textbf{approach} ?obj - object)
            & (approach keyboard) \\
            & (\textbf{pick} ?obj - object)
            & (pick soda\_can) \\
            & (\textbf{place} ?obj - object ?target - object)
            & (place soda\_can table) \\
            & (\textbf{push} ?obj - object)
            & (push keyboard) \\
            & (\textbf{pull} ?obj - object)
            & (pull drawer) \\
            & (\textbf{sweep} ?region - region)
            & (sweep desk) \\
            & (\textbf{wipe} ?region - region)
            & (wipe desk) \\
            & (\textbf{rotate} ?obj - object)
            & (rotate bottle) \\
            & (\textbf{press} ?obj - object)
            & (press button) \\
            & (\textbf{open} ?obj - object)
            & (open refrigerator) \\
            & (\textbf{close} ?obj - object)
            & (close refrigerator) \\
            \bottomrule
        \end{tabular}
    \end{center}
\end{table*}

\newpage
\begin{figure*}[ht]
\begin{center}
\includegraphics[width=0.99\linewidth]{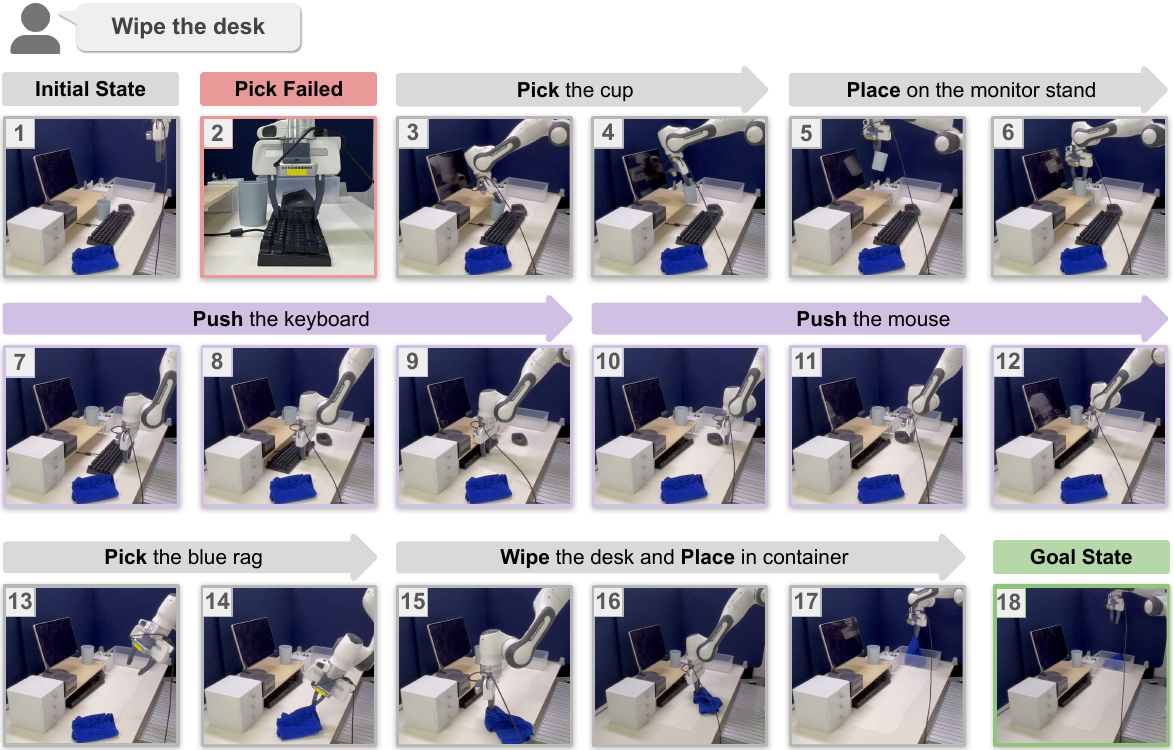}
\end{center}
\caption{
FR3 desk-cleaning base task in an office desk setting.
Purple arrows (\! \raisebox{-0.2ex}{\textcolor[HTML]{d0c0e3}{\faLongArrowRight}}) indicate push-based clearing actions enabled by the rule revision in Figure~\ref{fig:vis:1}.
}
\label{fig:vis_realworld_FR_1}
\end{figure*}

\paragraph{FR3 desk-cleaning in an office desk setting.}
This real-world evaluation case instantiates the desk-cleaning task scenario on FR3, where multiple objects initially obstruct the target wiping region.
The robot must clear the obstructing objects, wipe the target region, and place the rag at a designated location using pick, place, push, and wipe operations.

In this case, $\ourmodel$ first uses the current rule base to derive a clearing procedure for the desk-cleaning base task.
When the current rule base leads the planner to select an inappropriate pick operation for an obstructing object, the failed trajectory is incorporated as new experience via Neurosymbolic Generalization.
The revised rule base supports push-based clearing for obstructing objects that are unsuitable for direct picking, allowing the planner to derive a corrected clearing-and-wiping procedure.
Neurosymbolic Proceduralization then compiles the corrected procedure into the adapter set, enabling reuse of the learned clearing behavior across related desk configurations.

Figure~\ref{fig:vis_realworld_FR_1} illustrates the execution sequence for the FR3 desk-cleaning base task, with step indices shown in the upper-left corner of each image.
Step 1 shows the initial state, where a keyboard, a mouse, and a cup obstruct the target wiping region.
Step 2 shows that the robot fails to pick the keyboard directly.
After this failed trajectory is incorporated through Neurosymbolic Generalization, Steps 3--18 show the corrected execution sequence.
Steps 3--6 show that the cup is picked up and placed on the monitor stand.
Steps 7--12 show that the robot pushes the keyboard and then the mouse under the monitor stand.
Finally, Steps 13--17 show that the robot picks up the blue rag, wipes the desk surface, and places the rag in the plastic container.
Step 18 shows the goal state, where the desk is cleared, the surface is wiped, and the rag is placed in the plastic container.

In addition to the FR3 desk-cleaning base task shown in Figure~\ref{fig:vis_realworld_FR_1}, we evaluate four task variants.
Figures~\ref{fig:vis_realworld:FR:variants:task1_1}, \ref{fig:vis_realworld:FR:variants:task1_2}, \ref{fig:vis_realworld:FR:variants:task1_3}, and \ref{fig:vis_realworld:FR:variants:task1_4} show representative execution sequences for these task variants.
In task variant 1, shown in Figure~\ref{fig:vis_realworld:FR:variants:task1_1}, the relative positions of the keyboard and the mouse are swapped.
In task variant 2, shown in Figure~\ref{fig:vis_realworld:FR:variants:task1_2}, the cup is replaced with a stapler as the movable obstacle on the desk, and the blue rag is replaced with a mint-green rag.
In task variant 3, shown in Figure~\ref{fig:vis_realworld:FR:variants:task1_3}, the keyboard is replaced with a black container, changing the object involved in push-based clearing.
In task variant 4, shown in Figure~\ref{fig:vis_realworld:FR:variants:task1_4}, the object set is changed to include a book, a notepad, and a vitamin bottle placed on the book, while the blue rag is replaced with a mint-green rag.

All trials use the same primitive operations and success criterion, while object configurations are varied across the base task and four task variants.
For the real-world desk-cleaning experiments, we use Qwen3.5-9B as the base LM.
Unlike the simulation experiments, real-world deployment requires grounding noisier perceptual observations and physical manipulation constraints, so we use a larger base LM.
We run the knowledge compilation experiments across 9 random seeds.
The full $\ourmodel$ achieves 97.8\% success across the base task and four task variants.
When Neurosymbolic Proceduralization is not applied, the agent uses the revised rule base but does not compile the corrected procedures into the adapter set.
This ablated version achieves 80.0\% success across the base task and four task variants.
The remaining failures occur because the revised symbolic rule remains sensitive to object configurations in the desk setting, whereas proceduralization compiles the corrected clearing procedure into the adapter set, allowing the learned clearing behavior to complement the LM's pretrained reasoning and support more stable execution across desk configurations.

\begin{figure*}[ht]
\begin{center}
\includegraphics[width=0.99\linewidth]{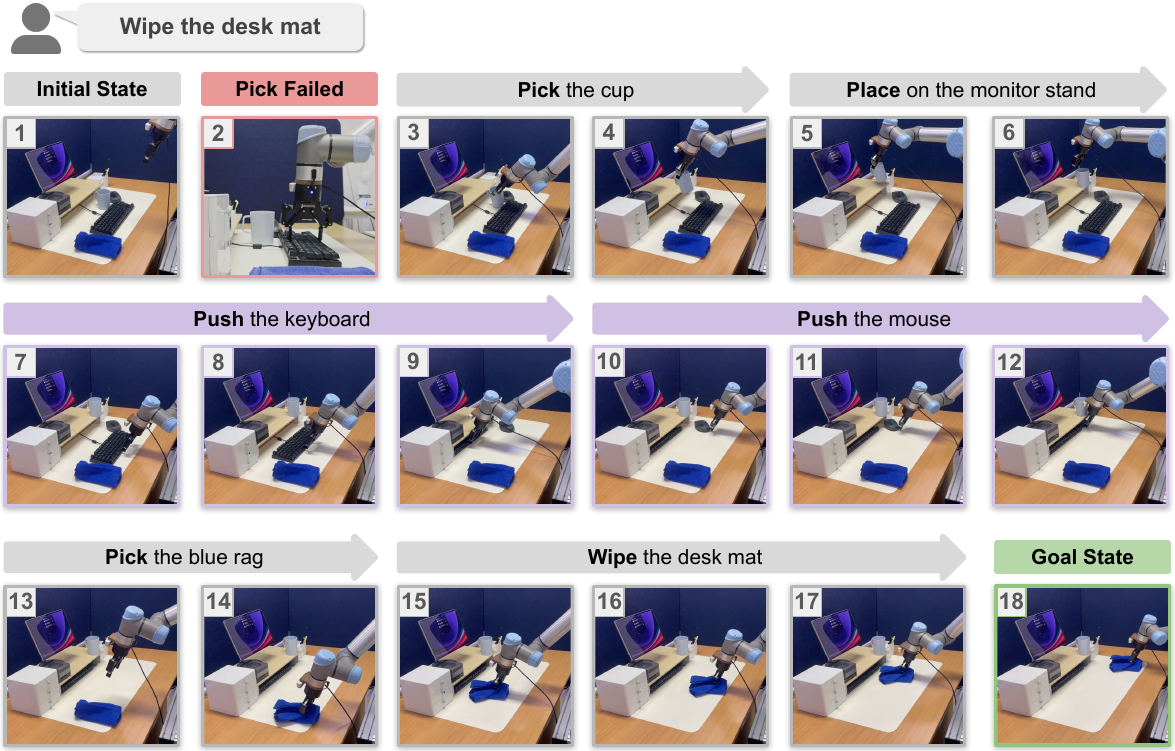}
\end{center}
\vspace{-5pt}
\caption{
UR7e desk-cleaning base task in an office desk setting.
Purple arrows (\! \raisebox{-0.2ex}{\textcolor[HTML]{d0c0e3}{\faLongArrowRight}}) indicate push-based clearing actions reused after rule revision.
}
\label{fig:vis_realworld_UR_1}
\end{figure*}

\paragraph{UR7e desk-cleaning task in an office desk setting.}
We additionally evaluate the desk-cleaning task scenario on UR7e in a similar office desk setting.
This real-world evaluation case follows the same clearing-and-wiping structure as the FR3 desk-cleaning case.
The main differences are the object configurations and the terminal condition, where the robot places the rag at a designated final location rather than into a plastic container.

Figure~\ref{fig:vis_realworld_UR_1} illustrates the execution sequence for the UR7e desk-cleaning base task, with step indices shown in the upper-left corner of each image.
Step 1 shows the initial state, where a keyboard, a mouse, and a cup obstruct the target wiping region on the desk mat.
Step 2 shows that the robot fails to pick the keyboard directly.
After this failed trajectory is incorporated through Neurosymbolic Generalization, Steps 3--18 show the corrected execution sequence.
Steps 3--6 show that the cup is picked up and placed on the monitor stand.
Steps 7--12 show that the robot pushes the keyboard and then the mouse under the monitor stand.
Finally, Steps 13--17 show that the robot picks up the blue rag, wipes the desk mat, and places the rag at the designated final location.
Step 18 shows the goal state, where the obstacles are cleared, the desk mat is wiped, and the rag is placed.

In addition to the UR7e desk-cleaning base task shown in Figure~\ref{fig:vis_realworld_UR_1}, we evaluate four task variants under the same desk-cleaning task goal.
Figures~\ref{fig:vis_realworld:UR:variants:task1_1}, \ref{fig:vis_realworld:UR:variants:task1_2}, \ref{fig:vis_realworld:UR:variants:task1_3}, and \ref{fig:vis_realworld:UR:variants:task1_4} show representative execution sequences for these task variants.
Across the task variants, the robot follows the same clearing-and-wiping structure while object configurations and scene details vary.

The UR7e experiments follow the same success criterion and base LM as the FR3 desk-cleaning experiments.
The full $\ourmodel$ achieves 100.0\% success across the base task and four task variants.
When Neurosymbolic Proceduralization is not applied, the agent uses the revised rule base without compiling the corrected procedures into the adapter set.
This ablated version achieves 80.0\% success across the base task and four task variants.
This result follows the same trend as the FR3 desk-cleaning results, where proceduralization improves execution stability by compiling the corrected clearing behavior into the adapter set and allowing it to complement the LM's pretrained reasoning.

\begin{figure*}[h]
\begin{center}
\includegraphics[width=0.99\linewidth]{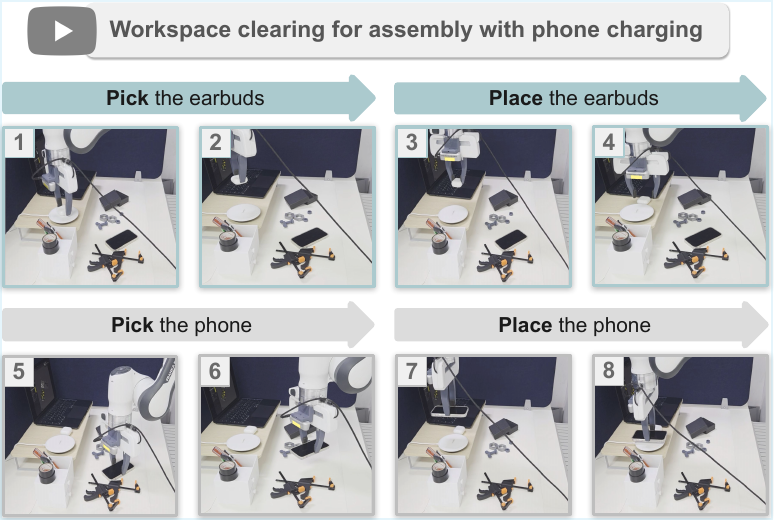}
\end{center}
\caption{
FR3 demonstration in an assembly setting.
Teal arrows (\! \raisebox{-0.25ex}{\textcolor[HTML]{a2c4c9}{\faLongArrowRight}}) indicate the key clearing action used for rule revision in Figure~\ref{fig:vis:2}.
}
\label{fig:vis_realworld:demo_fr}
\end{figure*}

\begin{figure*}[t]
\begin{center}
\includegraphics[width=0.99\linewidth]{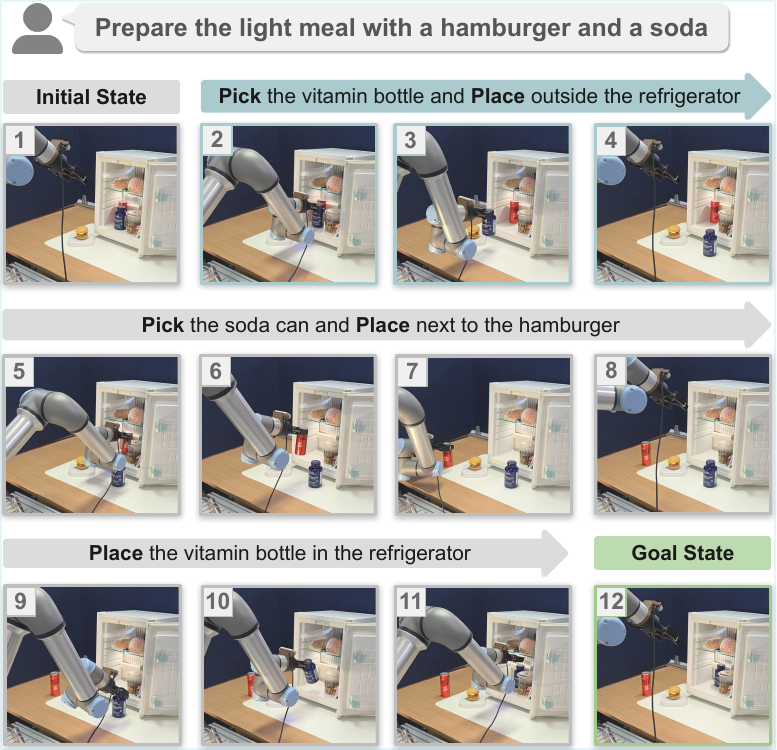}
\end{center}
\caption{
UR7e light-meal preparation base task.
Teal arrows (\! \raisebox{-0.25ex}{\textcolor[HTML]{a2c4c9}{\faLongArrowRight}}) indicate the transferred clearing actions enabled by the rule revision in Figure~\ref{fig:vis:2}.
}
\label{fig:vis_realworld:task2_ur}
\end{figure*}

\paragraph{UR7e light-meal preparation in a kitchen setting.}
This real-world evaluation case instantiates the light-meal preparation task scenario on UR7e, where the robot must retrieve a soda can from a refrigerator and place it next to a hamburger.
In the initial configuration, the soda can is not directly accessible because objects inside the refrigerator obstruct access to it.
The robot must therefore clear the obstruction, retrieve the soda can, place it next to the hamburger, and return the temporarily removed object when required by the configuration.

This case further examines whether knowledge acquired from an FR3 demonstration can be transferred to UR7e and reused in a different real-world setting.
Before UR7e deployment, $\ourmodel$ uses an FR3 demonstration from a separate assembly setting, where the robot clears a wireless charger by removing an obstructing object before placing a phone on it.
Because the current rule base does not yet capture the clearing effect of removing an obstruction, this demonstration is incorporated as new experience through Neurosymbolic Generalization.
The revised rule base is then used to derive a procedure for the UR7e kitchen setting, where the robot must clear an obstacle inside the refrigerator to make the soda can accessible before retrieving it.
Neurosymbolic Proceduralization then compiles the derived procedure into the adapter set, enabling reuse of the learned clearing behavior across related kitchen configurations.

Figure~\ref{fig:vis_realworld:demo_fr} illustrates the execution sequence of the FR3 demonstration in the assembly setting, with step indices shown in the upper-left corner of each image.
In this workspace-clearing demonstration for assembly with phone charging, the robot must place the phone on the wireless charger.
Steps 1--4 show that the robot first picks up the earbuds from the wireless charger and places them to the side, rather than placing the phone directly.
Steps 5--8 show that the robot then places the phone on the cleared wireless charger for charging.

Figure~\ref{fig:vis_realworld:task2_ur} illustrates the execution sequence for the UR7e light-meal preparation base task.
Step 1 shows the initial state, where a hamburger is placed next to the refrigerator and a soda can is located behind a vitamin bottle inside the refrigerator.
Steps 2--4 show the clearing sequence, where the robot picks up the vitamin bottle and places it outside the refrigerator.
Steps 5--8 show that the robot retrieves the soda can from the refrigerator and places it next to the hamburger.
Steps 9--11 show that the robot returns the vitamin bottle to the refrigerator.
Step 12 shows the goal state, where the soda can is next to the hamburger and the vitamin bottle is back inside the refrigerator.

In addition to the UR7e light-meal preparation base task shown in Figure~\ref{fig:vis_realworld:task2_ur}, we evaluate four task variants.
Figures~\ref{fig:vis_realworld:UR:variants:task2_1}, \ref{fig:vis_realworld:UR:variants:task2_2}, \ref{fig:vis_realworld:UR:variants:task2_3}, and \ref{fig:vis_realworld:UR:variants:task2_4} show representative execution sequences for these task variants.
Across the task variants, the obstructing object that must be cleared before retrieving the soda can is changed, while other objects inside the refrigerator are also replaced or slightly repositioned.
In task variant 1, shown in Figure~\ref{fig:vis_realworld:UR:variants:task2_1}, the vitamin bottle is replaced with a different vitamin bottle.
In task variant 2, shown in Figure~\ref{fig:vis_realworld:UR:variants:task2_2}, the obstructing object changes from a vitamin bottle in front of the soda can to a snack placed on top of the soda can, which must be removed first to make the soda can accessible.
In task variant 3, shown in Figure~\ref{fig:vis_realworld:UR:variants:task2_3}, the snack in task variant 2 is replaced with a plastic food container placed on top of the soda can.
In task variant 4, shown in Figure~\ref{fig:vis_realworld:UR:variants:task2_4}, the obstructing object changes to a water bottle placed in front of the soda can.

All trials use the same success criterion, while object configurations are varied across the base task and four task variants.
For the real-world light-meal preparation experiments, we use Qwen3.5-9B as the base LM.
We run the knowledge compilation experiments across 9 random seeds.
The full $\ourmodel$ achieves 100.0\% success across the base task and four task variants.
This result indicates that, under the full knowledge compilation pipeline, the clearing behavior acquired from the FR3 demonstration can be transferred to the UR7e kitchen setting and reused across task variants.

\clearpage

\begin{figure*}[t]
\begin{center}
\includegraphics[width=0.98\linewidth]{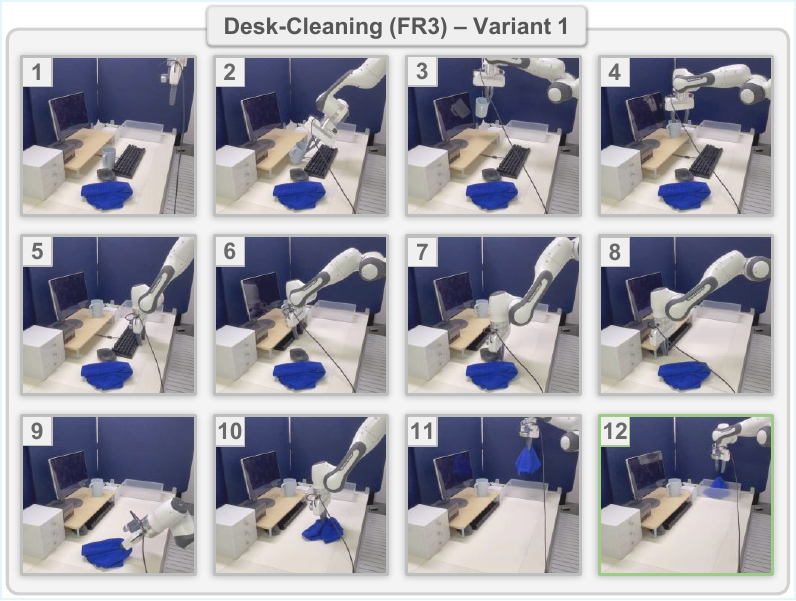}
\end{center}
\vspace{-6pt}
\caption{FR3 desk-cleaning task variant 1, where the keyboard and mouse positions are swapped}
\label{fig:vis_realworld:FR:variants:task1_1}
\end{figure*}

\begin{figure*}[b]
\begin{center}
\includegraphics[width=0.98\linewidth]{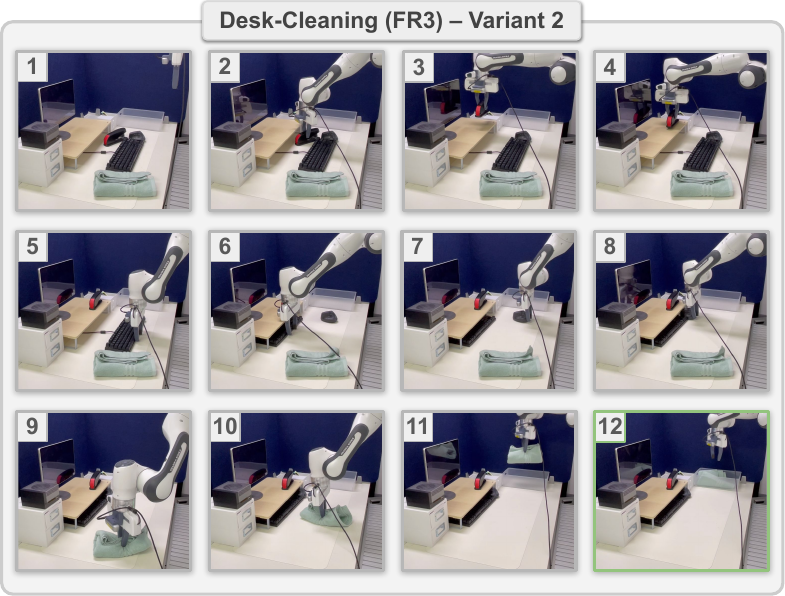}
\end{center}
\vspace{-6pt}
\caption{FR3 desk-cleaning task variant 2, where the cup is replaced with a stapler and the blue rag is replaced with a mint-green rag}
\label{fig:vis_realworld:FR:variants:task1_2}
\end{figure*}

\begin{figure*}[t]
\begin{center}
\includegraphics[width=0.98\linewidth]{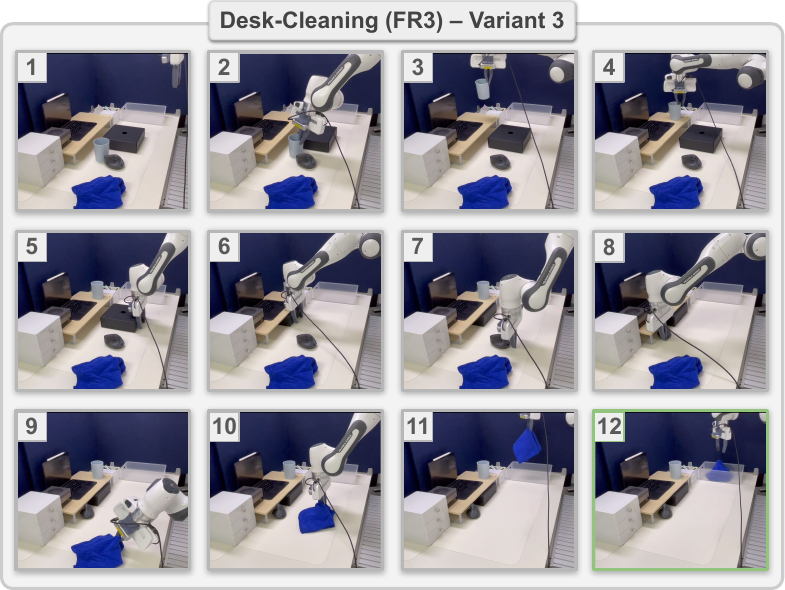}
\end{center}
\vspace{-6pt}
\caption{FR3 desk-cleaning task variant 3, where the keyboard is replaced with a black container, changing the object used for push-based clearing}
\label{fig:vis_realworld:FR:variants:task1_3}
\end{figure*}

\begin{figure*}[b]
\begin{center}
\includegraphics[width=0.98\linewidth]{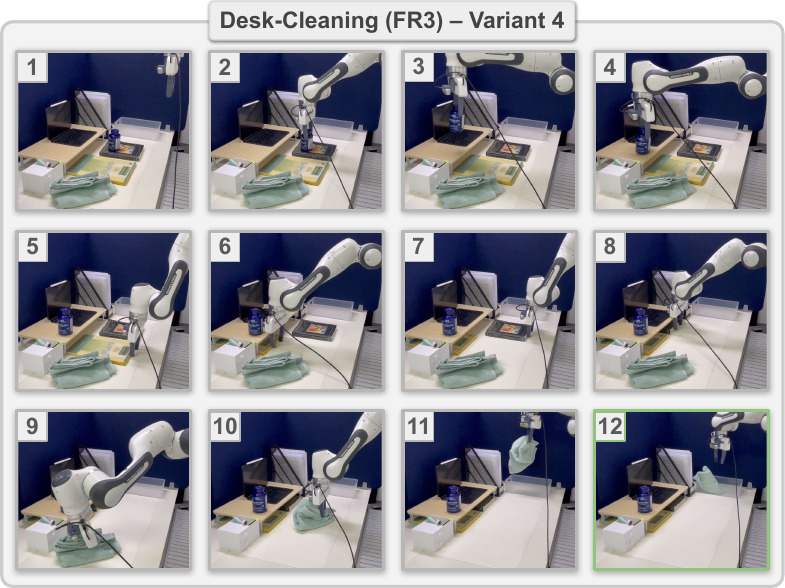}
\end{center}
\vspace{-6pt}
\caption{FR3 desk-cleaning task variant 4, where the object set includes a book, a notepad, and a vitamin bottle placed on the book, and the blue rag is replaced with a mint-green rag}
\label{fig:vis_realworld:FR:variants:task1_4}
\end{figure*}


\begin{figure*}[t]
\begin{center}
\includegraphics[width=0.98\linewidth]{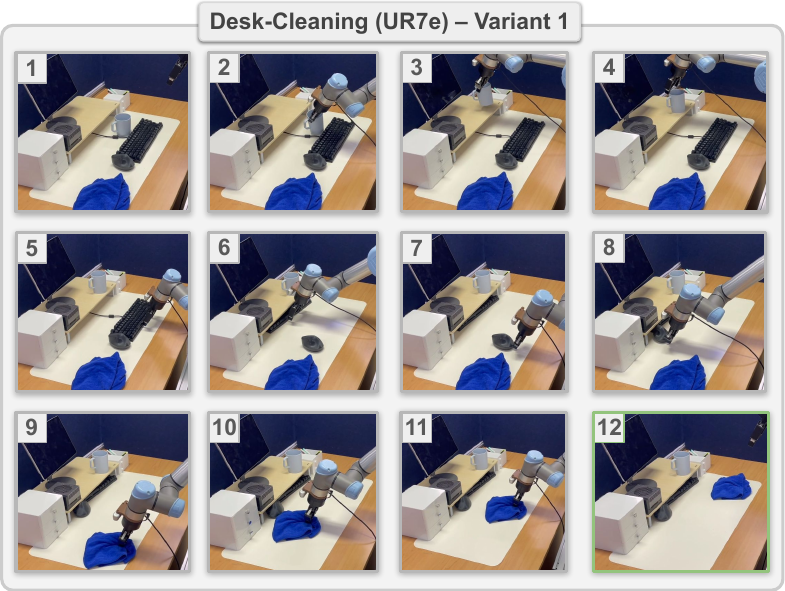}
\end{center}
\vspace{-6pt}
\caption{UR7e desk-cleaning task variant 1, where the keyboard and mouse positions are swapped}
\label{fig:vis_realworld:UR:variants:task1_1}
\end{figure*}

\begin{figure*}[b]
\begin{center}
\includegraphics[width=0.98\linewidth]{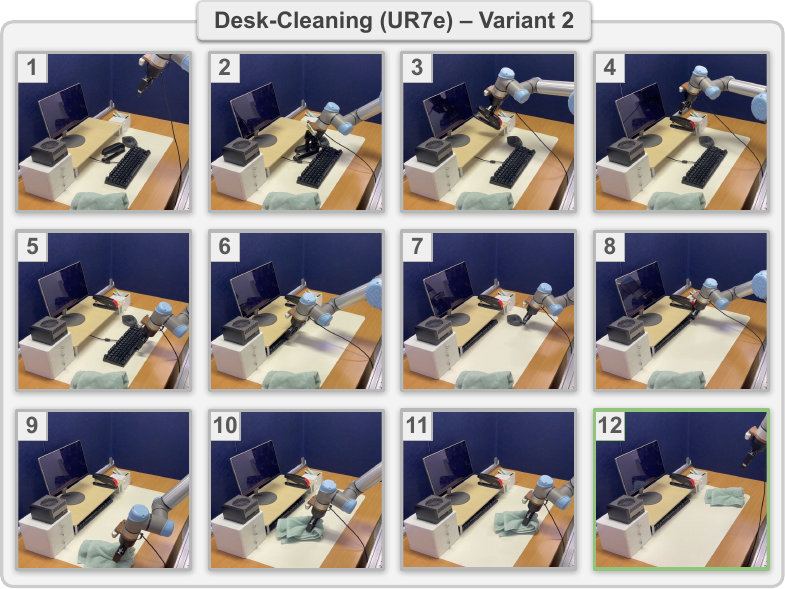}
\end{center}
\vspace{-6pt}
\caption{UR7e desk-cleaning task variant 2, where the cup is replaced with a stapler and the blue rag is replaced with a mint-green rag}
\label{fig:vis_realworld:UR:variants:task1_2}
\end{figure*}

\begin{figure*}[t]
\begin{center}
\includegraphics[width=0.98\linewidth]{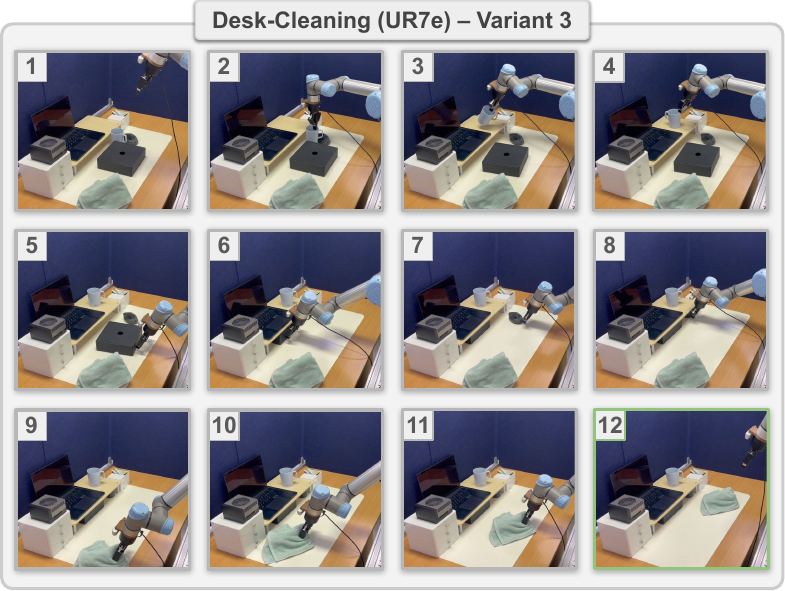}
\end{center}
\vspace{-6pt}
\caption{UR7e desk-cleaning task variant 3, where the keyboard is replaced with a black container, changing the object used for push-based clearing, and the blue rag is replaced with a mint-green rag}
\label{fig:vis_realworld:UR:variants:task1_3}
\end{figure*}

\begin{figure*}[b]
\begin{center}
\includegraphics[width=0.98\linewidth]{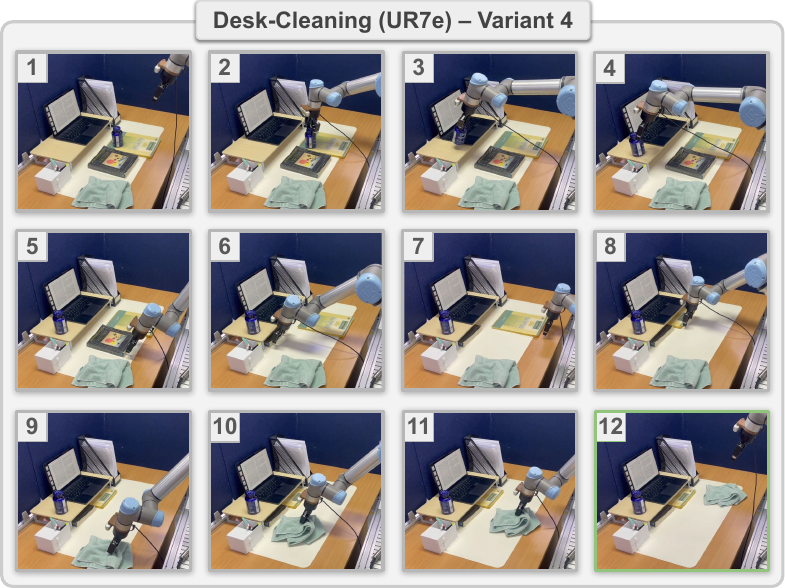}
\end{center}
\vspace{-6pt}
\caption{UR7e desk-cleaning task variant 4, where the object set includes a book, a notepad, and a vitamin bottle placed on the book, and the blue rag is replaced with a mint-green rag}
\label{fig:vis_realworld:UR:variants:task1_4}
\end{figure*}


\begin{figure*}[t]
\begin{center}
\includegraphics[width=0.98\linewidth]{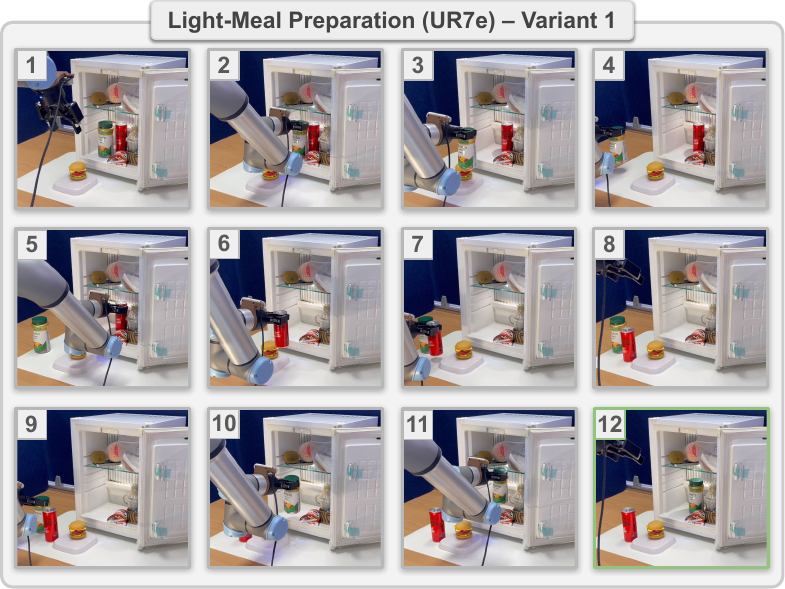}
\end{center}
\vspace{-6pt}
\caption{UR7e light-meal preparation task variant 1, where the obstructing vitamin bottle is replaced with a different type of vitamin bottle}
\label{fig:vis_realworld:UR:variants:task2_1}
\end{figure*}

\begin{figure*}[b]
\begin{center}
\includegraphics[width=0.98\linewidth]{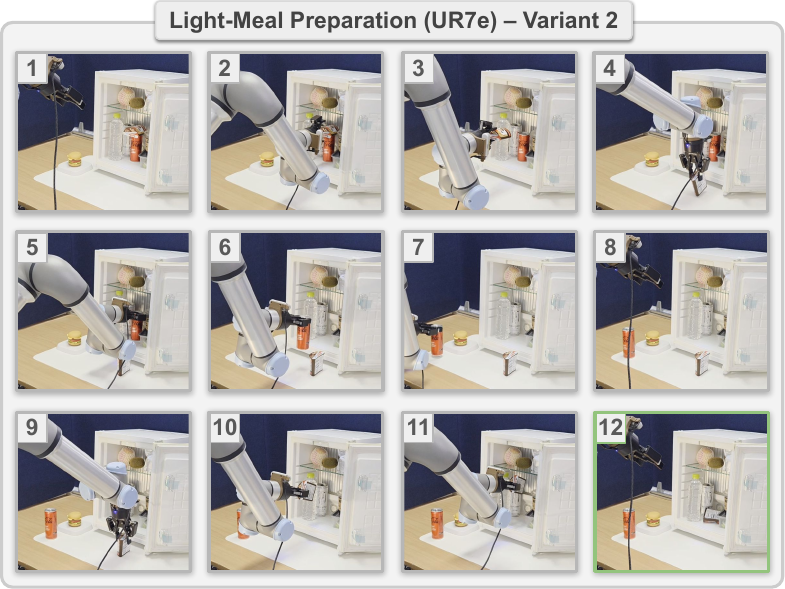}
\end{center}
\vspace{-6pt}
\caption{UR7e light-meal preparation task variant 2, where a snack placed on top of the soda can must be removed before retrieving the soda can}
\label{fig:vis_realworld:UR:variants:task2_2}
\end{figure*}

\begin{figure*}[t]
\begin{center}
\includegraphics[width=0.98\linewidth]{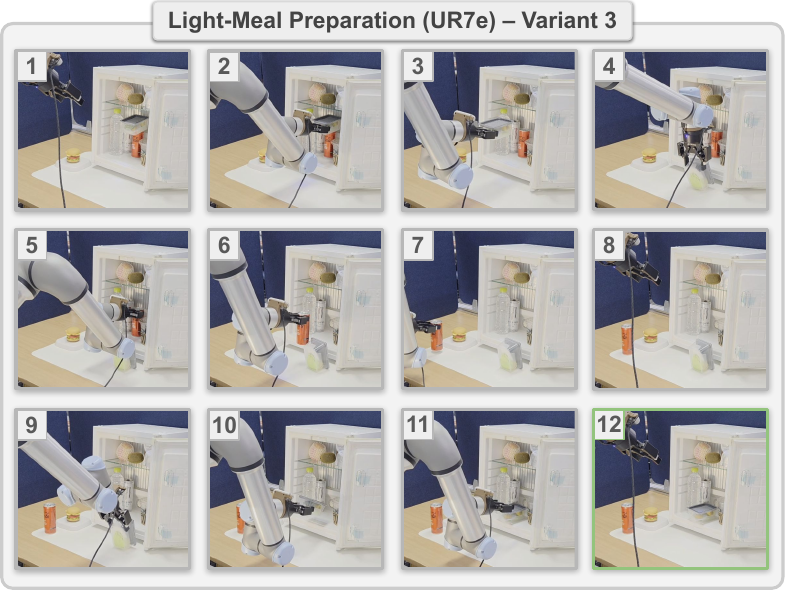}
\end{center}
\vspace{-6pt}
\caption{UR7e light-meal preparation task variant 3, where the snack is replaced with a plastic food container placed on top of the soda can}
\label{fig:vis_realworld:UR:variants:task2_3}
\end{figure*}

\begin{figure*}[b]
\begin{center}
\includegraphics[width=0.98\linewidth]{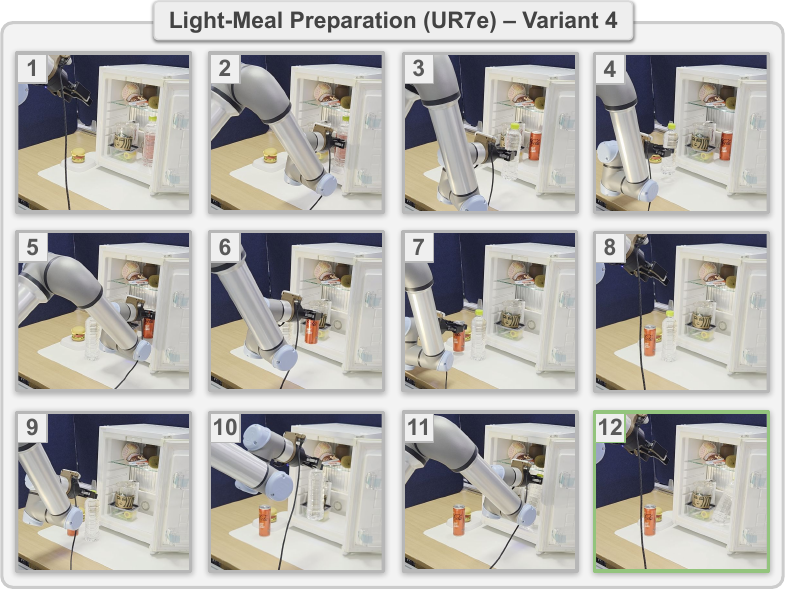}
\end{center}
\vspace{-6pt}
\caption{UR7e light-meal preparation task variant 4, where a water bottle placed in front of the soda can must be cleared before retrieval}
\label{fig:vis_realworld:UR:variants:task2_4}
\end{figure*}


\clearpage
\section*{NeurIPS Paper Checklist}

\begin{enumerate}

\item {\bf Claims}
    \item[] Question: Do the main claims made in the abstract and introduction accurately reflect the paper's contributions and scope?
    \item[] Answer: \answerYes{} 
    \item[] Justification: The main claims in the abstract and introduction accurately reflect the paper’s contributions and scope.

\item {\bf Limitations}
    \item[] Question: Does the paper discuss the limitations of the work performed by the authors?
    \item[] Answer: \answerYes{} 
    \item[] Justification: We discuss the limitations of the work.

\item {\bf Theory assumptions and proofs}
    \item[] Question: For each theoretical result, does the paper provide the full set of assumptions and a complete (and correct) proof?
    \item[] Answer: \answerNA{} 
    \item[] Justification: The paper does not include theoretical results.

    \item {\bf Experimental result reproducibility}
    \item[] Question: Does the paper fully disclose all the information needed to reproduce the main experimental results of the paper to the extent that it affects the main claims and/or conclusions of the paper (regardless of whether the code and data are provided or not)?
    \item[] Answer: \answerYes{} 
    \item[] Justification: We provide implementation details in the Appendix and source code in the supplementary material.

\item {\bf Open access to data and code}
    \item[] Question: Does the paper provide open access to the data and code, with sufficient instructions to faithfully reproduce the main experimental results, as described in supplemental material?
    \item[] Answer: \answerYes{} 
    \item[] Justification: We provide source code in the supplementary material.

\item {\bf Experimental setting/details}
    \item[] Question: Does the paper specify all the training and test details (e.g., data splits, hyperparameters, how they were chosen, type of optimizer) necessary to understand the results?
    \item[] Answer: \answerYes{} 
    \item[] Justification: We specify all the training and test details in Appendix.

\item {\bf Experiment statistical significance}
    \item[] Question: Does the paper report error bars suitably and correctly defined or other appropriate information about the statistical significance of the experiments?
    \item[] Answer: \answerYes{} 
    \item[] Justification: We report mean performance with standard deviations over random seeds for all simulation experiments, and success rates over repeated trials for the real-world robot experiments.

\item {\bf Experiments compute resources}
    \item[] Question: For each experiment, does the paper provide sufficient information on the computer resources (type of compute workers, memory, time of execution) needed to reproduce the experiments?
    \item[] Answer: \answerYes{} 
    \item[] Justification: We include information on the computer resources in Appendix.
    
\item {\bf Code of ethics}
    \item[] Question: Does the research conducted in the paper conform, in every respect, with the NeurIPS Code of Ethics \url{https://neurips.cc/public/EthicsGuidelines}?
    \item[] Answer: \answerYes{} 
    \item[] Justification: We conform to the NeurIPS Code of Ethics.

\item {\bf Broader impacts}
    \item[] Question: Does the paper discuss both potential positive societal impacts and negative societal impacts of the work performed?
    \item[] Answer: \answerNA{} 
    \item[] Justification: This work is primarily methodological and is evaluated in simulated benchmarks and controlled robot environments. We do not anticipate direct negative societal impacts from the work as presented. Any real-world deployment of embodied agents based on this approach would require appropriate safety validation and human oversight.
    
\item {\bf Safeguards}
    \item[] Question: Does the paper describe safeguards that have been put in place for responsible release of data or models that have a high risk for misuse (e.g., pre-trained language models, image generators, or scraped datasets)?
    \item[] Answer: \answerNA{} 
    \item[] Justification: The paper poses no such risks.

\item {\bf Licenses for existing assets}
    \item[] Question: Are the creators or original owners of assets (e.g., code, data, models), used in the paper, properly credited and are the license and terms of use explicitly mentioned and properly respected?
    \item[] Answer: \answerYes{} 
    \item[] Justification: We use publicly available benchmark environments, pretrained language models, and software tools. We credit their original creators through the corresponding citations and repository links, and use these assets in accordance with their applicable licenses and terms of use.

\item {\bf New assets}
    \item[] Question: Are new assets introduced in the paper well documented and is the documentation provided alongside the assets?
    \item[] Answer: \answerYes{} 
    \item[] Justification: We provide the implementation of $\ourmodel$ in the supplementary material.

\item {\bf Crowdsourcing and research with human subjects}
    \item[] Question: For crowdsourcing experiments and research with human subjects, does the paper include the full text of instructions given to participants and screenshots, if applicable, as well as details about compensation (if any)? 
    \item[] Answer: \answerNA{} 
    \item[] Justification: The paper does not involve crowdsourcing nor research with human subjects.

\item {\bf Institutional review board (IRB) approvals or equivalent for research with human subjects}
    \item[] Question: Does the paper describe potential risks incurred by study participants, whether such risks were disclosed to the subjects, and whether Institutional Review Board (IRB) approvals (or an equivalent approval/review based on the requirements of your country or institution) were obtained?
    \item[] Answer: \answerNA{} 
    \item[] Justification: The paper does not involve crowdsourcing nor research with human subjects.

\item {\bf Declaration of LLM usage}
    \item[] Question: Does the paper describe the usage of LLMs if it is an important, original, or non-standard component of the core methods in this research? Note that if the LLM is used only for writing, editing, or formatting purposes and does \emph{not} impact the core methodology, scientific rigor, or originality of the research, declaration is not required.
    \item[] Answer: \answerYes{} 
    \item[] Justification: LLM usage in the core framework is described in Section 4, and baseline-specific usage is detailed in Appendix C.

\end{enumerate}

\end{document}